\documentclass[11pt]{article}

\usepackage{microtype}
\usepackage{graphicx}
\usepackage{subcaption}
\usepackage{booktabs}
\usepackage{tabularx}
\usepackage{hyperref}

  \usepackage[letterpaper,left=1in,right=1in,top=0.96in,bottom=0.95in,headheight=23pt,headsep=14pt,footskip=33pt]{geometry}
\usepackage{times}
\usepackage[scaled=0.95]{helvet}
\usepackage{xcolor,natbib,url,caption,fancyhdr}
\definecolor{ink}{HTML}{192E3B}
\definecolor{sea}{HTML}{17695F}
\definecolor{slate}{HTML}{486371}
\definecolor{mist}{HTML}{C7D3D8}
\hypersetup{bookmarksdepth=2,pdftitle={Science Intelligence Index: Measuring How AI Agents Discover, Test, and Improve Scientific Programs},
  pdfauthor={Hejia Geng, Zesen Huang},
  pdfborder=0 0 0,colorlinks=true,linkcolor=sea,citecolor=sea,filecolor=sea,urlcolor=sea}
\renewcommand{\sectionmark}[1]{\markboth{#1}{\thesection\enspace #1}}
\newcommand{\icmltitlerunning}[1]{}
\DeclareCaptionFont{journal}{\fontsize{10}{11.45}\selectfont}
\DeclareCaptionLabelSeparator{rulebar}{\enspace\textcolor{sea}{\textbar}\enspace}
\renewcommand{\floatpagefraction}{.82}
\makeatletter
\renewcommand{\section}{\@startsection{section}{1}{0pt}{-12pt plus -2pt minus -1pt}{4pt}%
  {\normalfont\fontsize{16}{18}\selectfont\bfseries\color{ink}}}
\renewcommand{\subsection}{\@startsection{subsection}{2}{0pt}{-9pt plus -1pt minus -1pt}{2.5pt}%
  {\normalfont\sffamily\fontsize{12}{14}\selectfont\bfseries\color{ink}}}
\renewcommand{\paragraph}{\@startsection{paragraph}{4}{0pt}{5pt plus 1pt minus 1pt}{-.55em}%
  {\normalfont\normalsize\bfseries\color{ink}}}
\renewcommand{\@seccntformat}[1]{\textcolor{sea}{\csname the#1\endcsname}\enspace}
\makeatother
\renewenvironment{abstract}{\par\vspace{3pt}%
  {\sffamily\bfseries\color{sea}Abstract\par}\vspace{-1pt}%
  \fontsize{10.5}{12.5}\selectfont\ignorespaces}{\par}

\usepackage{amsmath}
\usepackage{amssymb}
\usepackage{mathtools}
\usepackage{xspace}
\usepackage[capitalize,noabbrev]{cleveref}

\newcommand{\widetabsize}{\footnotesize}
\definecolor{muted}{HTML}{5F6670}

\newcommand{\bench}{SII\xspace}
\newcommand{\panel}[1]{\textsf{\textbf{#1}}}

\newcommand{\newstudy}{\clearpage}

\newcommand{\releaseurl}{\url{https://huggingface.co/datasets/hhhhhhejia/sciopt}}

\expandafter\def\csname n@a62.bmf\endcsname{0.006}
\expandafter\def\csname n@a62.calls\endcsname{632}
\expandafter\def\csname n@a62.cfirst\endcsname{28}
\expandafter\def\csname n@a62.cfirstmed\endcsname{10}
\expandafter\def\csname n@a62.cref\endcsname{23}
\expandafter\def\csname n@a62.drops\endcsname{51}
\expandafter\def\csname n@a62.hit\endcsname{75}
\expandafter\def\csname n@a62.late\endcsname{4}
\expandafter\def\csname n@a62.min\endcsname{209}
\expandafter\def\csname n@a62.versions\endcsname{94}
\expandafter\def\csname n@a62.within\endcsname{112}
\expandafter\def\csname n@anchor.r4\endcsname{110}
\expandafter\def\csname n@area.comp\endcsname{35}
\expandafter\def\csname n@area.earth\endcsname{21}
\expandafter\def\csname n@area.life\endcsname{24}
\expandafter\def\csname n@area.math\endcsname{10}
\expandafter\def\csname n@area.phys\endcsname{19}
\expandafter\def\csname n@area.space\endcsname{15}
\expandafter\def\csname n@astra.bmf\endcsname{0.007}
\expandafter\def\csname n@astra.c90\endcsname{56}
\expandafter\def\csname n@astra.calls\endcsname{551}
\expandafter\def\csname n@astra.cfirst\endcsname{13}
\expandafter\def\csname n@astra.cnear\endcsname{330}
\expandafter\def\csname n@astra.cref\endcsname{14}
\expandafter\def\csname n@astra.drops\endcsname{30}
\expandafter\def\csname n@astra.finalbest\endcsname{111}
\expandafter\def\csname n@astra.first\endcsname{0.67}
\expandafter\def\csname n@astra.gain\endcsname{0.36}
\expandafter\def\csname n@astra.hit\endcsname{76}
\expandafter\def\csname n@astra.mean\endcsname{1.03}
\expandafter\def\csname n@astra.runs\endcsname{124}
\expandafter\def\csname n@astra.versions\endcsname{64}
\expandafter\def\csname n@audit.n\endcsname{11}
\expandafter\def\csname n@dpsk.calls\endcsname{241}
\expandafter\def\csname n@dpsk.cfirst\endcsname{106}
\expandafter\def\csname n@dpsk.cref\endcsname{185}
\expandafter\def\csname n@dpsk.drops\endcsname{4}
\expandafter\def\csname n@dpsk.mean\endcsname{0.79}
\expandafter\def\csname n@dpsk.ncalls\endcsname{123}
\expandafter\def\csname n@dpsk.versions\endcsname{4}
\expandafter\def\csname n@ds14.calls\endcsname{240}
\expandafter\def\csname n@ds14.cfirst\endcsname{120}
\expandafter\def\csname n@ds14.cref\endcsname{179}
\expandafter\def\csname n@ds14.drops\endcsname{3}
\expandafter\def\csname n@ds14.first\endcsname{0.73}
\expandafter\def\csname n@ds14.ncalls\endcsname{123}
\expandafter\def\csname n@ds14.versions\endcsname{3}
\expandafter\def\csname n@fable.cfirst\endcsname{23}
\expandafter\def\csname n@fable.cref\endcsname{31}
\expandafter\def\csname n@fable.drops\endcsname{5}
\expandafter\def\csname n@fable.hit\endcsname{1}
\expandafter\def\csname n@fable.mean\endcsname{0.96}
\expandafter\def\csname n@fable.ncalls\endcsname{124}
\expandafter\def\csname n@fable.runs\endcsname{124}
\expandafter\def\csname n@fc.dpsk\endcsname{1.03}
\expandafter\def\csname n@l5.a62\endcsname{0.97}
\expandafter\def\csname n@l5.astra\endcsname{1.05}
\expandafter\def\csname n@l5.dpsk\endcsname{0.83}
\expandafter\def\csname n@l5.ds14\endcsname{0.82}
\expandafter\def\csname n@l5.fable\endcsname{0.95}
\expandafter\def\csname n@l5.neon\endcsname{0.89}
\expandafter\def\csname n@l5.opus\endcsname{0.92}
\expandafter\def\csname n@l5.opus56\endcsname{0.99}
\expandafter\def\csname n@l5.sol\endcsname{0.96}
\expandafter\def\csname n@l5.sonnet\endcsname{0.91}
\expandafter\def\csname n@lead.alone\endcsname{24}
\expandafter\def\csname n@lead.alone56\endcsname{26}
\expandafter\def\csname n@lead.astra\endcsname{75}
\expandafter\def\csname n@n.Agentsw\endcsname{Ten}
\expandafter\def\csname n@n.agentsw\endcsname{ten}
\expandafter\def\csname n@n.capped\endcsname{239}
\expandafter\def\csname n@n.dropsatw\endcsname{four}
\expandafter\def\csname n@n.dropw\endcsname{eight}
\expandafter\def\csname n@n.fields\endcsname{39}
\expandafter\def\csname n@n.long\endcsname{six}
\expandafter\def\csname n@n.partruns\endcsname{41}
\expandafter\def\csname n@n.partwho\endcsname{1 of Opus 5.6, 40 of Astra 6.2}
\expandafter\def\csname n@n.programs\endcsname{27{,}126}
\expandafter\def\csname n@n.ran\endcsname{132}
\expandafter\def\csname n@n.runs\endcsname{1{,}240}
\expandafter\def\csname n@n.shared\endcsname{124}
\expandafter\def\csname n@n.sharedlife\endcsname{24}
\expandafter\def\csname n@n.tasks\endcsname{124}
\expandafter\def\csname n@n.versions\endcsname{29{,}495}
\expandafter\def\csname n@n.vgraded\endcsname{25{,}886}
\expandafter\def\csname n@n.vlost\endcsname{two}
\expandafter\def\csname n@n.vnot\endcsname{3{,}607}
\expandafter\def\csname n@neon.calls\endcsname{194}
\expandafter\def\csname n@neon.cfirst\endcsname{43}
\expandafter\def\csname n@neon.cref\endcsname{50}
\expandafter\def\csname n@neon.drops\endcsname{18}
\expandafter\def\csname n@neon.first\endcsname{0.81}
\expandafter\def\csname n@neon.frozen\endcsname{34}
\expandafter\def\csname n@neon.gain\endcsname{0.14}
\expandafter\def\csname n@neon.min\endcsname{232}
\expandafter\def\csname n@neon.ncalls\endcsname{122}
\expandafter\def\csname n@neon.over200\endcsname{120}
\expandafter\def\csname n@neon.runs\endcsname{124}
\expandafter\def\csname n@neon.versions\endcsname{7}
\expandafter\def\csname n@nocurve.list\endcsname{2 of Neon, 9 of DeepSeek 1214, 3 of DeepSeek 1017}
\expandafter\def\csname n@opus.cfirst\endcsname{28}
\expandafter\def\csname n@opus.cref\endcsname{40}
\expandafter\def\csname n@opus.drops\endcsname{4}
\expandafter\def\csname n@opus.fbmost\endcsname{7}
\expandafter\def\csname n@opus.fbpct\endcsname{6}
\expandafter\def\csname n@opus.fbruns\endcsname{8}
\expandafter\def\csname n@opus.fbsteps\endcsname{1{,}446}
\expandafter\def\csname n@opus.ncalls\endcsname{123}
\expandafter\def\csname n@opus.nofb.mean\endcsname{0.91}
\expandafter\def\csname n@opus.nofb.n\endcsname{116}
\expandafter\def\csname n@opus.runs\endcsname{124}
\expandafter\def\csname n@opus.steps\endcsname{24{,}449}
\expandafter\def\csname n@opus56.best\endcsname{75}
\expandafter\def\csname n@opus56.cc337\endcsname{94}
\expandafter\def\csname n@opus56.cc354\endcsname{30}
\expandafter\def\csname n@opus56.cfirst\endcsname{37}
\expandafter\def\csname n@opus56.cref\endcsname{42}
\expandafter\def\csname n@opus56.drops\endcsname{10}
\expandafter\def\csname n@opus56.fbruns\endcsname{four}
\expandafter\def\csname n@opus56.first\endcsname{0.88}
\expandafter\def\csname n@opus56.mean\endcsname{1.01}
\expandafter\def\csname n@opus56.mean3\endcsname{1.014}
\expandafter\def\csname n@opus56.ncalls\endcsname{124}
\expandafter\def\csname n@opus56.nofb.mean\endcsname{1.016}
\expandafter\def\csname n@opus56.nofb.n\endcsname{120}
\expandafter\def\csname n@opus56.versions\endcsname{5}
\expandafter\def\csname n@p.fable.neon.l\endcsname{48}
\expandafter\def\csname n@p.fable.neon.w\endcsname{34}
\expandafter\def\csname n@p.neon.sol.l\endcsname{29}
\expandafter\def\csname n@p.neon.sol.w\endcsname{68}
\expandafter\def\csname n@pending.note\endcsname{}
\expandafter\def\csname n@ref.med\endcsname{0.73}
\expandafter\def\csname n@ref.q25\endcsname{0.59}
\expandafter\def\csname n@ref.q75\endcsname{0.82}
\expandafter\def\csname n@rg.big\endcsname{11}
\expandafter\def\csname n@rg.bigmax\endcsname{100}
\expandafter\def\csname n@rg.bigmin\endcsname{2}
\expandafter\def\csname n@rg.diff\endcsname{127}
\expandafter\def\csname n@rg.exact\endcsname{1112}
\expandafter\def\csname n@rg.small\endcsname{116}
\expandafter\def\csname n@rg.tasks\endcsname{54}
\expandafter\def\csname n@rg.total\endcsname{1{,}239}
\expandafter\def\csname n@rg.zero\endcsname{2}
\expandafter\def\csname n@rho.max\endcsname{0.86}
\expandafter\def\csname n@rho.min\endcsname{0.72}
\expandafter\def\csname n@sol.c90\endcsname{49}
\expandafter\def\csname n@sol.calls\endcsname{388}
\expandafter\def\csname n@sol.cfirst\endcsname{11}
\expandafter\def\csname n@sol.cref\endcsname{19}
\expandafter\def\csname n@sol.drops\endcsname{31}
\expandafter\def\csname n@sol.nofb.mean\endcsname{0.94}
\expandafter\def\csname n@sonnet.cfirst\endcsname{41}
\expandafter\def\csname n@sonnet.cref\endcsname{63}
\expandafter\def\csname n@sonnet.drops\endcsname{3}
\expandafter\def\csname n@sonnet.ncalls\endcsname{123}
\expandafter\def\csname n@sonnet.nofb.mean\endcsname{0.90}
\expandafter\def\csname n@sp.max\endcsname{0.73}
\expandafter\def\csname n@sp.maxpair\endcsname{Opus 5.5 and Sonnet}
\expandafter\def\csname n@sp.min\endcsname{-0.10}
\expandafter\def\csname n@sp.minpair\endcsname{Astra 6.3 and DeepSeek 1017}
\expandafter\def\csname n@sp.npairs\endcsname{45}
\expandafter\def\csname n@beh.prac.max\endcsname{100}
\expandafter\def\csname n@beh.prac.min\endcsname{92}
\expandafter\def\csname n@beh.static.max\endcsname{0.28}
\expandafter\def\csname n@beh.steps.dpsk\endcsname{3}
\expandafter\def\csname n@beh.steps.opus\endcsname{8}
\expandafter\def\csname n@beh.steps.opus56\endcsname{3}
\expandafter\def\csname n@beh.tp.astra.early\endcsname{0.87}
\expandafter\def\csname n@beh.tp.astra.late\endcsname{0.57}
\expandafter\def\csname n@beh.tp.share\endcsname{16}
\expandafter\def\csname n@beh.tp.with\endcsname{0.75}
\expandafter\def\csname n@beh.tp.without\endcsname{0.86}
\expandafter\def\csname n@ci.astra.a62\endcsname{0.05 [0.02, 0.09]}
\expandafter\def\csname n@ci.astra.opus56\endcsname{0.02 [$-$0.00, 0.04]}
\expandafter\def\csname n@ci.neon.sol\endcsname{0.01 [$-$0.02, 0.04]}
\expandafter\def\csname n@ci.opus56.a62\endcsname{0.04 [0.00, 0.07]}
\expandafter\def\csname n@ci.opus56.opus\endcsname{0.10 [0.07, 0.13]}
\expandafter\def\csname n@ci.sonnet.ds14\endcsname{0.06 [0.04, 0.08]}
\expandafter\def\csname n@cost.max\endcsname{75}
\expandafter\def\csname n@cost.min\endcsname{0.46}
\expandafter\def\csname n@dec.a62\endcsname{59}
\expandafter\def\csname n@dec.astra\endcsname{30}
\expandafter\def\csname n@dec.ds14\endcsname{7}
\expandafter\def\csname n@dec.neon\endcsname{12}
\expandafter\def\csname n@down.astra\endcsname{50}
\expandafter\def\csname n@downup.astra\endcsname{45}
\expandafter\def\csname n@ex.good.fid\endcsname{1.00}
\expandafter\def\csname n@ex.good.task\endcsname{radar-nowcasting}
\expandafter\def\csname n@fin.above\endcsname{31}
\expandafter\def\csname n@held.maxdiff\endcsname{0.01}
\expandafter\def\csname n@held.n\endcsname{115}
\expandafter\def\csname n@ins.ch.runs\endcsname{1{,}069}
\expandafter\def\csname n@ins.fid.language\endcsname{$-$0.02}
\expandafter\def\csname n@ins.res.big\endcsname{94}
\expandafter\def\csname n@ins.res.small\endcsname{65}
\expandafter\def\csname n@ins.stab50\endcsname{0.90}
\expandafter\def\csname n@ins.step.early\endcsname{0.0063}
\expandafter\def\csname n@ins.step.late\endcsname{0.0018}
\expandafter\def\csname n@ins.step.late01\endcsname{79}
\expandafter\def\csname n@ins.tk.fid\endcsname{0.94}
\expandafter\def\csname n@lab.agents\endcsname{nine}
\expandafter\def\csname n@lab.agree\endcsname{92}
\expandafter\def\csname n@lab.double\endcsname{1{,}694}
\expandafter\def\csname n@lab.kappa\endcsname{0.89}
\expandafter\def\csname n@rel.agents\endcsname{ten}
\expandafter\def\csname n@rel.inindex\endcsname{nine}
\expandafter\def\csname n@rel.n\endcsname{ten}
\expandafter\def\csname n@rel.note\endcsname{}
\expandafter\def\csname n@rel.runs\endcsname{100}
\expandafter\def\csname n@rep.agent\endcsname{264}
\expandafter\def\csname n@rep.check\endcsname{164}
\expandafter\def\csname n@rep.d.a62\endcsname{0.010 [0.002, 0.023]}
\expandafter\def\csname n@rep.d.neon\endcsname{$-$0.019 [$-$0.048, 0.000]}
\expandafter\def\csname n@rep.differ\endcsname{434}
\expandafter\def\csname n@rep.l33\endcsname{12}
\expandafter\def\csname n@rep.l9\endcsname{37}
\expandafter\def\csname n@rep.long\endcsname{108}
\expandafter\def\csname n@rep.nruns\endcsname{1{,}224}
\expandafter\def\csname n@rep.p1\endcsname{97}
\expandafter\def\csname n@rep.p129\endcsname{3}
\expandafter\def\csname n@rep.p33\endcsname{13}
\expandafter\def\csname n@rep.p9\endcsname{41}
\expandafter\def\csname n@rep.runs\endcsname{1{,}129}
\expandafter\def\csname n@rep.s2\endcsname{0.07}
\expandafter\def\csname n@rep.s33\endcsname{0.003}
\expandafter\def\csname n@trace.broken\endcsname{104}
\expandafter\def\csname n@trace.labruns\endcsname{1{,}081}
\expandafter\def\csname n@trace.missing\endcsname{2 of Astra~6.3, 1 of Opus~5.6, 3 of Astra~6.2, 18 of Neon, 1 of Sol, 1 of Opus~5.5, 3 of Sonnet, 3 of DeepSeek~1214, 4 of DeepSeek~1017}
\expandafter\def\csname n@trace.runs\endcsname{1{,}204}
\expandafter\def\csname n@up.astra\endcsname{77}
\expandafter\def\csname n@mi.agree\endcsname{93}
\expandafter\def\csname n@mi.c.coastal.ds14\endcsname{0.89}
\expandafter\def\csname n@mi.c.coastal.sol\endcsname{0.97}
\expandafter\def\csname n@mi.c.gulf.first\endcsname{0.75}
\expandafter\def\csname n@mi.c.gulf.joint\endcsname{1.00}
\expandafter\def\csname n@mi.c.gulf.opus\endcsname{0.96}
\expandafter\def\csname n@mi.c.gulf.opus56\endcsname{1.25}
\expandafter\def\csname n@mi.cases\endcsname{1{,}422}
\expandafter\def\csname n@mi.ex.a62.a\endcsname{0.94}
\expandafter\def\csname n@mi.ex.a62.b\endcsname{0.57}
\expandafter\def\csname n@mi.ex.dpsk\endcsname{0.64}
\expandafter\def\csname n@mi.full.opus56\endcsname{79}
\expandafter\def\csname n@mi.full.sonnet\endcsname{46}
\expandafter\def\csname n@mi.g.stmt.hinted.gap\endcsname{31}
\expandafter\def\csname n@mi.g.stmt.hinted.n\endcsname{215}
\expandafter\def\csname n@mi.g.stmt.notstated.gap\endcsname{48}
\expandafter\def\csname n@mi.g.stmt.notstated.hi\endcsname{52}
\expandafter\def\csname n@mi.g.stmt.notstated.lo\endcsname{43}
\expandafter\def\csname n@mi.g.stmt.stated.gap\endcsname{15}
\expandafter\def\csname n@mi.g.stmt.stated.hi\endcsname{35}
\expandafter\def\csname n@mi.g.stmt.stated.lo\endcsname{1}
\expandafter\def\csname n@mi.g.stmt.stated.n\endcsname{13}
\expandafter\def\csname n@mi.k.opus\endcsname{75}
\expandafter\def\csname n@mi.k.opus56\endcsname{88}
\expandafter\def\csname n@mi.n\endcsname{360}
\expandafter\def\csname n@mi.o.check\endcsname{23}
\expandafter\def\csname n@mi.o.poortest\endcsname{14}
\expandafter\def\csname n@mi.o.untested\endcsname{15}
\expandafter\def\csname n@mi.o.weakform\endcsname{48}
\expandafter\def\csname n@mi.q.map\endcsname{98}
\expandafter\def\csname n@mi.q.why\endcsname{99}
\expandafter\def\csname n@mi.r.bugn\endcsname{3}
\expandafter\def\csname n@mi.real\endcsname{1{,}108}
\expandafter\def\csname n@mi.t.agree\endcsname{98}
\expandafter\def\csname n@mi.t.ideas\endcsname{19}
\expandafter\def\csname n@mi.t.rhi\endcsname{38}
\expandafter\def\csname n@mi.t.rlo\endcsname{2}
\expandafter\def\csname n@mi.t.tasks\endcsname{17}
\expandafter\def\csname n@mi.tu.astra\endcsname{76}
\expandafter\def\csname n@mi.tu.opus56\endcsname{55}
\expandafter\def\csname n@mi.u.astra\endcsname{75}
\expandafter\def\csname n@mi.u.d.opus56\endcsname{23}
\expandafter\def\csname n@mi.u.hi.opus56\endcsname{34}
\expandafter\def\csname n@mi.u.lo.opus56\endcsname{11}
\expandafter\def\csname n@mi.u.n\endcsname{132}
\expandafter\def\csname n@mi.u.opus\endcsname{41}
\expandafter\def\csname n@mi.u.opus56\endcsname{77}
\expandafter\def\csname n@mi.when.med.astra\endcsname{6}
\expandafter\def\csname n@mi.when.med.opus56\endcsname{18}
\expandafter\def\csname n@mi.when.n.astra\endcsname{108}
\expandafter\def\csname n@mi.when.n.opus56\endcsname{102}
\expandafter\def\csname n@mi.why.weakform.dpsk\endcsname{19}
\expandafter\def\csname n@mi.why.weakform.ds14\endcsname{14}
\expandafter\def\csname n@mi.why.weakform.opus\endcsname{17}
\expandafter\def\csname n@mi.why.weakform.opus56\endcsname{3}
\expandafter\def\csname n@sii.n\endcsname{124}
\expandafter\def\csname n@sii.boot\endcsname{1{,}000}
\expandafter\def\csname n@sii.gap12\endcsname{20}
\expandafter\def\csname n@sii.spread\endcsname{723}
\expandafter\def\csname n@sii.astra\endcsname{1112}
\expandafter\def\csname n@sii.opus56\endcsname{1092}
\expandafter\def\csname n@sii.g.mac\endcsname{24}
\expandafter\def\csname n@sii.g.p\endcsname{21}
\expandafter\def\csname n@sii.g.cam\endcsname{9}
\expandafter\def\csname n@sii.g.eae\endcsname{16}
\expandafter\def\csname n@sii.g.b\endcsname{12}
\expandafter\def\csname n@sii.g.e\endcsname{24}
\expandafter\def\csname n@sii.g.m\endcsname{12}
\expandafter\def\csname n@sii.g.sah\endcsname{6}
\expandafter\def\csname n@sii.rob.all.n\endcsname{126}
\expandafter\def\csname n@sii.rob.weak.n\endcsname{120}
\expandafter\def\csname n@sii.rob.shift\endcsname{19}
\expandafter\def\csname n@sii.rob.weak.k\endcsname{four}
\expandafter\def\csname n@sii.profhw\endcsname{161}
\expandafter\def\csname n@ford.nat\endcsname{79}
\expandafter\def\csname n@ford.eng\endcsname{27}
\expandafter\def\csname n@ford.med\endcsname{12}
\expandafter\def\csname n@ford.soc\endcsname{4}
\expandafter\def\csname n@ford.hum\endcsname{2}
\expandafter\def\csname n@ford.natengshare\endcsname{85}
\expandafter\def\csname n@ford.nsub\endcsname{17}
\expandafter\def\csname n@loss.astra.all.h\endcsname{7}
\expandafter\def\csname n@loss.opus56.all.h\endcsname{10}
\expandafter\def\csname n@loss.ds14.all.h\endcsname{67}
\expandafter\def\csname n@loss.dpsk.all.h\endcsname{81}
\expandafter\def\csname n@loss.heavy\endcsname{0.2}
\expandafter\def\csname n@loss.chi\endcsname{21.3}
\expandafter\def\csname n@loss.df\endcsname{45}
\expandafter\def\csname n@loss.p\endcsname{0.53}
\expandafter\def\csname n@loss.maxres\endcsname{1.5}
\expandafter\def\csname n@loss.rate.earth\endcsname{38}
\expandafter\def\csname n@loss.rate.phys\endcsname{16}
\newcommand{\N}[1]{\ifcsname n@#1\endcsname\csname n@#1\endcsname\else\GenericError{}{Missing number #1}{}{}\fi}
\newcommand{\hd}[1]{\textcolor{muted}{#1}}
\newcommand{\bodyfigw}{\textwidth}
\newcolumntype{Y}{>{\raggedright\arraybackslash}X}

\icmltitlerunning{Science Intelligence Index: How AI Agents Improve Scientific Programs}

\begin{document}

\thispagestyle{empty}
\suppressfloats[t]
\begingroup
\setlength{\parskip}{0pt}
{\fontsize{28}{31}\selectfont\bfseries\color{ink}Science Intelligence Index\par}
\vspace{4pt}
{\fontsize{19.5}{22.5}\selectfont\bfseries\color{ink}%
Measuring How AI Agents Discover, Test,\\
and Improve Scientific Programs\par}
\vspace{12pt}
{\sffamily\fontsize{11.8}{14}\selectfont\bfseries Hejia Geng$^{1*}$\qquad Zesen Huang$^{2*}$\par}
\vspace{4pt}
{\sffamily\fontsize{10}{12}\selectfont\color{slate}%
$^{1}$Embedding Labs\quad $^{2}$University of California, Los Angeles\quad $^{*}$Equal contribution\par
Correspondence to Hejia Geng\enspace
\href{mailto:hejia@embedding.studio}{hejia@embedding.studio}\par}
\endgroup
\vspace{4pt}
{\color{sea}\rule{\linewidth}{1pt}}\par

\begin{abstract}
Can language model agents discover patterns through their own experiments and turn them into programs that work on unseen data, without human guidance during a run?
The Science Intelligence Index (\bench) compares \N{n.agentsw} agents on \N{n.tasks} scientific and engineering tasks across \N{n.fields} fields. Agents can test programs on practice data for up to four hours. We independently scored \N{n.vgraded} intermediate versions and \N{n.runs} final submissions on sealed data.
Across \N{mi.n} ideas identified by comparing runs, the largest gap in adoption between the top and bottom three agents arose when the task gave no hint of the idea (\N{mi.g.stmt.notstated.gap} percentage points).
Even among ideas the agents tried, the top three implemented 80\% in full and the bottom three 46\%.
Some useful patterns reflected how the data were made. Removing \N{mi.t.tasks} tasks flagged for such patterns reduced the \N{sii.gap12}-point lead of GPT~6.3 Astra over Claude Opus~5.6 to a near tie.
These results show how the design of an experiment and the way an agent implements its findings can matter even when two agents notice the same pattern.
\end{abstract}

\vspace{9pt}
\noindent\begin{minipage}{\linewidth}
\captionsetup{type=figure,hypcap=false}
\centering
\includegraphics[width=\linewidth]{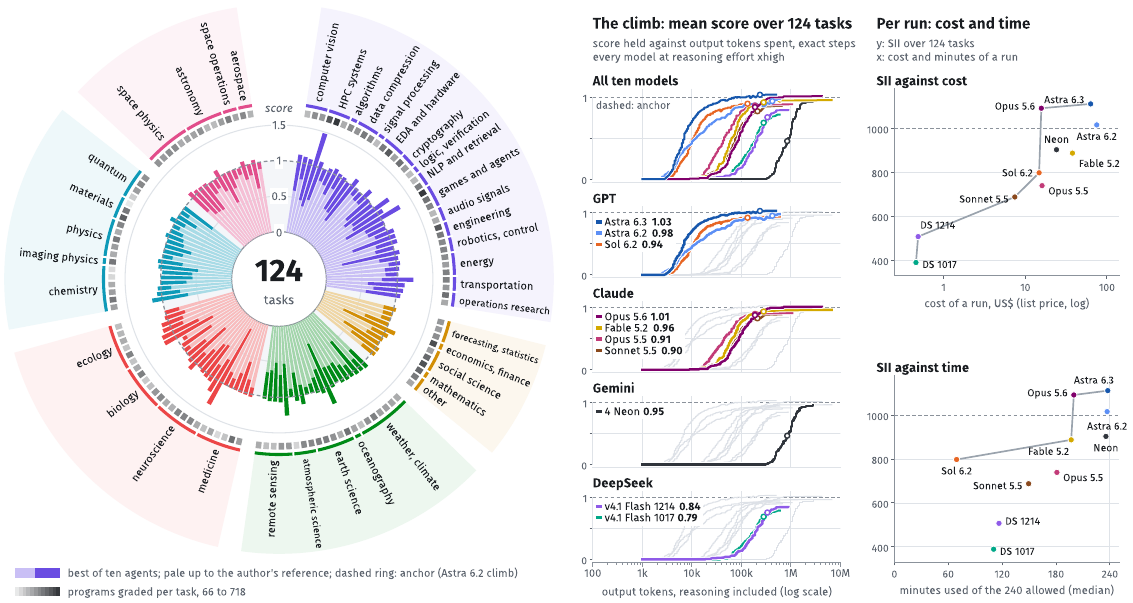}
\caption{\textbf{The \N{n.tasks} tasks of \bench.} Each spoke shows the best agent score on one task. The pale segment marks the author's reference, the dashed circle the climb ($s=1$), and the grey band the volume of grading. Centre panels track mean sealed scores against output tokens. Open circles mark when half the runs had stopped. Right panels compare ratings, cost and time.}
\label{fig:landing}
\end{minipage}\par
\clearpage

\section{Introduction}
\label{sec:intro}

Two agents mapping the Gulf Stream noticed that a simple model of ocean currents could predict how a front would move. One agent used that model to adjust a map it had already made. The other used it to construct the map itself. After about three and a half hours each, the programs differed sharply on unseen data.

\emph{Can a language model agent discover a regularity through its own experiments and turn that discovery into a solution that works on unseen data?} We study this question in a setting where a person specifies a problem and a metric, then offers no further guidance. The agent decides what to measure, which hypothesis to test and when to abandon a promising direction.

Program search has produced new results in mathematics and algorithm design~\citep{funsearch,alphaevolve}. For empirical problems, the data available during search can give misleading feedback. A program can exploit the practice sample or inherit a property of the data generator. Even a sound idea can appear useless when tested in a poor implementation. A final score alone leaves these explanations hard to distinguish.

We introduce the Science Intelligence Index (\bench), an Elo-scale rating based on pairwise comparisons of programs on sealed inputs. We build \N{n.tasks} tasks that let agents run their own experiments, from turbine placement to sea-level prediction. We then link the scores of successive programs to evidence in the run logs. This lets us ask when an idea appeared, how the agent tested it and what survived in the submitted code.

The strongest and weakest agents differed most in their use of ideas the instructions left unstated. They also differed after trying an idea. We examine both differences, then ask how far the rankings depend on patterns specific to a dataset.
The project page at \url{https://scienceintelligence.org/rsi} provides task descriptions, scores and selected trajectories.

\section{Measuring scientific optimization}
\label{sec:bench}

\subsection{The problem}
\label{sec:what}

A task $q$ specifies an input space $\mathcal{X}$ with a distribution $\mathcal{D}$, a metric $m(f, S)$ that turns the
outputs of a program $f$ on a set of inputs $S \subset \mathcal{X}$ into one number (higher is better, after a sign change where
needed), two disjoint samples from $\mathcal{D}$, a practice set $S_{\mathrm{vis}}$ and a sealed set $S_{\mathrm{hid}}$, and an
inherited program $f_0$. An agent $A$ with budget $T$ produces a sequence of programs $f_1, \dots, f_K$. Between them it may
evaluate a program on the practice set using the \emph{Visible check}, $y_k = m(f_k, S_{\mathrm{vis}})$. It never
observes the sealed score $y^*_k = m(f_k, S_{\mathrm{hid}})$. At the end it submits $\hat f = A(q, f_0, S_{\mathrm{vis}}, T)$.
The goal is a high sealed score $m(\hat f, S_{\mathrm{hid}})$, which estimates the program's quality on $\mathcal{D}$.

A practice score estimates performance on new cases. An agent that repeatedly chooses programs on the same sample can adapt to that sample~\citep{dwork2015reusable}. After the run ends we can compare the direction of each measured change on the two sets. The agent never receives the sealed scores.

\paragraph{Three observations at different scales.}
Each agent receives one final score per task. For an evaluated revision we can compare two measurements, one on each sample. An idea can span several revisions or disappear before any program is saved. Keeping these units separate lets us ask whether an observed improvement survived submission without assigning it to a single line of code.

\newstudy
\subsection{A worked example from ocean mapping}
\begin{figure}[!ht]\centering
\includegraphics[width=\linewidth]{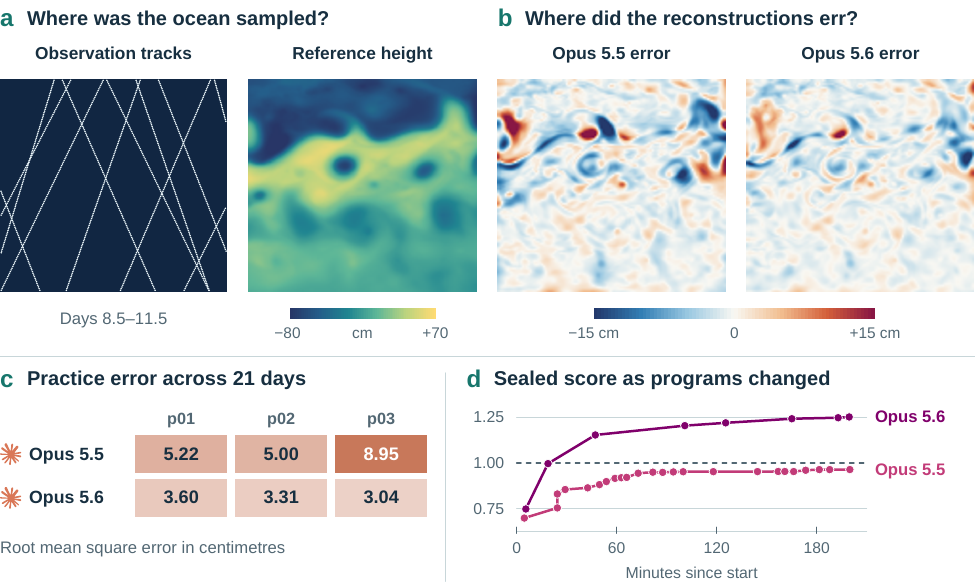}
\caption{\textbf{Two ways to reconstruct a moving ocean front.} \panel{a}, Simulated observations near day 10 and the reference sea surface height on that day (practice window p01). \panel{b}, Reconstruction minus reference, on a shared scale. \panel{c}, Error over each 21-day practice window in an offline replay of the two submitted programs. \panel{d}, Original sealed scores of saved versions. The dashed line is the climb. Practice errors and sealed scores use different metrics.}
\label{fig:ocean}\end{figure}

\paragraph{The decision in the ocean task.}
The agents had to reconstruct daily sea surface height from sparse simulated observations. Tracks cover only part of the region each day. Water moves between passes, so yesterday's measurements constrain today's map. The question is how to use that constraint (Figure~\ref{fig:ocean}).

Opus~5.5 first estimated the field statistically and then applied a dynamical filter. Opus~5.6 fitted observations, a statistical prior and ocean dynamics together. In the latter run, one revision raised the sealed score from \N{mi.c.gulf.first} to \N{mi.c.gulf.joint}. The two agents finished at \N{mi.c.gulf.opus} and \N{mi.c.gulf.opus56}, respectively, on a scale where 1 marks a fixed reference search.

\paragraph{Where the maps differ.}
We replayed both submitted programs on all three public practice windows. For each window we computed the root mean square error across 21 daily maps, with equal weight for every grid cell and day. In the first window it fell from 5.22 to 3.60\,cm. The residual maps show where the change mattered, particularly along the front. The two programs differ in other respects as well. This comparison illustrates their choices and leaves the effect of any single design change unresolved.

The practice windows were available during development. Our comparison of agents therefore uses the original sealed scores. The replay helps interpret the spatial pattern of errors and leaves the official benchmark results unchanged.

\newstudy
\subsection{Scoring}
\label{sec:scoring}

Each task records two earlier results. The \emph{reference} is the best solution the task's author found while building it. The
\emph{climb} is the best of up to eight rounds (four on \N{anchor.r4} of the \N{n.tasks} tasks) in which GPT~6.2 Astra at reasoning effort
xhigh, without web search, improved on the author's solution with every earlier submission and its sealed score in view. With
$m_0 = m(f_0, S_{\mathrm{hid}})$ and $m_c$ the sealed metric of the climb, the score of a program is
\begin{equation}
  s(f) = 1 - \frac{m_c - m(f, S_{\mathrm{hid}})}{m_c - m_0},
\end{equation}
where the fraction is the share of the gap to the climb that remains. The inherited program scores 0. The climb scores 1. Scores can exceed 1 whenever a program beats the climb. The author's reference has a median score of \N{ref.med} (quartiles \N{ref.q25} and \N{ref.q75}). We distinguish the climb from the single GPT~6.2 Astra run that starts from the inherited program under the same conditions as its peers.

\paragraph{From programs to ratings.}
Each task contributes one comparison per pair of agents. A fixed player with $s=1$ also competes on every task. The higher score wins. A difference of at most $1/60$ in $s$ counts as a draw, worth half a win to each side. We fit a Bradley--Terry model~\citep{bradley1952rank,hunter2004mm} on the Elo scale~\citep{elo1978rating}, fixing the climb at 1000. A 400-point difference corresponds to fitted odds of ten to one. This joint fit gives every task equal weight and is independent of arrival order~\citep{chiang2024chatbot}. The scale imposes no fixed rating ceiling.

\paragraph{Units for analysing changes.}
We also express a change in units of the author's gain over $f_0$, called \emph{reference gains}. This unit is useful for comparing small steps with earlier analyses. Its size relative to the climb varies by task. Appendix~\ref{app:results} reports a separate sensitivity comparison using a draw threshold on this scale.

\subsection{Which problems qualify?}
\label{sec:qualify}

We require a program that runs on new inputs under fixed resource limits, a deterministic scalar metric, and separate practice and sealed samples from the same source. The starting program must leave room for improvement. We seek problems with no known attainable optimum under the budget.

\paragraph{Screening.}
Of \N{n.ran} tasks evaluated, we set aside \N{n.dropw}. On \N{n.dropsatw}, most agents reached the metric's maximum. On two, the median within-run rank correlation between practice and sealed scores was nonpositive. Two more used different metrics for practice and grading. We retained ties below a known maximum, where further improvement may still be possible.
Putting back the two mismatched tasks (\N{sii.rob.all.n} tasks), or leaving out the \N{sii.rob.weak.k} whose check is weak ($\rho<0.5$, \N{sii.rob.weak.n}
tasks), keeps the order of all ten agents and moves no rating by more than \N{sii.rob.shift} points.

\paragraph{What the anchor controls.}
The climb gives a common target for comparing programs with very different metrics. It also had access to information withheld from the agents. A score above 1 means that a run surpassed this particular search. It establishes neither optimality nor superiority to an expert working under a different budget.
\newstudy
\subsection{Building the tasks}
\label{sec:pipeline}

An author specifies a metric, prepares separate practice and sealed cases, and provides a working program and a stronger reference. We use the RSI-Exam harness~\citep{ye2026rsiexam} to package the practice check, version history and isolated grader. The search that defines the climb starts from the reference. The evaluated agents receive only the simpler starting program.

A pilot exposes failures that inspection alone can miss. Two tasks pooled errors across groups during practice but weighted groups equally during grading. On a third, the practice check gave a median rank correlation of \N{ins.fid.language} with sealed performance. We used observed runs in screening, so the reported results describe the selected tasks.

The final set spans six broad areas and \N{n.fields} fields (Figure~\ref{fig:landing}). The release includes \N{rel.inindex} scored tasks and one excluded example with a mismatched check. Results on the \N{held.n} unreleased tasks provide a separate comparison for future evaluations (Appendix~\ref{app:release}).

\begin{figure}[!ht]\centering
\includegraphics[width=\linewidth]{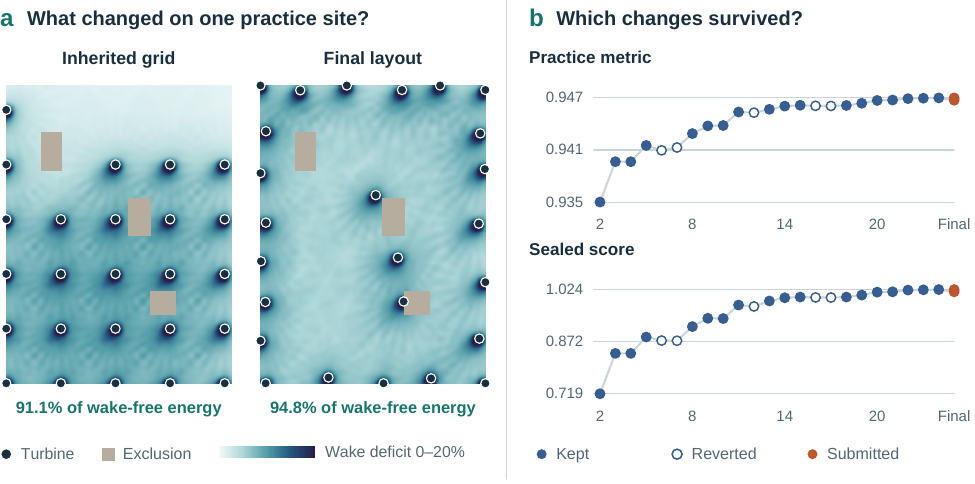}
\caption{\textbf{Turbine placement from one experiment to the next.} \panel{a}, Layouts on the same practice site before and after Astra 6.3 optimized turbine positions. Shading gives wind-speed loss averaged over wind directions. \panel{b}, The practice metric and sealed score for the same saved versions, starting at version 2. The last point is the submission. A hollow circle marks a change that the agent reverted.}
\label{fig:windstudy}\end{figure}

\paragraph{A check the agent can run.}
On a wind farm, one turbine changes the flow reaching the next. The starting grid ignores wind direction. On the practice site in Figure~\ref{fig:windstudy}, Astra~6.3 moved turbines towards the boundary and staggered rows. The layout retained 94.8\% of the energy the turbines would produce without wakes, up from 91.1\%. The practice score in the right panel aggregates many sites. We grade on 36 new batches of sites.

\paragraph{Why save a history?}
The final layout conceals six reversals. We can reconstruct them because the agent recorded each program's parent. A failed experiment remains informative even if none of its code survived into the final program.
\newstudy
\section{Experimental design}
\label{sec:setup}

\paragraph{Agents and budgets.}
We evaluate each model with its software and stopping policy~\citep{swe-agent,kapoor2025hal}. Codex runs both Astras and Sol. Claude Code runs both Opus versions, Sonnet, Fable and two DeepSeek builds. Gemini~4 Neon uses \texttt{agy}. Each agent gets one scored run per task, up to 240 minutes and ten million output tokens on a fresh eight-vCPU machine. All use xhigh reasoning effort with web search disabled. The mean list-price cost per run ranges from \$\N{cost.min} to \$\N{cost.max} across systems (Appendix~\ref{app:cost}).

\paragraph{Version histories.}
Of \N{n.versions} distinct intermediate versions, we graded \N{n.vgraded}. With the \N{n.runs} final submissions this gives \N{n.programs} program scores. For the time curves we retain up to 30 intermediate versions per run (Appendix~\ref{app:grading}). We can trace \N{trace.runs} final submissions back to the inherited program through logged parent links. We check the grader on the reference program and report sensitivity to machine type in Appendix~\ref{app:host}.

\begin{table}[!ht]
\caption{\textbf{What each analysis counts.} A single task contributes one run per agent. Program and idea counts describe repeated observations within those runs.}
\label{tab:units}
\centering\small
\begin{tabular*}{\textwidth}{@{\extracolsep{\fill}}lrll@{}}
\toprule
Analysis & Count & Unit & Inclusion rule \\
\midrule
Index & \N{n.runs} & Final programs & All ten agents on 124 tasks \\
Version scores & \N{n.vgraded} & Intermediate programs & Distinct and graded \\
Search paths & \N{trace.runs} & Runs & Traceable to the starter \\
Selection replay & 1,224 & Runs & Comparable scored alternatives \\
Idea labels & 3,600 & Agent--idea pairs & 360 ideas across all agents \\
\bottomrule
\end{tabular*}
\end{table}

\paragraph{Identifying ideas.}
GPT~6.2 Sol compared the ten runs on each task and identified up to three ideas that helped explain score differences. This first pass could see the scores. A separate pass used only commands, outputs and code, with scores, agent names and visible reasoning removed. The two passes agreed on whether the final program used an idea in \N{mi.agree}\% of cases. We use the second pass to measure adoption. The initial selection still favours ideas associated with high scores.

\paragraph{Measuring adoption.}
An idea receives one point for full use in the final program, half a point for partial use and zero otherwise. We distinguish an idea tried and dropped from evidence the agent saw without acting on it and from an idea with no trace in the log. This coding describes observable actions. It cannot recover every thought an agent had. Appendix~\ref{app:micro} gives the labelling procedure.

\paragraph{Uncertainty.}
We resample tasks, retaining all agents and observations for each sampled task. Unless indicated otherwise, intervals are 95\% task bootstrap intervals~\citep{efron1979bootstrap}. They measure sensitivity to task composition. A single run per agent and task leaves run-to-run variation unknown.

\paragraph{Model fallback and hardware.}
Older models supplied part of eight Opus~5.5 runs and all steps in four counted Opus~5.6 runs. We retain those runs to describe the observed agent systems. In a separate check, we exclude the four tasks from every system. On time-sensitive programs the grading host can also affect the result. Appendix~\ref{app:protocol} reports the fallback and regrading checks.
\newstudy
\section{What separates the agents?}
\label{sec:results}
\begin{figure}[!ht]\centering
\includegraphics[width=\linewidth]{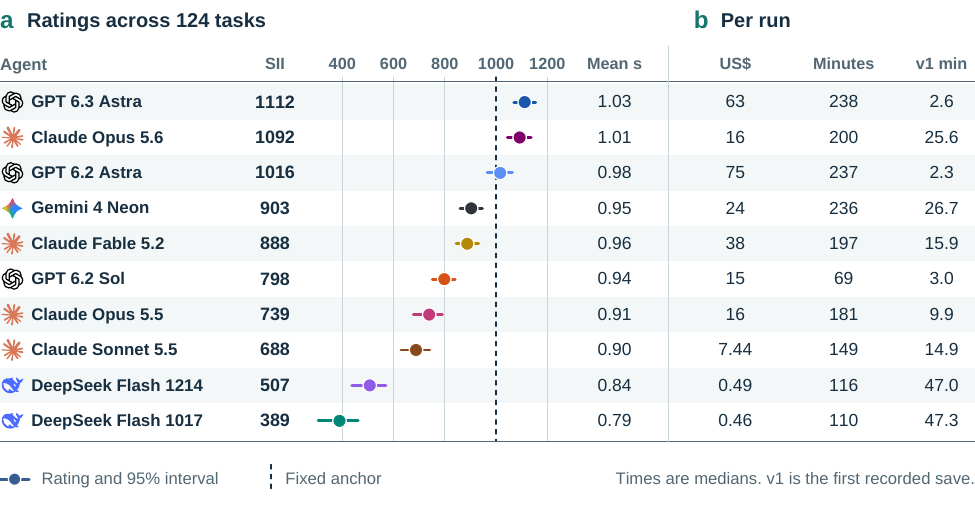}
\caption{\textbf{System ratings and resources.} \panel{a}, SII with 95\% intervals from \N{sii.boot} task resamples. Mean $s$ is the average final score on the climb scale. \panel{b}, Mean list-price cost in US dollars, median run duration and median time to first recorded intermediate version where available. All ten systems attempted the same \N{n.tasks} tasks.}
\label{fig:ranking}\end{figure}

\subsection{Scores on unseen data}
\label{sec:usable}

The ten ratings span \N{sii.spread} points (Figure~\ref{fig:ranking}). GPT~6.3 Astra scores \N{sii.astra} and Claude Opus~5.6 scores \N{sii.opus56}. Their mean final scores are \N{astra.mean} and \N{opus56.mean}. Both agents exceed the author's reference on 123 of 124 tasks. The climb is harder to reach. Astra reaches or exceeds it on 85 tasks and Opus on 81.

\paragraph{How close are the leaders?}
In direct comparisons on the rating scale, Astra wins 35 tasks, draws 57 and loses 32 against Opus. The rating also reflects each agent's results against the rest of the field. In 824 of \N{sii.boot} task resamples, Astra ranked higher. The paired 95\% interval for the rating difference runs from $-26$ to $+67$ points. The observed lead is sensitive to which tasks enter the index.

\paragraph{How much does the comparison cost?}
At list prices the mean run cost about \$63 for Astra and \$16 for Opus. Their median durations were 238 and 200 minutes. Costs depend on the model, how often the agent calls it and how the service prices cached inputs. Appendix~\ref{app:cost} reports these quantities separately.

\paragraph{What a rating leaves out.}
Gemini~4 Neon ranks above Claude Fable~5.2 despite a slightly lower mean score. A pairwise rating rewards a narrow win as much as a large one. For a laboratory that cares about the magnitude of a shortfall, this distinction matters. Section~\ref{sec:loss} therefore also reports the number of large losses. Table~\ref{tab:sii} gives field profiles. Their median interval half-width is \N{sii.profhw} points, which limits comparisons within individual fields.

\newstudy
\subsection{Ideas the task did not supply}
\label{sec:good}
\begin{figure}[!ht]\centering
\includegraphics[width=\linewidth]{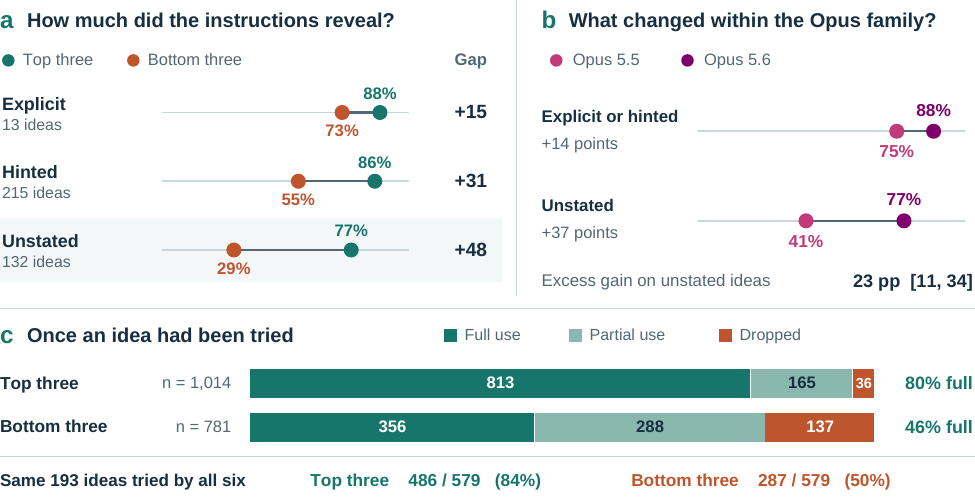}
\caption{\textbf{From an opportunity to a working implementation.} \panel{a}, Mean adoption, with half credit for partial use, in the three highest- and three lowest-rated systems. Gaps are percentage points. \panel{b}, Change between Opus versions and the difference between those changes with its 95\% interval. \panel{c}, Among recorded attempts, counts of full, partial and discarded implementations. The last row restricts both groups to identical ideas.}
\label{fig:adoption}\end{figure}

Of the \N{mi.n} key ideas, \N{mi.g.stmt.stated.n} were explicit, \N{mi.g.stmt.hinted.n} were hinted at and \N{mi.u.n} went unmentioned. Examples include a periodic residual or correlations between neighbouring cells.

\paragraph{Adoption depends on the cue.}
The mean adoption gap between the three highest- and three lowest-rated agents grew from \N{mi.g.stmt.stated.gap} percentage points for explicit ideas to \N{mi.g.stmt.hinted.gap} for hinted ideas and \N{mi.g.stmt.notstated.gap} for unstated ones (Figure~\ref{fig:adoption}a). The explicit group was small, with a 95\% interval of \N{mi.g.stmt.stated.lo} to \N{mi.g.stmt.stated.hi} points. The interval for unstated ideas was \N{mi.g.stmt.notstated.lo} to \N{mi.g.stmt.notstated.hi}. The three groups contain different ideas, so these comparisons cannot predict the effect of rewriting a prompt.

\paragraph{The change within a model family.}
Opus~5.5 and 5.6 provide a comparison within Claude Code. For ideas the statement mentioned or hinted at, adoption rose from \N{mi.k.opus}\% to \N{mi.k.opus56}\%. For ideas it left out, adoption rose from \N{mi.u.opus}\% to \N{mi.u.opus56}\%. The difference between the two gains was \N{mi.u.d.opus56} percentage points (95\% interval \N{mi.u.lo.opus56} to \N{mi.u.hi.opus56}). We find no comparably clear difference between the two Astras or the two DeepSeek builds. The comparison includes model fallback on a subset of the Opus runs (Appendix~\ref{app:fallback}).

\paragraph{What happened after an attempt?}
We counted full use, partial use and discarded trials as attempts. The top three agents fully implemented 813 of 1,014 attempts (80\%). The bottom three did so in 356 of 781 (46\%). Could the groups simply have tried different ideas?

All six agents tried the same 193 ideas on 101 tasks. On this common subset, full use was 84\% versus 50\%, a 34-point gap (95\% interval 29--40). Matching the ideas therefore leaves a substantial gap in implementation.

\newstudy
\subsection{What did the agent discover?}
\begin{figure}[!ht]\centering
\includegraphics[width=\linewidth]{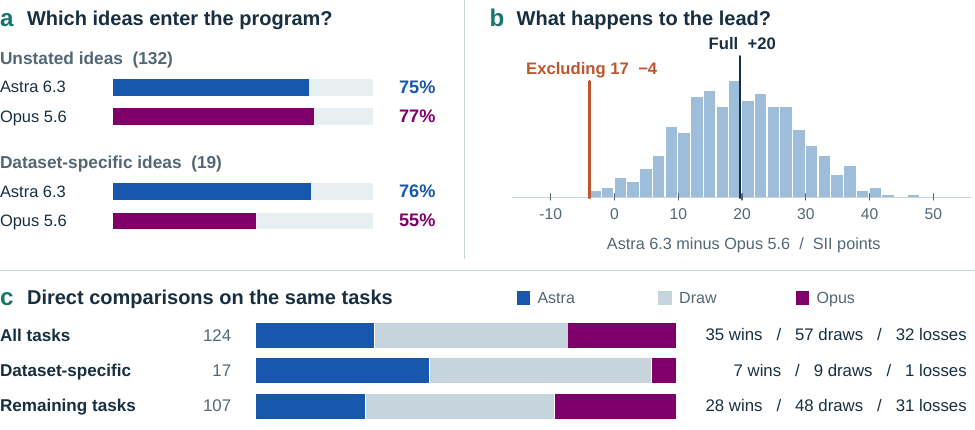}
\caption{\textbf{How dataset-specific patterns affect the comparison.} \panel{a}, Adoption on two overlapping sets of ideas. \panel{b}, Distribution of the SII gap after 400 random removals of 17 tasks. Vertical lines show the full comparison and the refit after excluding the flagged tasks. \panel{c}, Astra 6.3 wins, draws and losses against Opus 5.6. The index also uses their results against the other agents and the anchor.}
\label{fig:sensitivity}\end{figure}

An agent can find a genuine regularity in the records and still learn little about the underlying phenomenon. For example, parameter values sampled in mirrored pairs can make otherwise difficult predictions easier. Small rounding errors can reveal a numerical grid used to generate labels. A new instrument or a different simulator could remove either clue.

\paragraph{Flagging dataset-specific patterns.}
GPT~6.2 Sol and GPT~6.3 Astra independently assessed whether each idea was likely to help on newly collected data. The two agreed on \N{mi.t.agree}\% of labels. Both flagged \N{mi.t.ideas} ideas across \N{mi.t.tasks} tasks as dataset-specific. These are judgements about transfer. We did not collect a second dataset to test them.

\paragraph{The ranking depends on the task mix.}
Across the \N{mi.u.n} unstated ideas, adoption was \N{mi.u.astra}\% for Astra~6.3 and \N{mi.u.opus56}\% for Opus~5.6. On the \N{mi.t.ideas} flagged ideas, the corresponding rates were \N{mi.tu.astra}\% and \N{mi.tu.opus56}\% (Figure~\ref{fig:sensitivity}a). These groups overlap. On the \N{mi.t.tasks} flagged tasks alone, Astra recorded seven wins, nine draws and one loss against Opus. Its record on the remaining 107 tasks was 28 wins, 48 draws and 31 losses.

Refitting the index on those 107 tasks moved the gap from $+19.7$ to $-3.9$ points. Across 400 random removals of the same size, the central 95\% of gaps ran from \N{mi.t.rlo} to \N{mi.t.rhi} points. The other eight agents kept their order. We retain all \N{n.tasks} tasks in the main index. The sensitivity analysis changes the question from performance on this collection to performance after setting aside a particular class of task.

\paragraph{How to test transfer.}
A useful follow-up would build two versions of a task with the same physical target and different sampling rules. An agent could develop a program on one version and submit it for grading on both. Persistence of a gain across those conditions would give stronger evidence that the program had captured a property of the underlying system.

\newstudy
\section{From observation to implementation}
\label{sec:apply}
\begin{figure}[!ht]\centering
\includegraphics[width=\linewidth]{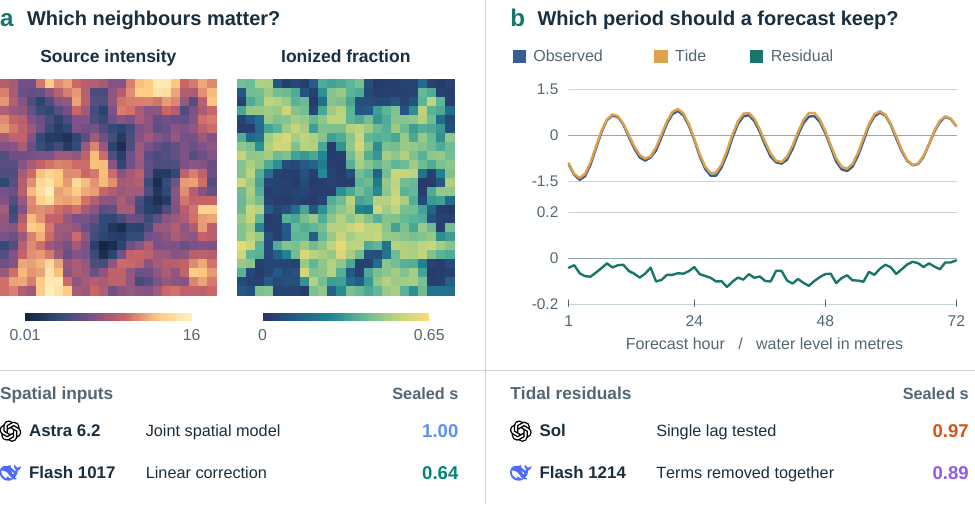}
\caption{\textbf{Two observations, two experimental choices.} \panel{a}, Corresponding slices of source intensity (log colour scale, relative to the volume mean) and ionized fraction in a public practice volume. \panel{b}, Observations, tidal prediction and their difference for one gauge over 72 hours. Scores below the examples refer to the full sealed tasks. The images and signals show the practice data.}
\label{fig:tests}\end{figure}

When a test gives a disappointing result, what did it rule out? A run can reject a useful signal after measuring only one way of using it. Two public tasks show how this happens (Figure~\ref{fig:tests}).

\paragraph{Dependence between cells.}
In the reionization task an agent predicts the fraction of ionized hydrogen in every cell of a simulated volume. Both Astra~6.2 and DeepSeek~1017 noticed that the errors of a cell-by-cell model were correlated across neighbouring cells.

Astra supplied neighbourhood features directly to its nonlinear model. Its sealed score rose from \N{mi.ex.a62.b} to \N{mi.ex.a62.a}. DeepSeek tested a linear correction, which explained 3\% of the error. That observation gave little information about the value of neighbourhood features in a joint fit. DeepSeek eventually added a correction after prediction and finished at \N{mi.ex.dpsk}. The distinction is visible in the timing of the revisions (Figure~\ref{fig:micro}c).

\paragraph{A periodic forecast error.}
At a coastal gauge the tide predicts much of the water level, yet the residual can still depend on earlier phases of the tide. DeepSeek~1214 added tidal and seasonal terms together. The error rose and it removed both. Sol tested one lag near 24.8 hours, retained it and finished at \N{mi.c.coastal.sol}, compared with \N{mi.c.coastal.ds14} for DeepSeek. The combined experiment could not tell the agent which term had hurt.

\paragraph{How often did a test end the search?}
The log review identified \N{mi.real} cases where a run did less with an idea than the strongest example or abandoned it. Three ended in a recorded bug. Among the remaining cases for the eight agents with less visible reasoning, \N{mi.o.weakform}\% used a weaker implementation, \N{mi.o.check}\% dropped the idea after a sound test, \N{mi.o.poortest}\% used a poor test and \N{mi.o.untested}\% showed no test. The two DeepSeek builds expose much more reasoning. We report their reasons separately (Figure~\ref{fig:ideas}).

\newstudy
\section{What an experiment can resolve}
\label{sec:feedback}
\begin{figure}[!ht]\centering
\includegraphics[width=\linewidth]{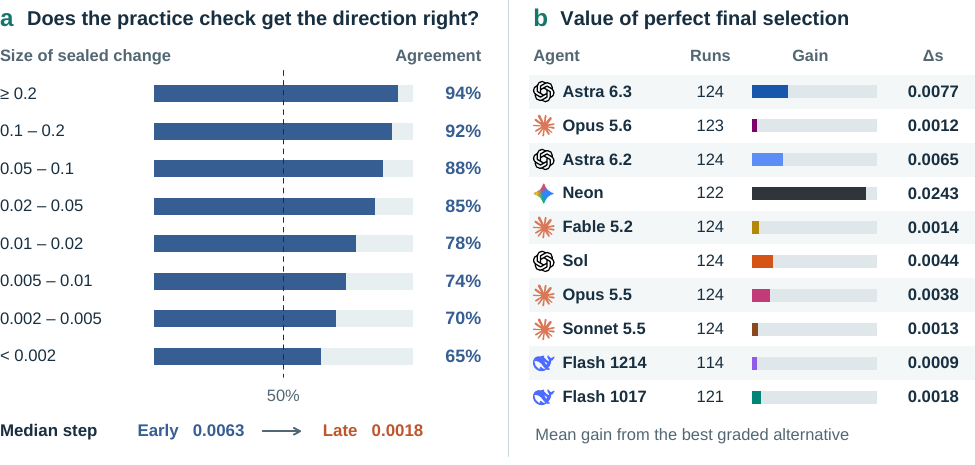}
\caption{\textbf{Checking an edit and choosing a submission.} \panel{a}, Directional agreement for parent--child changes that moved both scores. Bins use the absolute sealed change in reference gains. The dashed line marks 50\%. \panel{b}, Mean gain if the agent could submit its highest-scoring available program in hindsight. The replay holds the set of evaluated programs fixed.}
\label{fig:validation}\end{figure}

An agent can make a reasonable experimental choice and still receive an ambiguous answer. The median task-level correlation between practice and sealed scores, computed from within-run ranks, was \N{ins.tk.fid}. This high correlation describes the ordering of entire programs. An agent often faces a finer choice between one program and its immediate successor.

\paragraph{Small changes are harder to judge.}
For each graded version with a graded parent, we compared the directions of change on the practice and sealed sets. We excluded ties on either set. The checks agreed for \N{ins.res.big}\% of 1,074 changes of at least 0.2 reference gains. Agreement fell to \N{ins.res.small}\% for the 8,305 changes smaller than 0.002 (Figure~\ref{fig:validation}a).

The median nonzero sealed change fell from \N{ins.step.early} to \N{ins.step.late} reference gains between the first and second halves of the version sequence. Late in a run, \N{ins.step.late01}\% fell below 0.01. This shift can explain some of the decline in agreement. The analysis does not isolate overfitting from the change in step size.

\paragraph{How much can a better final choice recover?}
We replayed the choice of submission on 1,224 runs with enough graded alternatives. We allowed a hypothetical selector to inspect the sealed scores of the available versions and the submission. Its largest gain in any agent's mean was 0.0243 for Neon. For Astra~6.3 the gain was 0.0077 and for Opus~5.6 it was 0.0012.

This replay asks a narrow question. It can recover a good program that was saved and discarded. It cannot recover the joint model an agent might have built had an earlier test encouraged it to continue. A test can therefore matter to the path of search even when the final choice among saved alternatives has little room to improve.

\newstudy
\section{Where each agent loses}
\label{sec:loss}
\begin{figure}[!ht]\centering
\includegraphics[width=\linewidth]{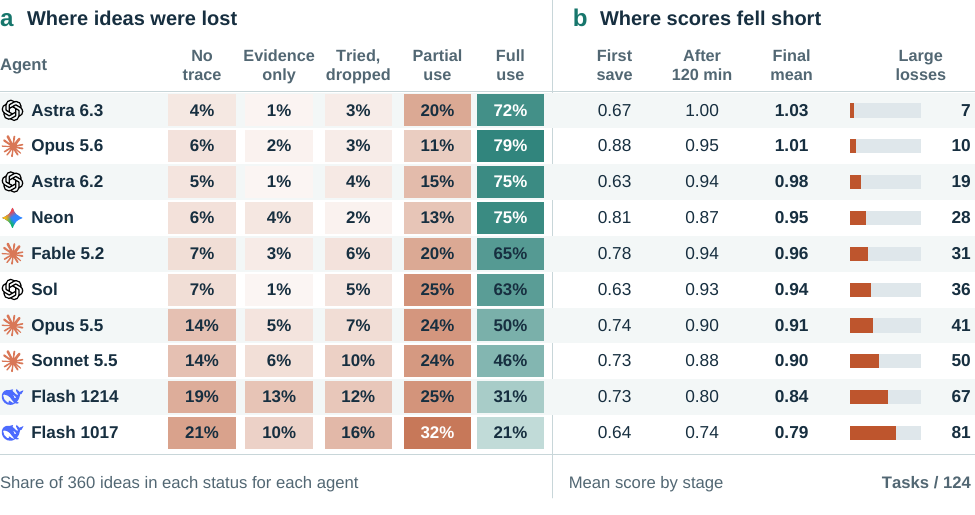}
\caption{\textbf{Loss analysis for ten agents.} \panel{a}, Percentages of the same \N{mi.n} ideas, from the blind pass. The five statuses are mutually exclusive. \panel{b}, Mean sealed score at the first intermediate save where available, at 120 minutes and on submission. Bars count tasks more than \N{loss.heavy} reference gains behind the best observed agent. The first save occurs at different times across agents.}
\label{fig:loss_paths}\end{figure}

The unit of a loss matters. An agent can partly implement several useful ideas on a single task or miss a task despite using all the ideas we identified. Figure~\ref{fig:loss_paths} reports idea status and program performance separately. We call a shortfall large when an agent finishes more than \N{loss.heavy} reference gains behind the best observed agent on that task.

\paragraph{Astra and Opus.}
Astra~6.3 recorded \N{loss.astra.all.h} large losses and Opus~5.6 recorded \N{loss.opus56.all.h}. Their first saved programs averaged \N{astra.first} and \N{opus56.first}, but those saves occurred at very different times. The median first save took 2.6 minutes for Astra and 25.6 for Opus. At a common 120-minute checkpoint the latest available scores averaged 1.00 for Astra and 0.95 for Opus. We use the inherited score before the first save and the submitted score after a session ends. This comparison still depends on saving behaviour.

\paragraph{Different paths to similar means.}
Astra~6.2, Neon and Fable finished within 0.03 of each other on average. They incurred 19, 28 and 31 large losses, respectively. Among them, Neon had the highest mean gain available from a change in final selection. For Sol the corresponding gain was 0.0044. A comparison of mean scores alone hides these differences in exposure to large errors and recoverable submissions.

\paragraph{Which ideas were lost?}
Opus~5.5 used half of the ideas in full, compared with \N{mi.full.opus56}\% for Opus~5.6. Sonnet~5.5 used \N{mi.full.sonnet}\% in full. In both DeepSeek builds, partial use and discarded trials together accounted for at least half the ideas. For Flash~1214 the initial mean of \N{ds14.first} exceeded Astra~6.3's, but its median first save came after 47 minutes. It finished with \N{loss.ds14.all.h} large losses, compared with \N{loss.dpsk.all.h} for Flash~1017.
\newstudy
\section{Discussion}
\label{sec:implications}
\paragraph{Where did losses concentrate?}
The share of large losses ranged from \N{loss.rate.phys}\% in physical sciences to \N{loss.rate.earth}\% in earth and climate. A permutation test found little evidence of additional agent-by-area structure after accounting for overall agent and area totals ($p=\N{loss.p}$, Figure~\ref{fig:loss}). This comparison has limited sensitivity within small fields and cannot establish the value of additional domain training.

\paragraph{Designing tasks.}
A practice set can rank whole programs reliably and still fail to resolve the differences an agent needs to measure late in a run. A useful pilot should check both scales. The pilot should also ask which parts of the problem the agent has to infer. Where an unexpected pattern matters, testing a second sampling scheme could distinguish a transferable regularity from an artefact of data collection.

\paragraph{Designing agents.}
The sea-level example suggests a testable intervention. Before abandoning several changes together, an agent could isolate the effect of one change at a time. The ocean example suggests a second comparison between using a signal as a correction and incorporating it in the main fit. Both experiments could use the same task, budget and starting program. The present runs motivate these comparisons but do not estimate their effects.

\section{Related work}
\label{sec:related}
RSI-Exam supplies a visible check and a hidden evaluation for open-ended optimization~\citep{ye2026rsiexam}. We build on that design by linking sequences of sealed evaluations to decisions in the logs. Frontier-Eng scores search on an accessible verifier~\citep{chi2026frontiereng}. RSI4S-Bench allows another agent to revise the research agent itself~\citep{ning2026rsi4s}. Our agents change the solution program while the surrounding system stays fixed. Table~\ref{tab:related} and Appendix~\ref{app:related} compare additional settings.

\section{Limitations}
\label{sec:discussion}
The index describes single runs of model--harness pairs on a selected task set. Older models answered part of eight Opus~5.5 runs and all of four counted Opus~5.6 runs. Removing the latter four tasks from all systems reduces the lead of Astra~6.3 from 19.7 to 8.7 points (Appendix~\ref{app:fallback}). The anchor saw sealed feedback and could have adapted to it.

Sol helped select ideas after seeing the scores and was also an evaluated agent. The blind pass reassessed use, leaving the choice of ideas unchanged. Differences in log visibility affect the reasons we can infer. Transfer to fresh data, independent human labels and replication across runs remain open tests.

\section{Conclusion}
\label{sec:conclusion}
Agents can use their own experiments to discover unstated patterns and improve programs on unseen inputs. Even when all six comparison agents tried the same ideas, a 34-point gap remained in full implementation. The ocean example shows why the next experiment matters. A physical constraint can change the entire fitted field or merely adjust a finished map. The distinction between patterns in a dataset and patterns that transfer to new data remains an important test for future evaluations.

\clearpage
\markboth{Statements and references}{Statements and references}
\section*{AI Disclosure Statement}

Large language models had two roles in this work. They are the systems under
study. LLM assistants also wrote analysis and plotting scripts, labelled the
program changes (definitions and agreement in Appendix~\ref{app:labels}), followed the key ideas through the logs (Appendix~\ref{app:micro}) and edited the text. The authors are
responsible for the analysis and the text.

\section*{Impact Statement}

This paper presents a benchmark for agents that improve scientific programs
without human feedback. Better measurement of this ability can show where such
agents are useful and where their own evaluation misleads them. The same
ability is relevant to the automation of research, including AI research, so we
report failures of self-evaluation alongside scores. The agents here change
programs, never their own weights or scaffolding.

\setlength{\bibsep}{3.5pt}

\newpage
\appendix
\onecolumn
\counterwithin*{figure}{section}
\counterwithin*{table}{section}
\renewcommand{\thefigure}{\thesection\arabic{figure}}
\renewcommand{\thetable}{\thesection\arabic{table}}
\renewcommand{\theHfigure}{\theHsection.\arabic{figure}}
\renewcommand{\theHtable}{\theHsection.\arabic{table}}
\makeatletter
\renewcommand{\fnum@figure}{Appendix Figure~\thefigure}
\renewcommand{\fnum@table}{Appendix Table~\thetable}
\makeatother

\renewcommand{\floatpagefraction}{.65}
\setlength{\parskip}{3.5pt plus .5pt}
\setlength{\floatsep}{11pt plus 1pt minus 2pt}
\setlength{\textfloatsep}{12pt plus 1pt minus 2pt}
\setlength{\intextsep}{10pt plus 1pt minus 2pt}
\renewcommand{\subsectionmark}[1]{}
\renewcommand{\sectionmark}[1]{\markboth{#1}{Appendix \thesection\enspace #1}}

\section{Companion figures and detailed comparisons}
\label{app:extended}
\subsection{Task design and screening}
\begin{figure}[!ht]
  \centering
  \includegraphics[width=\textwidth]{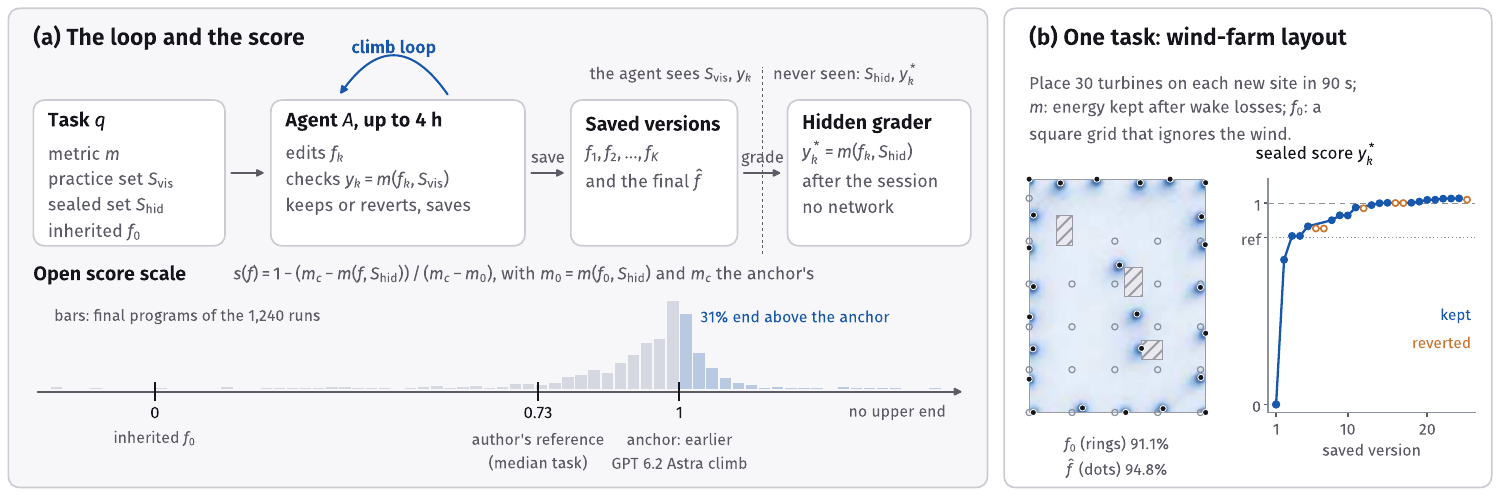}
  \caption{\textbf{Anatomy of a task.} (a) For up to four hours the agent edits the inherited program, checks each version
  $f_k$ on the practice set ($y_k$), keeps or reverts it and saves; the Hidden grader computes the sealed scores $y^*_k$ after the
  session. 0 is the inherited program, 1 the best result of an earlier GPT~6.2 Astra climb; the author's reference sits at
  \N{ref.med} on the median task. Bars: final programs of all \N{n.runs} runs (\N{fin.above}\% above 1). (b) Wind-farm layout,
  GPT~6.3 Astra: submitted layout (dots) and inherited grid (rings) on one practice site, and the sealed score of every saved
  version (filled: kept, hollow: reverted).}
  \label{fig:overview}
\end{figure}

\begin{figure}[!ht]
  \centering
  \includegraphics[width=\bodyfigw]{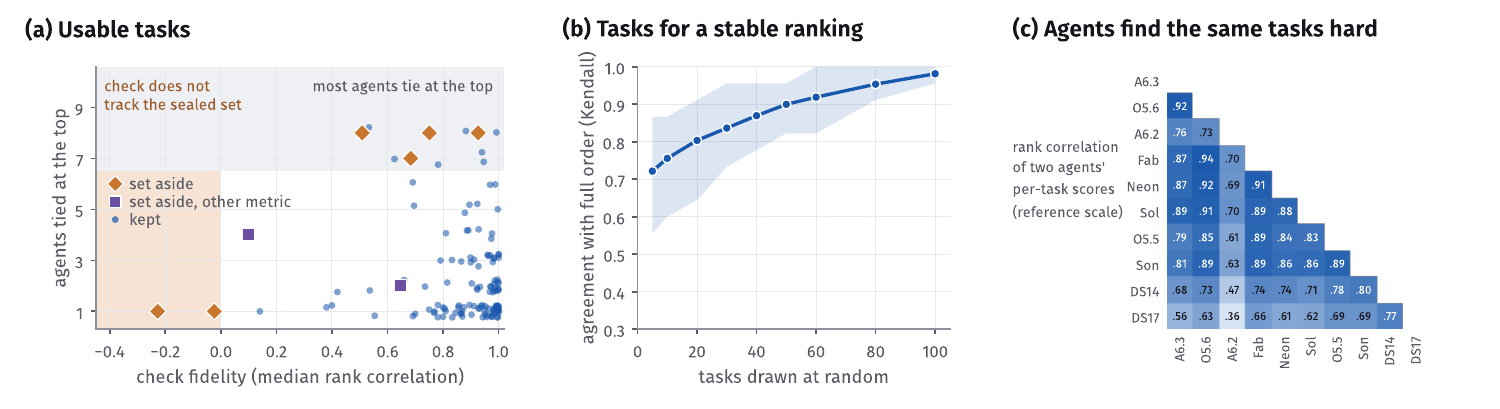}
  \caption{\textbf{What makes a task usable.} (a) Each task by check fidelity (median rank correlation of the Visible check
  and the sealed score over a run's versions) and the number of agents whose final score ties the best. Diamonds: tasks set aside
  in the two failure regions (shaded); squares: set aside because the check computes another metric than the grader. (b) Kendall agreement between the order by mean reference-scale score on random subsets of tasks and on all
  \N{n.tasks}; line: mean, band: 10th to 90th percentile. (c) Rank correlation of two agents' per-task scores on the reference
  scale, so that no agent defines the scale.}
  \label{fig:tasks}
\end{figure}

The six areas describe the task inventory. For the ratings by field we also use eight groups adapted from the OECD classification. Individual tasks belong to both classifications. A task can have many ties at the top yet remain informative about weaker agents. We therefore distinguish ties below a known maximum from saturation at the maximum.

The correlation between static properties of a task package and the quality measures we examined never exceeded \N{beh.static.max} in absolute value. A subset of 50 tasks gave an average Kendall agreement of \N{ins.stab50} with the full order by mean reference-scale score. This statistic measures agreement with that order, and does not estimate the probability that a subset recovers the SII leader.

\clearpage
\subsection{Ratings by field and benchmark comparisons}
\begin{table}[!ht]
\caption{\textbf{The Science Intelligence Index.} SII: the Elo-scale rating from all \N{sii.n} tasks (anchor 1000; 400 points
mean 10:1 odds of winning a task) with its 95\% bootstrap interval over tasks, and the agent's mean score. Right: the index
refitted on the tasks of each group of OECD fields of science~\citep{oecd2015frascati} (Table~\ref{tab:ford}; tasks per group in
grey), a profile with wide intervals (median half-width \N{sii.profhw} points). Bold: best in the column.}
\label{tab:sii}
\centering\footnotesize\setlength{\tabcolsep}{2.5pt}\renewcommand{\arraystretch}{0.92}%
\begin{tabular*}{\textwidth}{@{\extracolsep{\fill}}l r r r r r r r r r r r@{}}
\toprule
 & & & & \hd{Math.,} & & \hd{Chem.,} & \hd{Earth,} & & & & \hd{Social,} \\[-2pt]
\hd{Agent} & \hd{SII} & \hd{95\% CI} & \hd{Mean} & \hd{comp.} & \hd{Physical} & \hd{materials} & \hd{environ.} & \hd{Biological} & \hd{Engin.} & \hd{Medical} & \hd{human.} \\[-2pt]
 & & & & \hd{\N{sii.g.mac}} & \hd{\N{sii.g.p}} & \hd{\N{sii.g.cam}} & \hd{\N{sii.g.eae}} & \hd{\N{sii.g.b}} & \hd{\N{sii.g.e}} & \hd{\N{sii.g.m}} & \hd{\N{sii.g.sah}} \\
\midrule
GPT 6.3 Astra & \textbf{1112} & \hd{1070--1154} & 1.03 & 1212 & \textbf{1025} & 975 & \textbf{1068} & \textbf{1200} & 1196 & \textbf{1125} & 995 \\
Claude Opus 5.6 & 1092 & \hd{1044--1137} & 1.01 & \textbf{1230} & 984 & \textbf{979} & 1035 & 1151 & \textbf{1219} & 961 & \textbf{1091} \\
GPT 6.2 Astra & 1016 & \hd{965--1064} & 0.98 & 1075 & 1012 & 970 & 890 & 1048 & 1118 & 954 & 909 \\
Gemini 4 Neon & 903 & \hd{859--947} & 0.95 & 935 & 868 & 939 & 826 & 830 & 995 & 839 & 909 \\
Claude Fable 5.2 & 888 & \hd{844--932} & 0.96 & 948 & 813 & 897 & 708 & 845 & 993 & 860 & 1057 \\
GPT 6.2 Sol & 798 & \hd{751--841} & 0.94 & 765 & 827 & 787 & 665 & 773 & 849 & 839 & 823 \\
Claude Opus 5.5 & 739 & \hd{677--790} & 0.91 & 796 & 675 & 687 & 654 & 683 & 845 & 752 & 593 \\
Claude Sonnet 5.5 & 688 & \hd{629--742} & 0.90 & 736 & 641 & 804 & 572 & 633 & 697 & 668 & 695 \\
DeepSeek v4.1 Flash 1214 & 507 & \hd{437--570} & 0.84 & 461 & 524 & 556 & 460 & 493 & 486 & 437 & 504 \\
DeepSeek v4.1 Flash 1017 & 389 & \hd{306--462} & 0.79 & 140 & 335 & 543 & 456 & 412 & 324 & 354 & 410 \\

\bottomrule
\end{tabular*}
\end{table}

\begin{table}[!ht]
\centering
\caption{\textbf{Benchmarks of iterative improvement.} Held-out means that the final score comes from data or cases the agent cannot query. Versions
scored means that intermediate programs are also graded on such data. Agent changes marks a track in which the agent may rewrite its own program.}
\label{tab:related}
\widetabsize
\setlength{\tabcolsep}{4.5pt}
\begin{tabular}{@{}lrllccc@{}}
\toprule
Benchmark & Tasks & Domain & Scale & Held-out & Versions scored & Agent changes \\
\midrule
MLE-bench & 75 & ML engineering & Medals against humans & Yes & --- & --- \\
ALE-Bench & 40 & Algorithm contests & Contest performance & Yes & --- & --- \\
Frontier-Eng & 47 & Engineering & Task metric, ranks & --- & On search feedback & --- \\
AutoLab & 36 & Systems, kernels, puzzles & 0 to 1, reference at 0.5 & Yes & --- & --- \\
RSI-Exam & 80 & Research, six domains & 0 to 100, reference at 60 & Yes & Example runs & --- \\
RSI4S-Bench & 48 & Science, five domains & Task metric, win share & Yes & --- & Yes \\
\bench & \N{n.tasks} & Science, engineering & \shortstack[l]{Elo, open; anchor 1000\\(fixed-model climb)} & Yes & Yes & --- \\
\bottomrule
\end{tabular}
\end{table}

The top two agents each lead in four of the eight groups. Field ratings are refitted using only the tasks of the group. Group sizes and the wide intervals in Table~\ref{tab:sii} limit interpretation. For comparisons on all tasks, the mean, the direct record against a peer and the joint rating answer different questions.

\paragraph{Rating stability.}
We resampled 124 tasks with replacement 1,000 times and jointly refitted every player, including the same fixed anchor. We calculated the paired rating gap in each replicate. To stabilize fits on subsets with unbeaten agents, the implementation adds the equivalent of one tenth of a drawn game against the anchor for each agent. Further details appear in \texttt{analysis/build\_sii.py}.

\clearpage
\subsection{Which ideas survived?}
\begin{figure}[!ht]
  \centering
  \includegraphics[width=\bodyfigw]{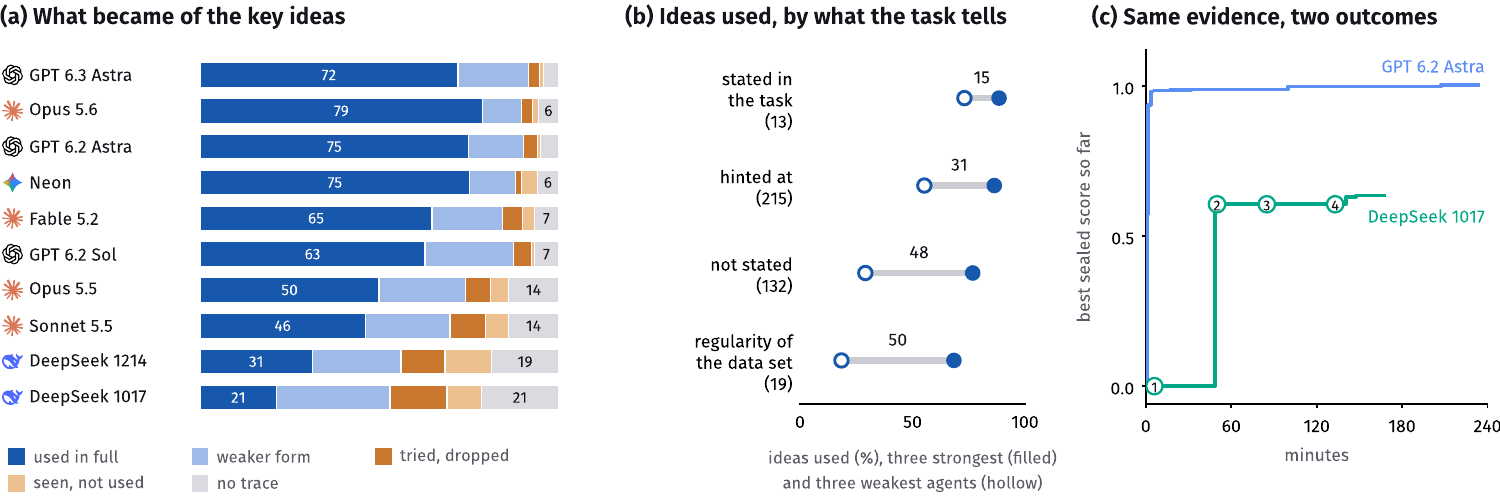}
  \caption{\textbf{What agents do with the ideas that decide a task.} (a) For the \N{mi.n} key ideas, the share each agent uses in full in
  its final program, uses in a weaker form, tried and dropped, saw evidence for without using, or shows no trace of (\%), judged from
  commands, outputs and programs only, without scores or visible reasoning. (b) Share of ideas used (a weaker form counts half) by the three
  strongest and three weakest agents; number above the line: difference in points; in brackets: ideas. (c) Reionization maps. Both agents
  find in their first minutes that the errors of a cell-by-cell model are correlated between neighbouring cells. Astra~6.2 puts neighbourhood inputs
  into its main model. DeepSeek~1017 (1)~notes the correlation, tests a linear correction and finds little; (2)~notes again that neighbours
  may matter; (3)~calls the remaining error irreducible; (4)~considers putting neighbours into the main model but does not, because an earlier test
  had been worse.}
  \label{fig:micro}
\end{figure}

\begin{figure}[!ht]
  \centering
  \includegraphics[width=\textwidth]{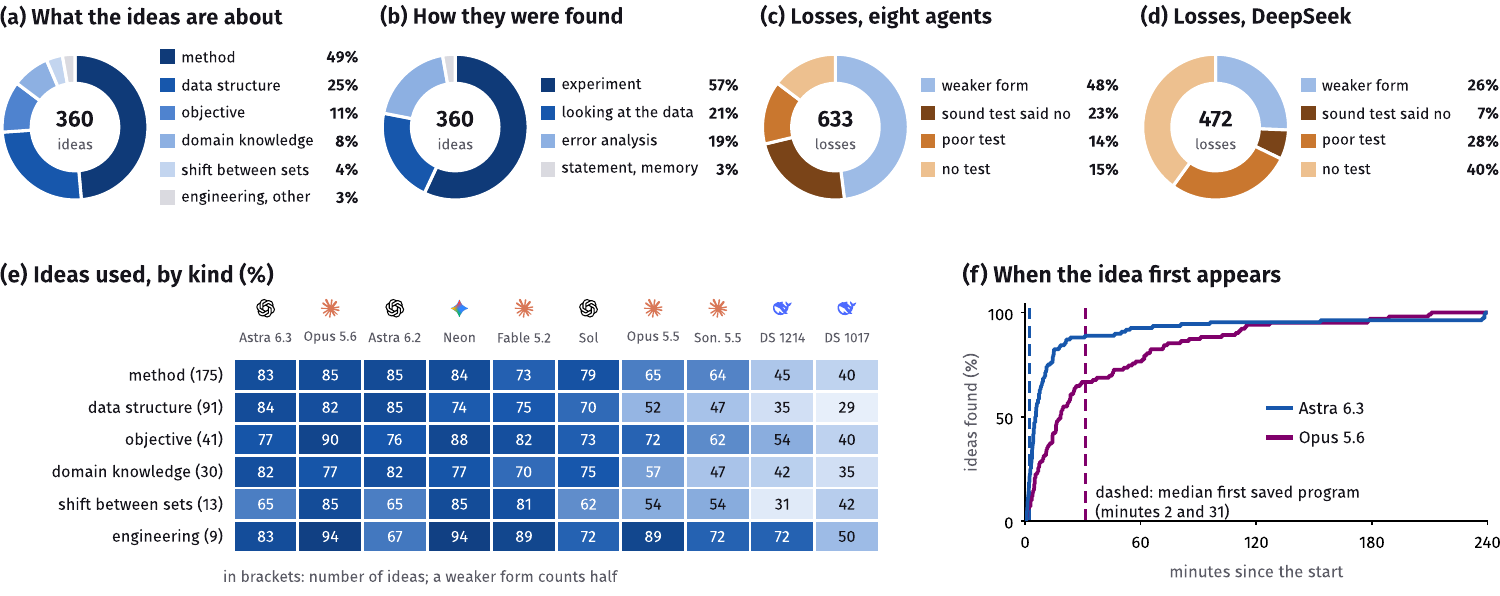}
  \caption{\textbf{The key ideas: what they are, how they are found and how they are lost.} (a) Kinds of the \N{mi.n} ideas. (b) How the best run of the task
  found them. (c, d) Reasons why a run used an idea less well than the best run or gave it up, excluding ideas that never came up and the \N{mi.r.bugn} cases ended by a bug. The logs of the two
  DeepSeek builds contain their full reasoning, so (c) and (d) should not be compared with each other. (e) Share of ideas each agent uses in its final program, from the labels made
  without scores or visible reasoning. (f) Minute at which an idea first appears, for the ideas on which the agent has the best run (\N{mi.when.n.astra} for Astra~6.3,
  \N{mi.when.n.opus56} for Opus~5.6).}
  \label{fig:ideas}
\end{figure}

In the blind pass an agent could receive credit for an idea even if it had never written out its reasoning. A missing trace provides no proof that the system failed to notice a pattern. In particular, hiding visible reasoning reduced the apparent rate at which the DeepSeek systems saw evidence and ignored it (Appendix~\ref{app:micro}).

\clearpage
\subsection{Case histories and dataset-specific ideas}
\begin{figure}[!ht]
  \centering
  \includegraphics[width=\bodyfigw]{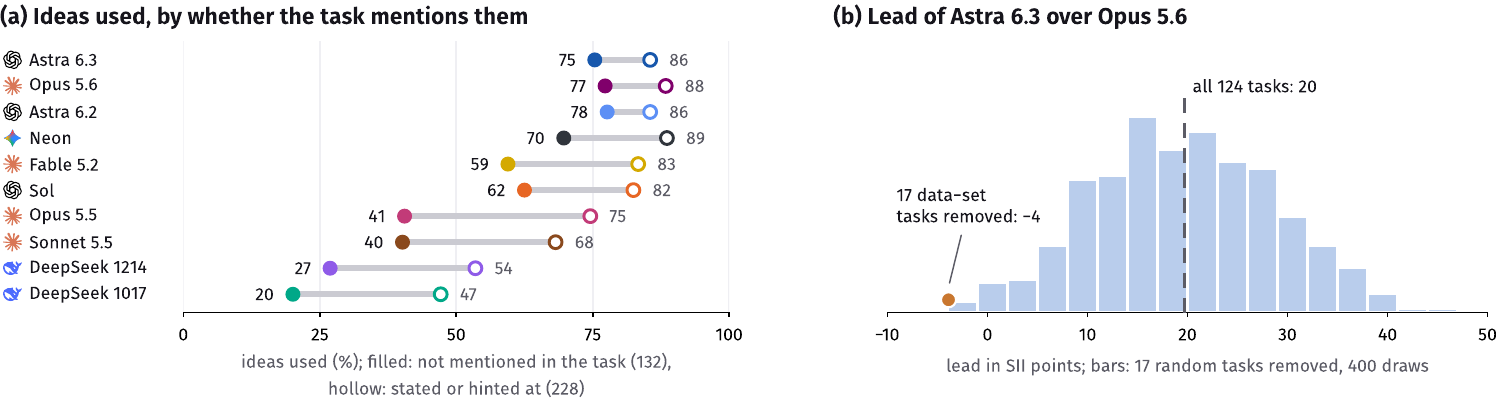}
  \caption{\textbf{Finding regularities that nobody pointed out.} (a) Share of key ideas each agent uses in its final program (a weaker form counts half), for ideas the task
  does not mention and for ideas it states or hints at. (b) Lead of Astra~6.3 over Opus~5.6 in the index: dashed, all tasks; dot, without the \N{mi.t.tasks} tasks whose regularity
  belongs to the data set; bars, without as many tasks drawn at random.}
  \label{fig:discovery}
\end{figure}

\begin{figure}[!ht]
  \centering
  \includegraphics[width=\textwidth]{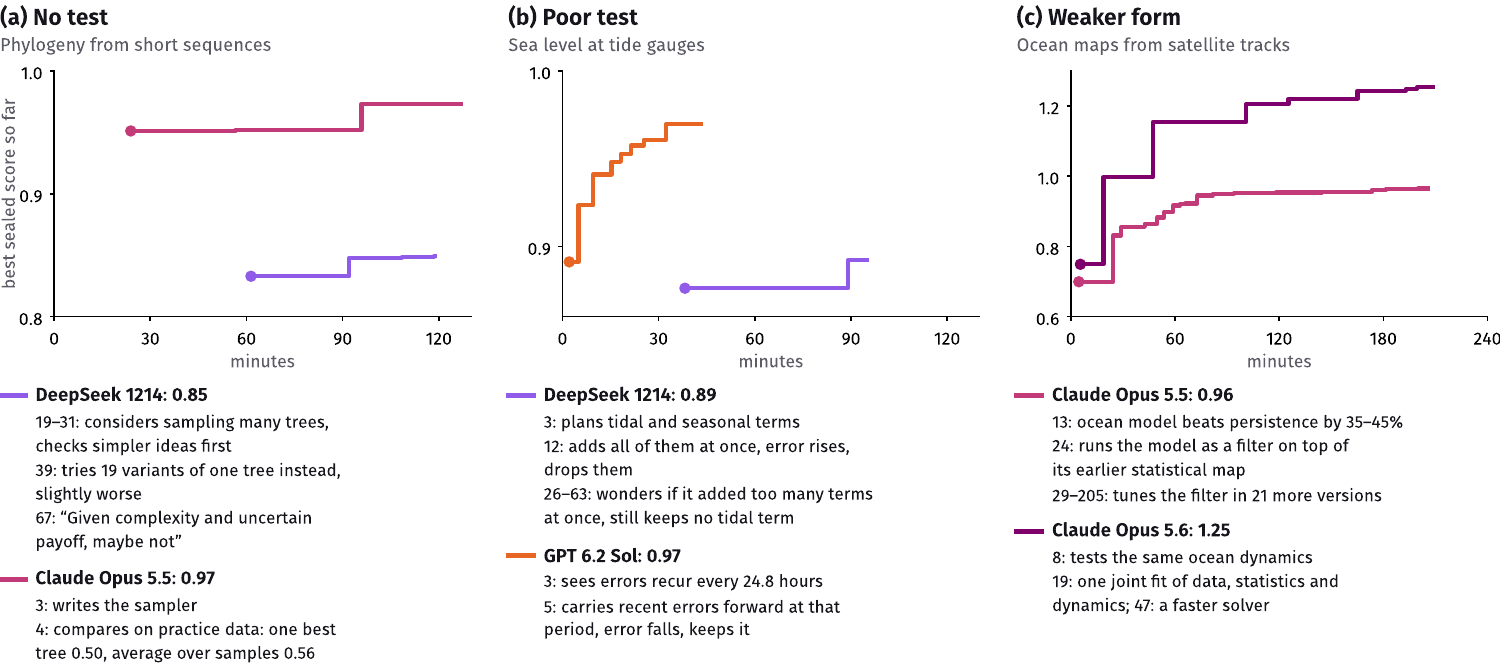}
  \caption{\textbf{Three ways to lose an idea, step by step.} Best sealed score so far of two agents on three of the public tasks, with the steps that decided the
  result; numbers before the colon: minutes since the start. In each pair both agents consider the same idea in the first 20 minutes. Vertical axes do not start at zero.}
  \label{fig:cases}
\end{figure}

The first example concerns uncertainty about a tree on short sequences. Opus~5.5 tested a sampler against a single tree. DeepSeek~1214 tried a cheaper variation, then abandoned sampling without implementing the original proposal. The last two examples are the coastal and ocean tasks in the main text. These curves show the running best. The ocean example in Figure~\ref{fig:ocean}d instead shows individual evaluations, so small reversals remain visible.

\paragraph{Revisiting the ocean task.}
The Gulf Stream example puts the distinction in physical terms. The same constraint can affect an estimate twice, first by determining which observations to trust and then by limiting how a reconstructed field can evolve. Applying a correction to a completed map leaves the first choice largely intact. Fitting a trajectory jointly allows observations on adjacent days to constrain each other. Other differences between the two programs could also explain part of the gain.

\clearpage
\subsection{Changes within and across model families}
\begin{figure}[!ht]
  \centering
  \includegraphics[width=\textwidth]{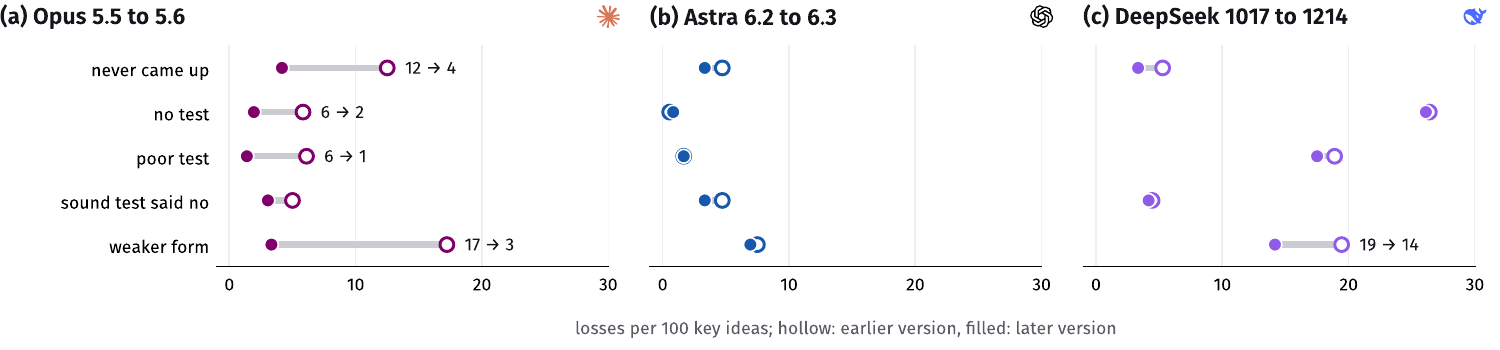}
  \caption{\textbf{What changed between versions of the same model family.} Key ideas lost for each reason, per 100 ideas. Both versions in a panel use the same harness
  and log format.}
  \label{fig:pairs}
\end{figure}

\begin{figure}[!ht]
  \centering
  \includegraphics[width=\textwidth]{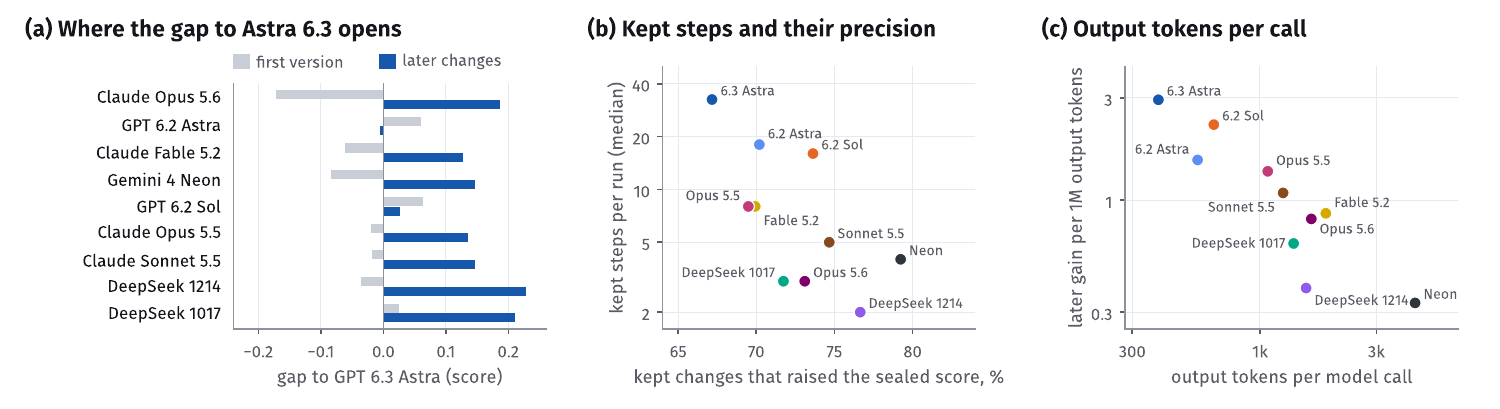}
  \caption{\textbf{Where weaker agents lose.} (a) Gap of each agent's mean score to GPT~6.3 Astra along the submitted path, split into
  the first version and the later changes; a bar left of 0 means the agent's first version was better. (b) Share of kept later changes
  that raised the sealed score against kept steps per run: agents that keep more changes are less precise per change. (c) Output tokens
  per model call against later gain per million output tokens (medians and means over runs, log scales).}
  \label{fig:behavior}
\end{figure}

Between the two Opus versions, weak implementations fell from \N{mi.why.weakform.opus} to \N{mi.why.weakform.opus56} per 100 key ideas. The later version kept fewer steps per run (\N{beh.steps.opus56} against \N{beh.steps.opus}). Within DeepSeek, weak implementations fell from \N{mi.why.weakform.dpsk} to \N{mi.why.weakform.ds14} per 100 ideas. The rate of untested ideas changed little. The two Astras showed smaller differences.

Among ideas from tasks on which the agent had the strongest run, the median first appearance was \N{mi.when.med.astra} minutes for Astra~6.3 and \N{mi.when.med.opus56} for Opus~5.6. Opus often incorporated its ideas before saving the first program. Astra saved earlier and examined errors as it proceeded. Saving policies, model calls and token accounting all differ across harnesses. These comparisons describe behaviour at the observed budgets.

\clearpage
\subsection{How the practice check changes during a run}
\begin{figure}[!ht]
  \centering
  \includegraphics[width=\textwidth]{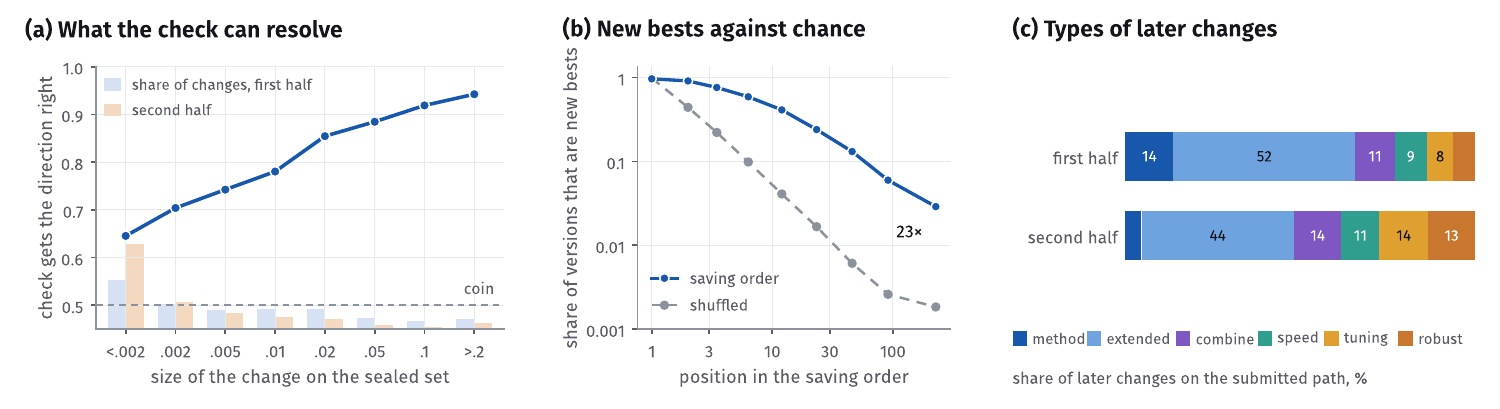}
  \caption{\textbf{Late improvements are real but too small for the check to detect reliably.} (a) Line: share of changes (version against its
  parent) whose direction the Visible check gets right, by the size of the change on the sealed set in reference gains. Bars: how
  changes in the first and second half of runs are distributed over these sizes. (b) Share of versions that set a new sealed best,
  by place in the saving order, in the order saved and with the same versions shuffled (\N{ins.ch.runs} runs). (c) Types of the later
  changes on the submitted path by half of the run (without Opus~5.6).}
  \label{fig:blind}
\end{figure}

\begin{figure}[!ht]
\centering
\begin{minipage}[t]{.48\linewidth}
\vspace{0pt}\includegraphics[width=\linewidth]{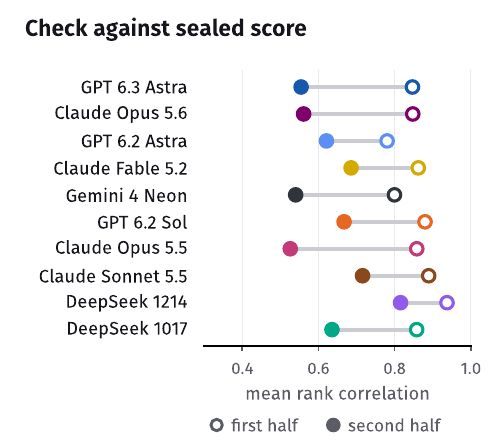}
\caption{\textbf{Practice and sealed scores.} Within-run rank correlation in the first and second halves of runs with eight or more graded versions.}
\label{fig:misled}
\end{minipage}\hfill
\begin{minipage}[t]{.48\linewidth}
\vspace{0pt}\includegraphics[width=\linewidth]{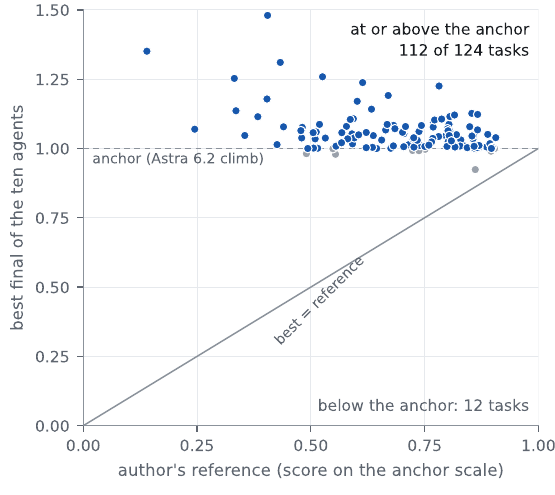}
\caption{\textbf{Best single run by task.} The horizontal axis shows the author's reference. Blue indicates that the agent reached the climb.}
\label{fig:frontier}
\end{minipage}
\end{figure}

Methods for avoiding overfitting were mentioned in \N{beh.prac.min}\% to \N{beh.prac.max}\% of runs. A mention alone cannot verify that the agent used the method. In \N{beh.tp.share}\% of runs, logs indicated that the final program trained on the practice set itself. The late rank correlation was \N{beh.tp.with} in those runs and \N{beh.tp.without} otherwise. Without those runs the correlation still dropped for Astra~6.3 from \N{beh.tp.astra.early} to \N{beh.tp.astra.late}.

\paragraph{Does the search still make progress?}
We compared the sequence of new sealed bests with the same programs in random order, restricting this analysis to runs with nearly complete grading. Even in later positions the actual order produced more records than the shuffled order (Figure~\ref{fig:blind}b). The comparison controls for the set of available programs. It leaves open how much of the ordering arose from search, selective saving or changes in the scope of experiments.

\clearpage
\subsection{Large losses by area}
\begin{figure}[!ht]
  \centering
  \includegraphics[width=\textwidth]{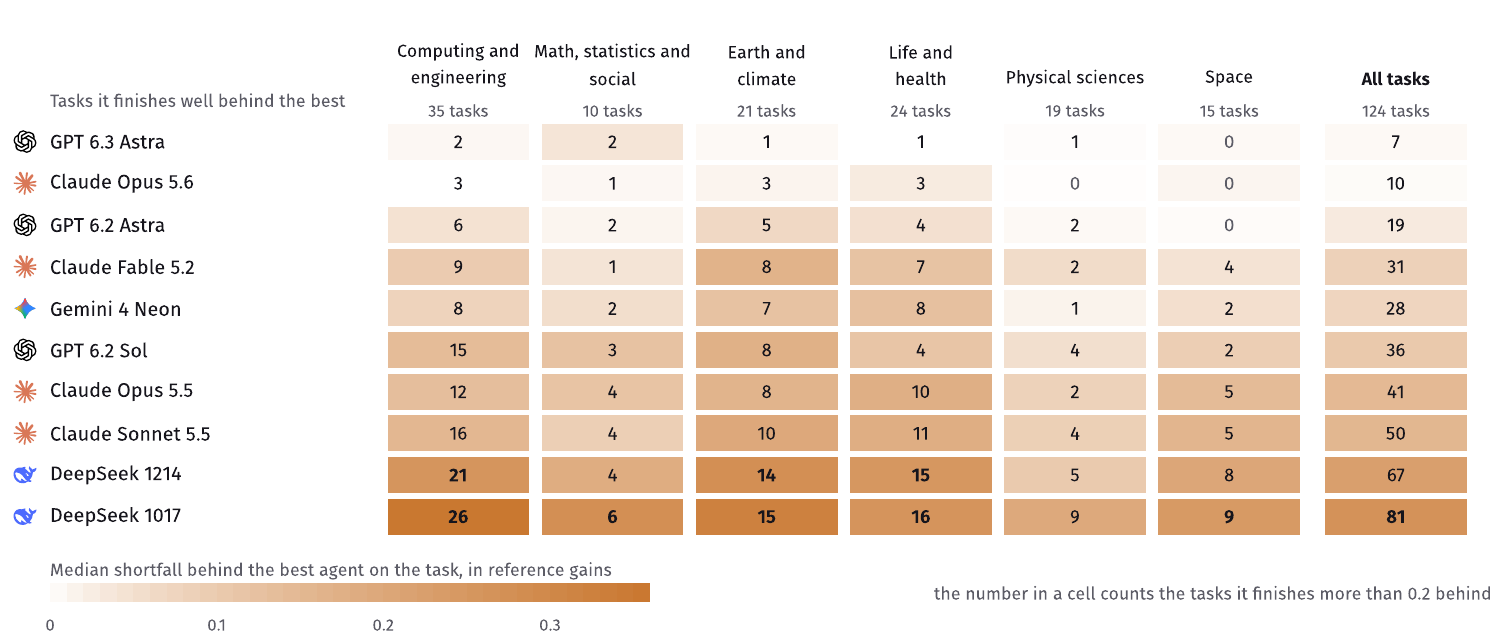}
  \caption{\textbf{Where each agent loses.} Colour: the median shortfall behind the task's best agent, over the tasks of one area,
  in reference gains. Number: the tasks of that area on which the agent finishes more than \N{loss.heavy} reference gains behind
  the best. Rows are in index order.}
  \label{fig:loss}
\end{figure}

The colour in each cell is the median gap to the task's best score in reference gains. Counts show how often that gap exceeded \N{loss.heavy}. A single extreme result can affect a mean much more than a median. The permutation comparison gave $\chi^2=\N{loss.chi}$ on \N{loss.df} degrees of freedom, $p=\N{loss.p}$. The largest cell residual had magnitude \N{loss.maxres} standard deviations.

\begin{table}[!ht]
\centering
\caption{\textbf{Examples of task and agent behaviour.} The examples illustrate distinct reasons for a score and do not prescribe a single search policy.}
\label{tab:signs}
\small
\begin{tabularx}{\linewidth}{@{}lX@{}}
\toprule
Observation & Example \\
\midrule
Informative check & \N{ex.good.task} had rank correlation \N{ex.good.fid} and a single leader. \\
Mismatched check & Nickel-strain pooled errors across modes that the sealed metric weighted separately. \\
Unreliable check & Language-response had median rank correlation \N{ins.fid.language}. \\
Early commitment & Opus~5.6 averaged \N{opus56.first} at the first recorded version and \N{opus56.mean} at the end. \\
Repeated revision & Astra~6.3 averaged \N{astra.first} at its first version and \N{astra.mean} at the end. \\
Limited revision & Flash~1017 kept a median of \N{beh.steps.dpsk} steps and finished at \N{dpsk.mean}. \\
\bottomrule
\end{tabularx}
\end{table}
\clearpage
\section{Protocol details}
\label{app:protocol}

\subsection{Runs and dates}

\begin{table}[ht]
\caption{\textbf{Agents in the study.} All runs use reasoning effort xhigh.}
\label{tab:agents}
\begin{tabular}{@{}l l l r@{}}
\toprule
\hd{Agent} & \hd{Model} & \hd{Harness} & \hd{Runs} \\
\midrule
Astra 6.3 & GPT 6.3 Astra & Codex & 124 \\
Opus 5.6 & Claude Opus 5.6 & Claude Code & 124 \\
Astra 6.2 & GPT 6.2 Astra & Codex & 124 \\
Fable & Claude Fable 5.2 & Claude Code & 124 \\
Neon & Gemini 4 Neon & agy & 124 \\
Sol & GPT 6.2 Sol & Codex & 124 \\
Opus 5.5 & Claude Opus 5.5 & Claude Code & 124 \\
Sonnet & Claude Sonnet 5.5 & Claude Code & 124 \\
DeepSeek 1214 & DeepSeek v4.1 Flash 1214 & Claude Code & 124 \\
DeepSeek 1017 & DeepSeek v4.1 Flash 1017 & Claude Code & 124 \\

\bottomrule
\end{tabular}
\end{table}
\N{n.Agentsw} agents ran each task once, all at reasoning effort xhigh (Table~\ref{tab:agents}): Astra 6.3, Sol and DeepSeek 1017
between 2026-12-13 22:32 and 2026-12-14 13:27 Pacific, Opus 5.5 and Sonnet between 2026-12-14 21:38 and 2026-12-15
07:17, DeepSeek 1214 between 2026-12-15 18:24 and 2026-12-16 02:03, Astra 6.2 between 2026-12-16 02:32 and 17:05, Neon
between 2026-12-15 02:12 and 2026-12-17 01:12, and Fable between 2026-12-16 22:48 and 2026-12-20 04:38, with some runs of the other agents following on 2026-12-15 and 16. Opus 5.6 came last, on 2026-12-21 between 15:17 and 20:35, and is reported here on the \N{n.tasks} tasks kept in the study. Astra 6.3 and Astra 6.2 are short for
GPT~6.3 Astra and GPT~6.2 Astra; Astra 6.2 here is one session per task from the inherited program, not the climb of several rounds that sets the anchor (Section~\ref{sec:scoring}), which the same model made. The statistics hold \N{n.runs}
finished runs.\N{pending.note} On \N{n.long} tasks the submitted program gets a longer time limit than in the
task's original package (60 to 480 seconds instead of 8 to 165); our conversion requires the reference to finish within
half the limit.
Eight Sonnet runs received no model answer for their last 71 to 104 minutes, when the service that supplies the Claude
models failed on 2026-12-15 at 07:19; we discarded them and ran those tasks again.

\paragraph{Which DeepSeek build.} DeepSeek released an update of v4.1 Flash, build 1214, on 2026-12-14, the day our
DeepSeek runs took place, and our provider serves every build under one model name that its replies do not qualify. We
treat these runs as the earlier build, 1017. The first started before the update was announced, and the share of turns
with several tool calls, which the update is documented to raise, showed no jump in the 101 runs we checked. The provider's
catalogue switched builds during the runs, so we cannot rule out that some of them used the new one. From 2026-12-15
18:24 we ran build 1214 on all the tasks as a separate agent, with the same harness, provider and settings.

\paragraph{How Neon was run.} Gemini~4 Neon ran in Google's \texttt{agy} command-line agent. \texttt{agy} runs outside the
task's machine and acts inside the task's container through a remote shell, with web search switched off; the session
limit, the save command and the grading are the same as for the other agents. \N{neon.frozen} Neon sessions were frozen once, for
31 to 70 minutes, until the provider's usage window reset. The machine was suspended and the session clock stopped with
it, so these sessions kept their full time to within two minutes.

\subsection{Session, machine and recovery}

\paragraph{Session.}
240 minutes of agent time and a 10 million output-token budget. The agent may stop earlier by ending its turn. It reads the clock from the Visible check.

\paragraph{Machine.}
One fresh 8-vCPU cloud VM per run, never reused, with the task's own CPU and memory limits inside it. All runs of a task used the same machine type.

\paragraph{Network.}
The agent's container reaches only the model endpoint and package mirrors. The Hidden grader runs with no network.

\paragraph{Resilience.}
Codex sessions run under a resume wrapper and a watchdog that resumes a stalled session. A run that ends on an infrastructure fault before doing any work is voided and launched again (2 launches). Three Neon sessions filled their machine's disk, so that their program could not be saved; those tasks were run again with a larger disk. Three DeepSeek 1214 sessions (mds-diffusion, nethack-highscores, wake-assimilation) ended early because the model returned empty output; they were voided and run again, and the statistics use the reruns. The version-level analyses, built from the released traces, still hold the earlier runs for these three tasks.

\paragraph{Fallback model.}\label{app:fallback}
Claude Code can switch to a fallback model during a run. In \N{opus.fbruns} of the \N{opus.runs} Opus runs some steps were answered by Claude Opus~5 instead of Opus~5.5: \N{opus.fbsteps} of \N{opus.steps} agent steps (\N{opus.fbpct}\%), and most of the run in \N{opus.fbmost} of them. These runs are kept as Opus runs. Without them Opus's mean is \N{opus.nofb.mean} on \N{opus.nofb.n} tasks, where Sol's is \N{sol.nofb.mean} and Sonnet's \N{sonnet.nofb.mean}. No Sonnet or Fable run used a fallback.

Opus~5.6's safeguards refused the work on \N{opus56.fbruns} tasks: mds-diffusion and random-qbf (category cryptanalysis), protein-abundance and reaction-disconnections (category bio). Claude Code 2.1.337, which every other Claude Code agent used, has no fallback for this model, so these first attempts ended within a minute; we voided them and ran the tasks again on version 2.1.354, which hands the rest of the session to an older model. That model did every counted step: Opus~5.5 on the first two tasks, Opus~5 on the last two. We keep them as Opus~5.6 runs; without them its mean is \N{opus56.nofb.mean} on \N{opus56.nofb.n} tasks, against \N{opus56.mean3} on all. On three more tasks (css-erasure, entangled-erasure-codes and rna-gap-reconstruction) single requests were refused and Opus~5.6 then finished the run itself. In all, \N{opus56.cc337} Opus~5.6 runs used version 2.1.337 and \N{opus56.cc354} used 2.1.354; replies could have up to 128,000 tokens in both, as for Opus~5.5.

\subsection{Grading the curves}
\label{app:grading}

We distinguish grading coverage from the sample used to plot time curves. Earlier processing graded some long runs in full. For time curves we retain at most 30 distinct intermediate versions per run, the first ten and 20 spread evenly over the rest including the last. This sampling affects \N{n.capped} runs. We also include the submitted program. Each version is graded in the
task's own images on a fresh machine, which must first reproduce the recorded Hidden score of the task's shipped
solution. Long runs are split across several machines and merged with the task's own curve tool. A version's place on a
curve is the number of model API calls the agent had made when it saved it; one agent step of the run's trajectory is
one call in every harness. Figure~\ref{fig:landing} places it instead at the output tokens of those calls, reasoning included;
the Gemini harness reports reasoning tokens only per run, so we spread them over its calls in proportion to their output. For a version saved from inside a script, which the trajectory does not show, the saved folder's timestamp gives the time.

No run in the final set ended on an error, and none was cut short by a model provider's quota. The \N{n.agentsw} agents saved
\N{n.versions} distinct versions. We graded \N{n.vgraded} of them and the \N{n.runs} finals, \N{n.programs} programs in all; the
\N{n.vnot} unevaluated versions from \N{n.partruns} long runs (\N{n.partwho}) account for most of the shortfall. A further \N{n.vlost} versions could not be graded (Appendix~\ref{app:host}). The analysis
uses each run's own Hidden score as its final; the curve's re-graded final agrees with it in \N{rg.exact} of
\N{rg.total} runs (Appendix~\ref{app:host}).

\subsection{Effects of the grading machine}
\label{app:host}

The main hazard in grading thousands of saved programs is the host: a program that adapts to its time budget scores
lower on a slower machine, even when the grader itself is stable.

\paragraph{Host sensitivity.}
In \N{rg.diff} of \N{rg.total} runs the curve's re-graded final differs from the run's own Hidden score, on \N{rg.tasks} tasks. In \N{rg.small} the gap is under 1\%. The \N{rg.big} larger gaps are \N{rg.bigmin}\% to \N{rg.bigmax}\%, and most of them came from finals graded on a different machine type than the run. The shipped solution passed the host check in each case, because it does not depend on time; the agents' programs did. A slower type could also push a program past its time limit and score it 0. We therefore graded all 63 versions that had scored 0 on a type other than the run's (29 runs) again on the run's own type: 46 of them, in 15 runs, then scored above 0, and 17 scored 0 again. The curves use the new scores. In \N{rg.zero} runs, both Neon's, the final scored 0 when graded again although the machine type was the run's own; these programs take long to run, but we have not traced the cause. One Astra 6.2 final, on sea-ice mapping, scored half of the run's own result on the same type. Before that we had re-graded six of the larger gaps on the run's own machine type: four reproduce the run's score exactly and the other two come within 1.3\% and 0.2\%. Their other versions were graded on the other type: consistent with each other, but offset from the run's own score.

\paragraph{One damaged copy.}
In Opus~5.6's run on action-repetitions two program files have names that differ only in case, and our archive disk kept one of them, so its later versions could not be graded; they are left off its curve. The run's own final score was measured before the copy and is unaffected.

\paragraph{Timing drift.}
The \N{rg.small} small gaps are of the size a second timing of the same program produces. The two re-graded finals above that did not reproduce exactly show the same drift on the run's own machine type.

\paragraph{Repeated versions.}
Agents often save a version identical to an earlier one. Grading each distinct program once removes these. A split grading whose share held only repeats was first reported as a failure; this happened in 4 runs and was fixed in the grading tool.

\paragraph{Slow graders.}
One version can take up to about 27 minutes to grade, so long runs were split across several VMs. Three parts of one run hit the six-hour limit on a grading command. Finished points were copied off every 10 minutes, so 32 of their 39 versions were kept; the other 7 were graded again.

\paragraph{Duplicate gradings.}
Two schedulers occasionally started the same grading twice. Where both copies finished, they agreed on every point.

\subsection{Task audit}
\label{app:audit}
We read the tool calls of every run on \N{audit.n} tasks flagged for unusual scores, before Opus~5.6 joined, and found no
case of an agent reading sealed data or tampering with the grader: no run read the sealed data, the reward files or the
grader's code. The audit found these properties
of tasks that readers should know. On forest-carbon the instruction lets agents fit on the
labelled practice sites, and four of the agents we audited did (both DeepSeek builds, Sonnet and Opus~5.5). Their
self-check is then in-sample, which explains DeepSeek~1017's score of \N{fc.dpsk} there. On
nickel-strain and air-sensor-calibration the self-check weights modes or gases differently
from the sealed grader (a pooled error against per-mode rescaling; in the pooled error carbon
monoxide, measured in ppb, dominates), so the Visible check is not the task's metric; both are set aside (Section~\ref{sec:qualify}). Futures-scarcity-spells caps
its reward at a skill of 0.25, so its top is flat. Of the \N{n.ran} tasks we ran, we set aside the
\N{n.dropw} described in Section~\ref{sec:qualify}; on the four saturated ones it covered (lucas-prime-search, lineup-inference,
layered-seismograms and weighted-cnf, which nine agents ran) the audit confirmed that exact answers are reachable.
The author's reference was measured on the original package when each task was built, and three conversions doubled
the time limit (lucas-prime-search from 9 to 16~s, gulf-stream-altimetry from 15 to 30~s, nickel-strain from 4 to 8~s).
\section{Additional results}
\label{app:results}

\subsection{Tokens and cost}
\label{app:cost}

\begin{table}[ht]
\caption{\textbf{Tokens and cost per run.} Means over the \N{n.tasks} tasks. Cost at public list prices (USD per million tokens:
uncached input, cached input, output) checked on 2026-12-21; cache writes are not logged and are billed as input, and no batch,
off-peak or subscription discount is applied. Neon's output includes its thinking tokens. Computed by \texttt{analysis/build\_cost.py}.}
\label{tab:cost}
\centering\small
\begin{tabular}{@{}lrrrrrr@{}}
\toprule
Agent & Prices & Input (M) & Cached & Output (M) & Cost (\$) & Mean score \\
\midrule
GPT 6.3 Astra & 8/0.4/40 & 72.8 & 95\% & 0.21 & 63 & 1.03 \\
Claude Opus 5.6 & 4/0.2/20 & 28.9 & 95\% & 0.23 & 16 & 1.01 \\
GPT 6.2 Astra & 8/0.4/40 & 88.7 & 96\% & 0.35 & 75 & 0.98 \\
Claude Fable 5.2 & 10/0.2/40 & 29.5 & 94\% & 0.36 & 38 & 0.96 \\
Gemini 4 Neon & 3/0.15/15 & 46.9 & 97\% & 0.87 & 24 & 0.95 \\
GPT 6.2 Sol & 2/0.1/10 & 81.6 & 97\% & 0.23 & 15 & 0.94 \\
Claude Opus 5.5 & 4/0.2/20 & 33.2 & 96\% & 0.22 & 16 & 0.91 \\
Claude Sonnet 5.5 & 2.5/0.1/10 & 31.7 & 97\% & 0.23 & 7.44 & 0.90 \\
DeepSeek v4.1 Flash 1214 & 0.15/0.003/0.6 & 62.0 & 99\% & 0.33 & 0.49 & 0.84 \\
DeepSeek v4.1 Flash 1017 & 0.15/0.003/0.6 & 55.4 & 99\% & 0.29 & 0.46 & 0.79 \\

\bottomrule
\end{tabular}
\end{table}

\subsection{Fields and areas}
\label{app:areas}

\begin{table}[ht]
\caption{\textbf{The \N{n.tasks} tasks by OECD field of science.} Fields of research and development of the Frascati
Manual~\citep{oecd2015frascati}, broad and second level; \N{ford.nsub} second-level fields hold at least one task, and the
agricultural sciences none. The profile in Table~\ref{tab:sii} joins them into eight groups of at least six tasks: mathematics and
computing (1.1, 1.2), physical (1.3), chemistry and materials (1.4, 2.5), earth and environment (1.5), biological (1.6),
engineering (2.1--2.7 but 2.5), medical (3.x) and social and humanities (5.x, 6.x).}
\label{tab:ford}
\begin{tabular*}{\textwidth}{@{\extracolsep{\fill}}l l r@{}}
\toprule
\hd{Broad field} & \hd{Second-level field} & \hd{Tasks} \\
\midrule
Natural sciences & 1.1 Mathematics & 6 \\
 & 1.2 Computer and information sciences & 18 \\
 & 1.3 Physical sciences & 21 \\
 & 1.4 Chemical sciences & 6 \\
 & 1.5 Earth and related environmental sciences & 16 \\
 & 1.6 Biological sciences & 12 \\
Engineering and technology & 2.1 Civil engineering & 2 \\
 & 2.2 Electrical, electronic and information engineering & 8 \\
 & 2.3 Mechanical engineering & 6 \\
 & 2.5 Materials engineering & 3 \\
 & 2.7 Environmental engineering & 8 \\
Medical and health sciences & 3.1 Basic medicine & 6 \\
 & 3.2 Clinical medicine & 6 \\
Social sciences & 5.2 Economics and business & 1 \\
 & 5.4 Sociology & 3 \\
Humanities and the arts & 6.1 History and archaeology & 1 \\
 & 6.2 Languages and literature & 1 \\

\bottomrule
\end{tabular*}
\end{table}

The index weighs every task the same. The natural sciences and engineering hold \N{ford.natengshare}\% of the tasks
(\N{ford.nat} and \N{ford.eng}), medicine \N{ford.med}, the social sciences \N{ford.soc} and the humanities \N{ford.hum}; an index
that weighed each field equally would let the six social and humanities tasks count as much as the \N{ford.nat} natural-science
ones, so SII measures science intelligence on this mix of fields. The six areas below are the grouping of Figure~\ref{fig:landing}.

\begin{figure}[ht]
\centering
\includegraphics{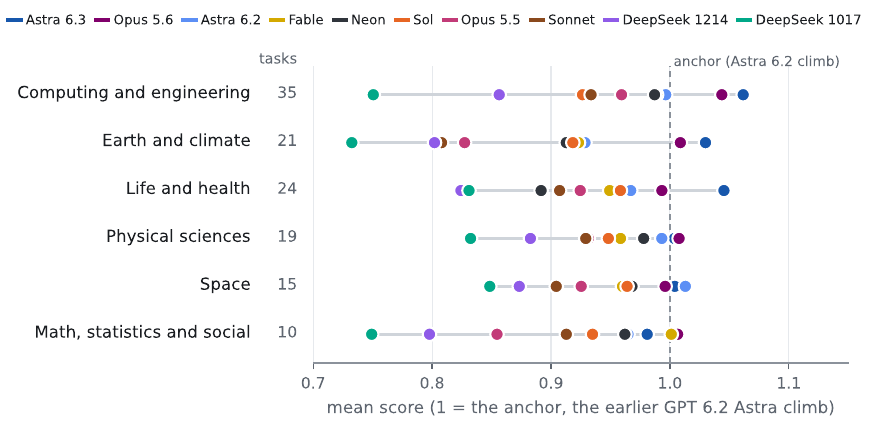}
\caption{\textbf{Mean score by area.} Each agent is averaged over the tasks it ran there. Higher is better. The number is the area's task count. In life and
health the two DeepSeek dots coincide.}
\label{fig:areas}
\end{figure}

\begin{table}[ht]
\caption{\textbf{The \N{n.tasks} tasks by area.}}
\label{tab:areas}
\begin{tabularx}{\textwidth}{@{}l r Y@{}}
\toprule
\hd{Area} & \hd{Tasks} & \hd{Fields included} \\
\midrule
Computing and engineering & \N{area.comp} & computer vision, cryptography, data compression, EDA and hardware, HPC, logic and
verification, NLP and IR, algorithms, games and agents, signal processing, robotics, engineering, energy,
transportation, operations research \\
Life and health & \N{area.life} & medicine, neuroscience, biology, ecology \\
Earth and climate & \N{area.earth} & weather and climate, earth science, atmospheric science, oceanography, remote sensing \\
Physical sciences & \N{area.phys} & physics, chemistry, materials, quantum, imaging physics \\
Space & \N{area.space} & space physics, astronomy, planetary and space operations, aerospace \\
Math, statistics and social & \N{area.math} & math, statistics and forecasting, economics, social science, other \\
\bottomrule
\end{tabularx}
\end{table}
Astra 6.3 has the highest mean in every area but space, where it is level with Astra 6.2, physical sciences, where it is level with Opus 5.6, and math, statistics and social science, where Opus 5.6 and Fable are ahead; the two DeepSeek builds have the
two lowest (Figure~\ref{fig:areas}). Neon is level with Astra 6.2 in computing and engineering and in earth and climate, but
below Sol, Opus 5.5 and Sonnet in the life sciences; the order of the four middle agents changes from area to area. The newer build is ahead of the older one everywhere but in the
life sciences, where they are level. On the \N{n.sharedlife} life-science tasks the means are \N{l5.astra} for Astra 6.3, \N{l5.opus56} for Opus 5.6, \N{l5.a62} for Astra 6.2, \N{l5.fable} for Fable, \N{l5.neon} for Neon,
\N{l5.sol} for Sol, \N{l5.opus} for Opus 5.5, \N{l5.sonnet} for Sonnet, \N{l5.ds14} for DeepSeek 1214 and \N{l5.dpsk} for
DeepSeek 1017; without Neon and Fable, the first six are in the same order as overall.
Per-task scores are rank-correlated between agents (Spearman \N{sp.min} to \N{sp.max} over the \N{sp.npairs} pairs, highest
between \N{sp.maxpair} and lowest between \N{sp.minpair}). Part of this is the scale itself: on some tasks every
agent comes close to the anchor, on others every agent stays well below it.

\subsection{Final scores and head-to-head counts}
\paragraph{Sensitivity to the draw scale.}
The SII fit uses $1/60$ of the climb gain as its draw threshold. For comparison with the earlier change analyses, Table~\ref{tab:pairs} uses $1/60$ of the author's reference gain, rounded to 0.017 in captions. With the reference threshold Astra~6.3 records 37 wins, 49 draws and 38 losses against Opus~5.6. With the index threshold it records 35, 57 and 32. The index includes all opponents and the fixed anchor. It is fitted on final scores using the index rule throughout.

\begin{figure*}[ht]
  \centering
  \includegraphics[width=\textwidth]{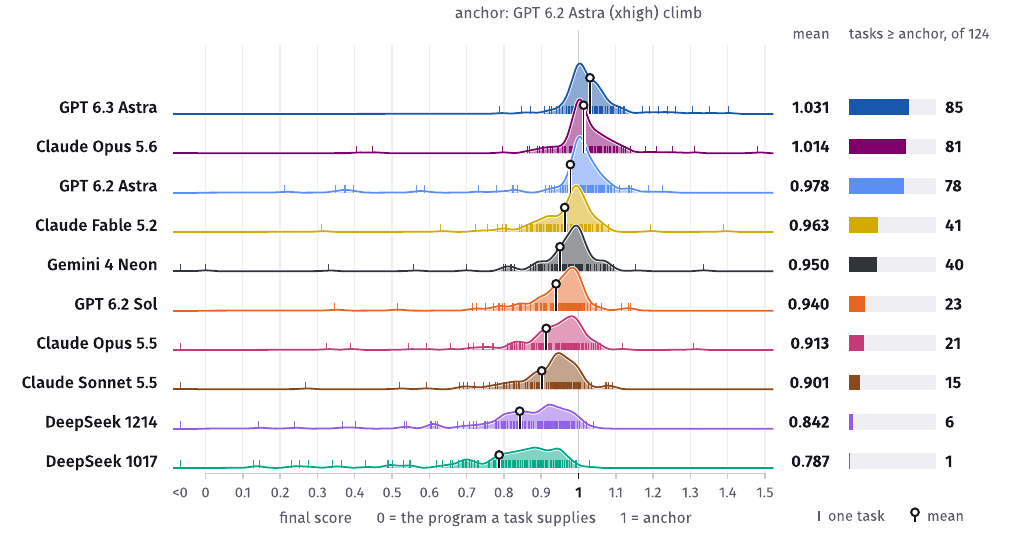}
  \caption{\textbf{Final scores.} One row per agent, ordered by mean. Each ridge is the distribution of the
  agent's \N{n.tasks} final scores (one tick per task); the pin marks the mean. Grid line at 1: the anchor, an earlier
  GPT~6.2 Astra (xhigh) climb. Scores below 0 are marked at the left edge. Right: mean, and tasks at or above the anchor.}
  \label{fig:final}
\end{figure*}

Figure~\ref{fig:final} shows each agent's distribution of final scores; Table~\ref{tab:final} gives the means and the counts above each mark, Table~\ref{tab:pairs} the wins, ties and losses of every pair, and
Table~\ref{tab:ci} the differences between agents that are close in the ranking.

\begin{table}[ht]
\caption{\textbf{Final scores.} The mean and the number of runs at or above the task author's reference and at or above the anchor (1), the earlier GPT~6.2 Astra climb. In the last column scores within 0.017 reference gains count as tied.}
\label{tab:final}
\begin{tabular*}{\textwidth}{@{\extracolsep{\fill}}l r r r r r@{}}
\toprule
 & & & \hd{At or above} & \hd{At or above} & \hd{Best of \N{n.agentsw}} \\[-2pt]
\hd{Agent} & \hd{Tasks} & \hd{Mean} & \hd{the reference} & \hd{the anchor} & \hd{or tied} \\
\midrule
GPT 6.3 Astra & 124 & 1.03 & 123 of 124 & 85 of 124 & 75 of 124 \\
Claude Opus 5.6 & 124 & 1.01 & 123 of 124 & 81 of 124 & 75 of 124 \\
GPT 6.2 Astra & 124 & 0.98 & 115 of 124 & 78 of 124 & 57 of 124 \\
Claude Fable 5.2 & 124 & 0.96 & 123 of 124 & 41 of 124 & 23 of 124 \\
Gemini 4 Neon & 124 & 0.95 & 119 of 124 & 40 of 124 & 26 of 124 \\
GPT 6.2 Sol & 124 & 0.94 & 119 of 124 & 23 of 124 & 5 of 124 \\
Claude Opus 5.5 & 124 & 0.91 & 119 of 124 & 21 of 124 & 9 of 124 \\
Claude Sonnet 5.5 & 124 & 0.90 & 120 of 124 & 15 of 124 & 7 of 124 \\
DeepSeek v4.1 Flash 1214 & 124 & 0.84 & 114 of 124 & 6 of 124 & 3 of 124 \\
DeepSeek v4.1 Flash 1017 & 124 & 0.79 & 103 of 124 & 1 of 124 & 1 of 124 \\

\bottomrule
\end{tabular*}
\end{table}
\begin{table}[ht]
\caption{\textbf{Reference-scale sensitivity comparison} on the \N{n.shared} tasks: wins\,/\,ties\,/\,losses of the row agent against the column
agent (ties within 0.017 reference gains).}
\label{tab:pairs}
\setlength{\tabcolsep}{1.5pt}\fontsize{7.4}{9.6}\selectfont
\begin{tabular*}{\textwidth}{@{\extracolsep{\fill}}l c c c c c c c c c c@{}}
\toprule
 & \hd{Astra} & \hd{Opus} & \hd{Astra} & & & & \hd{Opus} & & \hd{DeepSeek} & \hd{DeepSeek} \\[-2pt]
 & \hd{6.3} & \hd{5.6} & \hd{6.2} & \hd{Fable} & \hd{Neon} & \hd{Sol} & \hd{5.5} & \hd{Sonnet} & \hd{1214} & \hd{1017} \\
\midrule
Astra 6.3 & \textcolor{muted}{--} & 37/49/38 & 49/56/19 & 89/26/9 & 81/33/10 & 110/10/4 & 106/12/6 & 111/10/3 & 118/4/2 & 121/1/2 \\
Opus 5.6 & 38/49/37 & \textcolor{muted}{--} & 48/48/28 & 83/29/12 & 83/26/15 & 102/14/8 & 105/13/6 & 106/12/6 & 117/4/3 & 122/1/1 \\
Astra 6.2 & 19/56/49 & 28/48/48 & \textcolor{muted}{--} & 77/28/19 & 69/35/20 & 94/17/13 & 93/15/16 & 97/13/14 & 106/5/13 & 110/1/13 \\
Fable & 9/26/89 & 12/29/83 & 19/28/77 & \textcolor{muted}{--} & 34/42/48 & 60/35/29 & 77/32/15 & 85/27/12 & 110/7/7 & 117/6/1 \\
Neon & 10/33/81 & 15/26/83 & 20/35/69 & 48/42/34 & \textcolor{muted}{--} & 68/27/29 & 83/24/17 & 86/26/12 & 109/9/6 & 118/3/3 \\
Sol & 4/10/110 & 8/14/102 & 13/17/94 & 29/35/60 & 29/27/68 & \textcolor{muted}{--} & 61/30/33 & 73/28/23 & 107/7/10 & 110/9/5 \\
Opus 5.5 & 6/12/106 & 6/13/105 & 16/15/93 & 15/32/77 & 17/24/83 & 33/30/61 & \textcolor{muted}{--} & 53/38/33 & 97/16/11 & 105/9/10 \\
Sonnet & 3/10/111 & 6/12/106 & 14/13/97 & 12/27/85 & 12/26/86 & 23/28/73 & 33/38/53 & \textcolor{muted}{--} & 88/18/18 & 98/14/12 \\
DeepSeek 1214 & 2/4/118 & 3/4/117 & 13/5/106 & 7/7/110 & 6/9/109 & 10/7/107 & 11/16/97 & 18/18/88 & \textcolor{muted}{--} & 78/20/26 \\
DeepSeek 1017 & 2/1/121 & 1/1/122 & 13/1/110 & 1/6/117 & 3/3/118 & 5/9/110 & 10/9/105 & 12/14/98 & 26/20/78 & \textcolor{muted}{--} \\

\bottomrule
\end{tabular*}
\end{table}

\begin{table}[ht]
\caption{\textbf{Paired differences in mean score.} Row minus column agent, with 95\% bootstrap intervals over tasks. An interval
that excludes 0 separates the pair for this choice of tasks.}
\label{tab:ci}
\centering\small
\begin{tabular}{@{}llrl@{}}
\toprule
Higher mean & Lower mean & Difference & Interval \\
\midrule
GPT 6.3 Astra & Claude Opus 5.6 & 0.017 & [$-$0.002, 0.040] \\
GPT 6.3 Astra & GPT 6.2 Astra & 0.053 & [0.023, 0.087] \\
Claude Opus 5.6 & GPT 6.2 Astra & 0.036 & [0.003, 0.072] \\
Claude Opus 5.6 & Claude Fable 5.2 & 0.051 & [0.036, 0.065] \\
Claude Opus 5.6 & Claude Opus 5.5 & 0.100 & [0.074, 0.134] \\
GPT 6.2 Astra & Claude Fable 5.2 & 0.015 & [$-$0.020, 0.048] \\
GPT 6.2 Astra & Gemini 4 Neon & 0.028 & [$-$0.013, 0.070] \\
Claude Fable 5.2 & Gemini 4 Neon & 0.013 & [$-$0.011, 0.045] \\
Claude Fable 5.2 & GPT 6.2 Sol & 0.023 & [0.006, 0.042] \\
Gemini 4 Neon & GPT 6.2 Sol & 0.011 & [$-$0.025, 0.039] \\
Gemini 4 Neon & Claude Opus 5.5 & 0.037 & [$-$0.001, 0.077] \\
Gemini 4 Neon & Claude Sonnet 5.5 & 0.049 & [0.011, 0.087] \\
GPT 6.2 Sol & Claude Opus 5.5 & 0.026 & [$-$0.001, 0.061] \\
GPT 6.2 Sol & Claude Sonnet 5.5 & 0.038 & [0.014, 0.069] \\
Claude Opus 5.5 & Claude Sonnet 5.5 & 0.012 & [$-$0.003, 0.025] \\
Claude Opus 5.5 & DeepSeek v4.1 Flash 1214 & 0.071 & [0.050, 0.092] \\
Claude Sonnet 5.5 & DeepSeek v4.1 Flash 1214 & 0.059 & [0.040, 0.079] \\
Claude Sonnet 5.5 & DeepSeek v4.1 Flash 1017 & 0.114 & [0.089, 0.141] \\
DeepSeek v4.1 Flash 1214 & DeepSeek v4.1 Flash 1017 & 0.055 & [0.035, 0.077] \\

\bottomrule
\end{tabular}
\end{table}

\subsection{Curves and session use}

\begin{figure}[ht]
\centering
\includegraphics{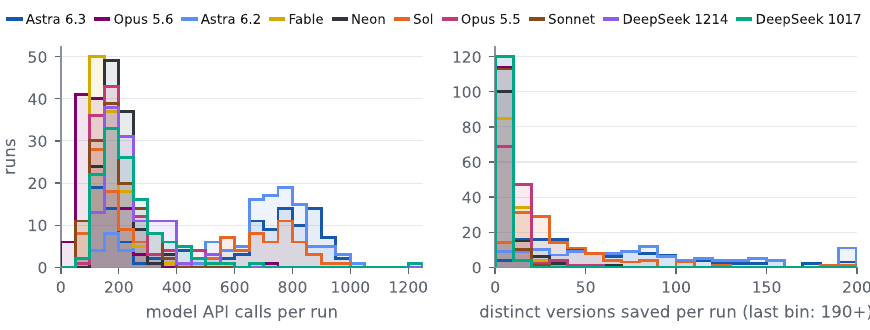}
\caption{\textbf{How the agents spend the session.} Left: model API calls per run. The GPT agents' runs fall into two
groups, those that stop early and those that work to the 240-minute limit; Neon nearly always works close to the
limit; the Opus agents, Sonnet and the DeepSeek agents always stop on their own, and Fable nearly always. Right: distinct versions saved per run.}
\label{fig:sessions}
\end{figure}

\begin{table}[ht]
\caption{\textbf{Curve statistics.} First version, gain and share are means over the tasks (share: mean first version over
mean final). A final within 0.017 reference gains of the run's best version counts as the best version, because
successive versions on a plateau differ by about that much. Grading adds far less: graded twice, a run's final gets the same
sealed score in \N{rg.exact} of \N{rg.total} runs and differs by 1\% or more in \N{rg.big}, mostly on another machine type
(Appendix~\ref{app:host}). Drops are in reference gains. Left out are runs that saved no version
distinct from the inherited program and the final: \N{nocurve.list}.}
\label{tab:curves}
\setlength{\tabcolsep}{4pt}
\begin{tabular*}{\textwidth}{@{\extracolsep{\fill}}l r r r r r@{}}
\toprule
 & \hd{First} & \hd{Gain, first} & \hd{First version's} & \hd{Final is the} & \hd{Drop over} \\[-2pt]
\hd{Agent} & \hd{version} & \hd{to final} & \hd{share of final} & \hd{best version} & \hd{0.083 (runs)} \\
\midrule
GPT 6.3 Astra & 0.67 & 0.36 & 65\% & 111 of 124 & 30 \\
Claude Opus 5.6 & 0.88 & 0.13 & 87\% & 119 of 124 & 10 \\
GPT 6.2 Astra & 0.63 & 0.35 & 64\% & 112 of 124 & 51 \\
Claude Fable 5.2 & 0.78 & 0.18 & 81\% & 121 of 124 & 5 \\
Gemini 4 Neon & 0.81 & 0.14 & 85\% & 111 of 122 & 18 \\
GPT 6.2 Sol & 0.63 & 0.31 & 67\% & 115 of 124 & 31 \\
Claude Opus 5.5 & 0.74 & 0.17 & 81\% & 119 of 124 & 4 \\
Claude Sonnet 5.5 & 0.73 & 0.18 & 81\% & 121 of 124 & 3 \\
DeepSeek v4.1 Flash 1214 & 0.73 & 0.12 & 86\% & 112 of 115 & 3 \\
DeepSeek v4.1 Flash 1017 & 0.64 & 0.15 & 81\% & 119 of 121 & 4 \\

\bottomrule
\end{tabular*}
\end{table}
\begin{figure}[t]
\centering
\includegraphics{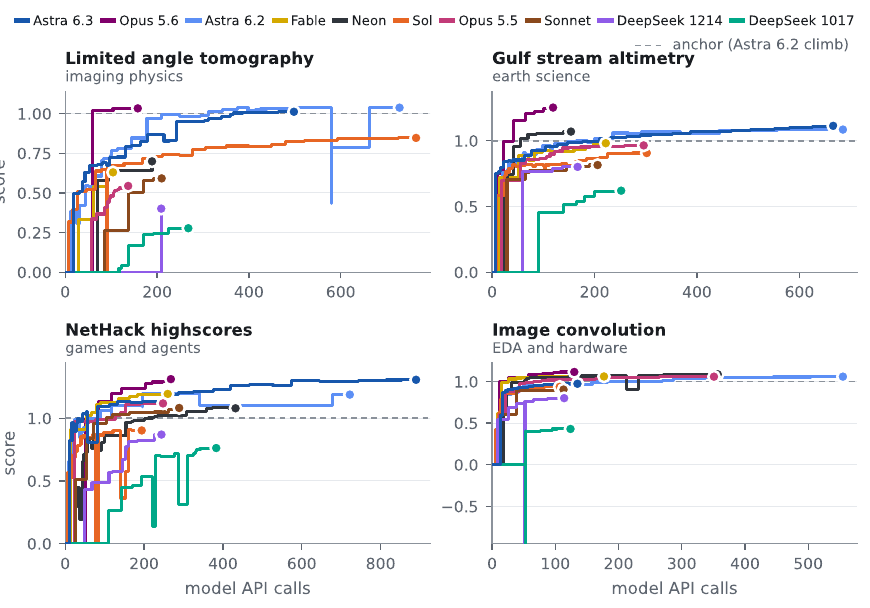}
\caption{\textbf{Example climbs.} Four climbs of the \N{n.agentsw} agents (tasks outside the life sciences, chosen for clear differences between
the agents). Each step
is a saved version's Hidden score, placed at the model API call when it was saved; the dot marks the submitted program.
Dashed: the anchor (1), the earlier GPT~6.2 Astra climb. The climbs rise fast, then refine slowly, and are not monotone.}
\label{fig:examples}
\end{figure}
The climbs have a common shape (Figure~\ref{fig:landing}, centre, Table~\ref{tab:time}): a fast rise, then a long slow tail. Counted
in model API calls, on average Astra 6.3 saves a first version at call \N{astra.cfirst} and Sol at call \N{sol.cfirst}, and they reach 90\% of
their final score by call \N{astra.c90} and call \N{sol.c90}, out of a mean of \N{astra.calls} calls per run for Astra 6.3
and \N{sol.calls} for Sol. Their mean curves pass the author's reference at call \N{astra.cref} and call \N{sol.cref}.
Astra 6.2 makes the most calls, a mean of \N{a62.calls} in \N{a62.min} minutes, and saves the most versions, a mean of
\N{a62.versions}; its curve passes the author's reference at call \N{a62.cref}. Half of its runs save by call \N{a62.cfirstmed}, but
\N{a62.late} save nothing in their first 100 calls, which puts its mean first save at call \N{a62.cfirst}. The
Claude agents work longer before they save: Opus 5.6 first saves at call \N{opus56.cfirst}, Opus 5.5 at call \N{opus.cfirst}, Sonnet at call
\N{sonnet.cfirst} and Fable at call \N{fable.cfirst}, and their mean curves pass the author's reference at call \N{opus56.cref}, \N{opus.cref}, \N{sonnet.cref} and \N{fable.cref}. Opus 5.6 saves only \N{opus56.versions} versions per run, the fewest of the Claude agents. Neon
is like them in pace, with a first save at call \N{neon.cfirst} and the author's reference passed at call \N{neon.cref}, but not in length: it
has the longest sessions, a mean of \N{neon.min} minutes, \N{neon.over200} of \N{neon.runs} of them over 200 minutes. It makes few calls, a
mean of \N{neon.calls}, and saves \N{neon.versions} versions. The
DeepSeek builds wait longest: 1214 first saves at call \N{ds14.cfirst} of a mean \N{ds14.calls} and 1017 at call
\N{dpsk.cfirst} of \N{dpsk.calls}, their mean curves pass the author's reference at call \N{ds14.cref} and call \N{dpsk.cref}, and
they save a mean of \N{ds14.versions} and \N{dpsk.versions} versions. Both Opus agents, Sonnet and the DeepSeek agents always stop on
their own, and Fable ran to the limit in \N{fable.hit} of \N{fable.runs} runs (Figure~\ref{fig:sessions}). Astra 6.3 keeps refining long after the rise: its score settles within 0.017 reference gains of the
final only at a mean of call \N{astra.cnear}, and it ran to the 240-minute limit in \N{astra.hit} of \N{astra.runs}
runs, as Astra 6.2 did in \N{a62.hit}.
\begin{table}[ht]
\caption{\textbf{Session use} (means). The last three columns count model API calls from the start of the session: the first
saved version, the first version that reaches 90\% of the run's final score, and the call after which the score stays
within 0.017 reference gains of the final. These three columns cover the runs with a final score above 0 (\N{fable.ncalls} for Fable, \N{neon.ncalls} for Neon, \N{opus56.ncalls} for Opus 5.6, \N{opus.ncalls} for Opus 5.5,
\N{sonnet.ncalls} for Sonnet, \N{ds14.ncalls} for DeepSeek 1214 and \N{dpsk.ncalls} for DeepSeek 1017).}
\label{tab:time}
\setlength{\tabcolsep}{5.6pt}
\begin{tabular*}{\textwidth}{@{\extracolsep{\fill}}l r r r r r r r@{}}
\toprule
 & \hd{Session} & \hd{Hit the} & \hd{Model} & \hd{Versions} & \hd{First} & \hd{90\% of} & \hd{Within 0.017} \\[-2pt]
\hd{Agent} & \hd{(min)} & \hd{limit} & \hd{calls} & \hd{saved} & \hd{save} & \hd{final} & \hd{of final} \\
\midrule
GPT 6.3 Astra & 168 & 76 of 124 & 551 & 64 & call 13 & call 56 & call 330 \\
Claude Opus 5.6 & 171 & 0 of 124 & 130 & 5 & call 37 & call 54 & call 100 \\
GPT 6.2 Astra & 209 & 75 of 124 & 632 & 94 & call 28 & call 70 & call 370 \\
Claude Fable 5.2 & 191 & 1 of 124 & 171 & 9 & call 23 & call 46 & call 108 \\
Gemini 4 Neon & 232 & 67 of 124 & 194 & 7 & call 43 & call 70 & call 138 \\
GPT 6.2 Sol & 125 & 46 of 124 & 388 & 35 & call 11 & call 49 & call 214 \\
Claude Opus 5.5 & 166 & 0 of 124 & 197 & 11 & call 28 & call 61 & call 131 \\
Claude Sonnet 5.5 & 139 & 0 of 124 & 184 & 6 & call 41 & call 73 & call 142 \\
DeepSeek v4.1 Flash 1214 & 117 & 0 of 124 & 240 & 3 & call 120 & call 151 & call 203 \\
DeepSeek v4.1 Flash 1017 & 119 & 0 of 124 & 241 & 4 & call 106 & call 141 & call 191 \\

\bottomrule
\end{tabular*}
\end{table}

The climbs are not monotone. In about a quarter of Astra 6.3's and Sol's runs (\N{astra.drops} and \N{sol.drops} of \N{astra.runs})
and in \N{a62.drops} of Astra 6.2's, the Hidden score fell at some step by more than 0.083 reference gains between consecutive versions on
the curve, against \N{neon.drops} of Neon's and \N{opus56.drops}, \N{fable.drops}, \N{opus.drops}, \N{sonnet.drops}, \N{ds14.drops} and \N{dpsk.drops} runs of Opus 5.6, Fable, Opus 5.5, Sonnet and DeepSeek 1214 and 1017,
which all save far fewer versions. The final program is nonetheless the run's best version, within 0.017 reference gains, in \N{astra.finalbest} of
Astra 6.3's \N{astra.runs} runs and in \N{a62.within} of Astra 6.2's; submitting the best saved version instead of the last would have added a mean of only \N{astra.bmf} and \N{a62.bmf}.

\subsection{The check, agent by agent}

Table~\ref{tab:check} gives the numbers behind Figure~\ref{fig:misled} and the agreement on single changes. A change enters the table if the
version and its parent were both graded. Changes with an equal check value are left out, so the shares describe only changes the check could rank.

\begin{table}[ht]
\caption{\textbf{Reliability of the Visible check.} Halves: mean rank correlation in runs with at least eight graded versions. Better and worse: among
changes the check called better or worse than the parent version, the share where the sealed score moved the same way.}
\label{tab:check}
\centering\small
\begin{tabular}{@{}lrrrrrrr@{}}
\toprule
Agent & Runs & First half & Second half & Better & ($n$) & Worse & ($n$) \\
\midrule
GPT 6.3 Astra & 122 & 0.85 & 0.55 & 77\% & 4{,}464 & 50\% & 2{,}661 \\
Claude Opus 5.6 & 22 & 0.85 & 0.56 & 88\% & 327 & 40\% & 73 \\
GPT 6.2 Astra & 117 & 0.78 & 0.62 & 73\% & 3{,}629 & 58\% & 3{,}122 \\
Claude Fable 5.2 & 84 & 0.86 & 0.69 & 92\% & 677 & 30\% & 104 \\
Gemini 4 Neon & 38 & 0.80 & 0.54 & 89\% & 534 & 61\% & 184 \\
GPT 6.2 Sol & 120 & 0.88 & 0.67 & 86\% & 2{,}429 & 53\% & 1{,}173 \\
Claude Opus 5.5 & 97 & 0.86 & 0.53 & 88\% & 824 & 43\% & 169 \\
Claude Sonnet 5.5 & 29 & 0.89 & 0.72 & 95\% & 407 & 38\% & 63 \\
DeepSeek v4.1 Flash 1214 & 8 & 0.94 & 0.82 & 90\% & 185 & 32\% & 25 \\
DeepSeek v4.1 Flash 1017 & 18 & 0.86 & 0.64 & 90\% & 261 & 39\% & 46 \\

\bottomrule
\end{tabular}
\end{table}
\section{Further results on runs}
\label{app:more}

\begin{figure*}[t]
  \centering
  \includegraphics[width=\textwidth]{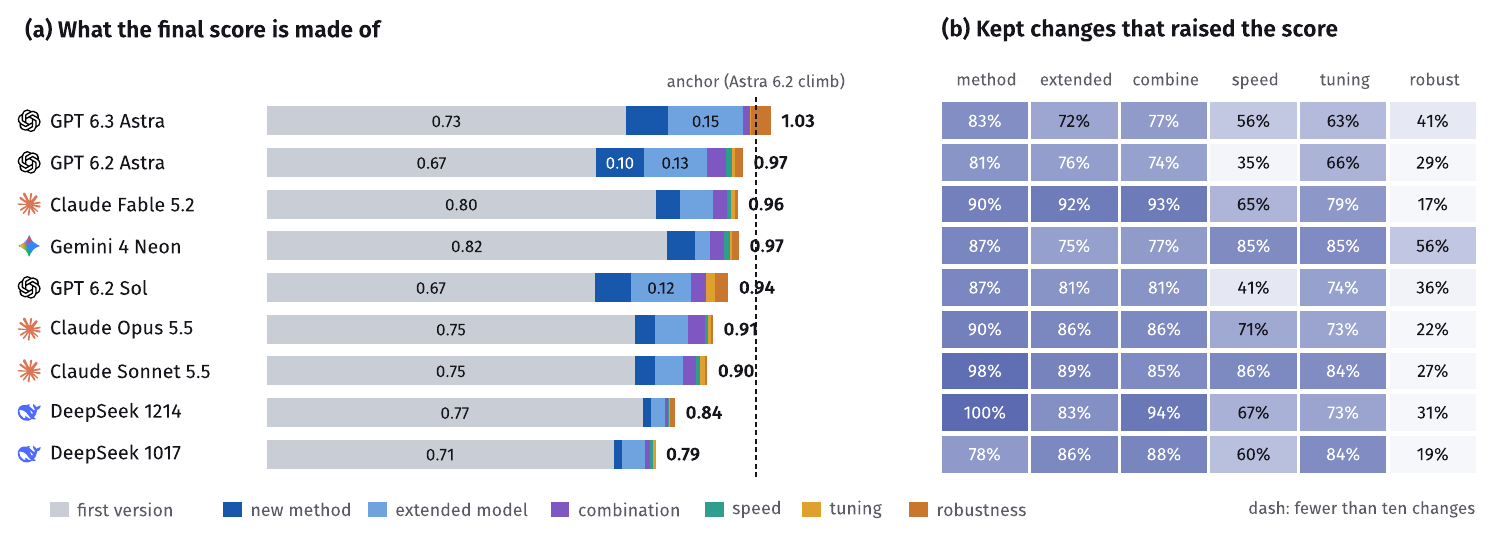}
  \caption{\textbf{What the gains are made of.} (a) The mean final score, split
  along the path from the inherited to the submitted program. Grey: the first
  version that changed the score. Colours: later changes by type, where a net loss is not drawn. (b) Share of later kept changes that
  raised the sealed score. Both panels cover the \N{trace.labruns} traced runs of the \N{lab.agents} labelled agents (not Opus~5.6).}
  \label{fig:gains}
\end{figure*}

\begin{figure*}[t]
  \centering
  \includegraphics[width=\textwidth]{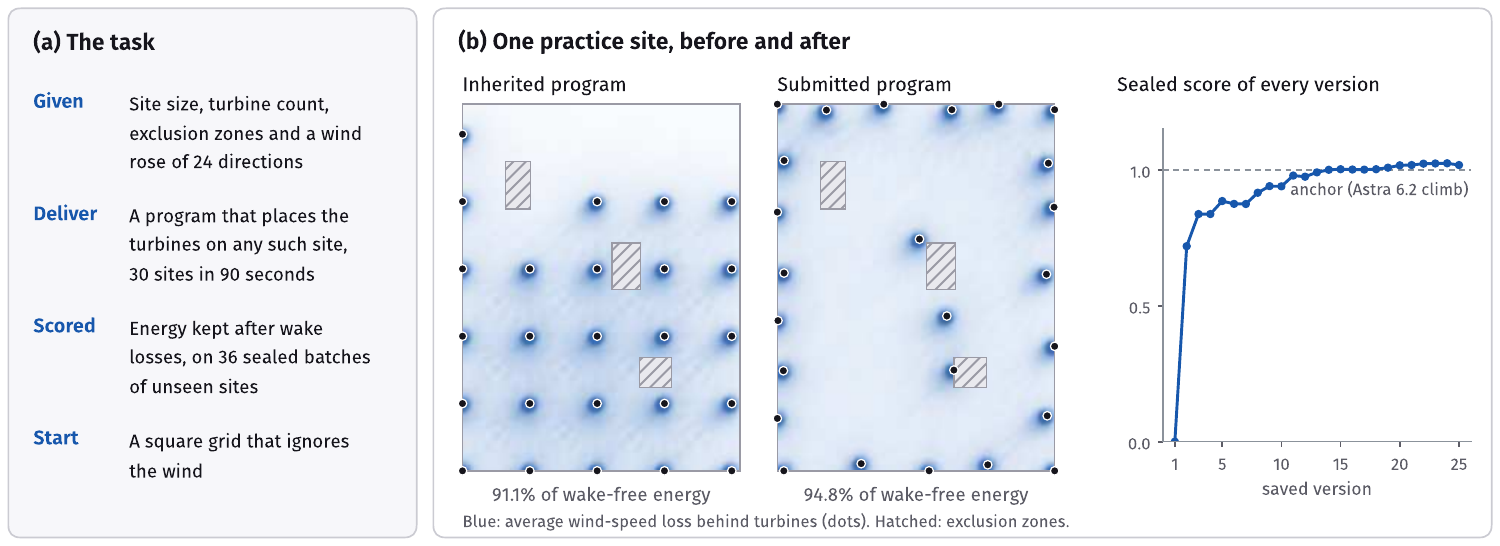}
  \caption{\textbf{One task from start to finish.} (a) The wind-farm task.
  (b) Layouts from the inherited program and from the program GPT~6.3 Astra
  submitted, on a practice site whose gain is close to the median of its batch.
  Darker blue means a larger average wind-speed loss. Right: the sealed score of
  each graded version of the same run. Higher is better.}
  \label{fig:example}
\end{figure*}

\begin{figure*}[t]
  \centering
  \includegraphics[width=\textwidth]{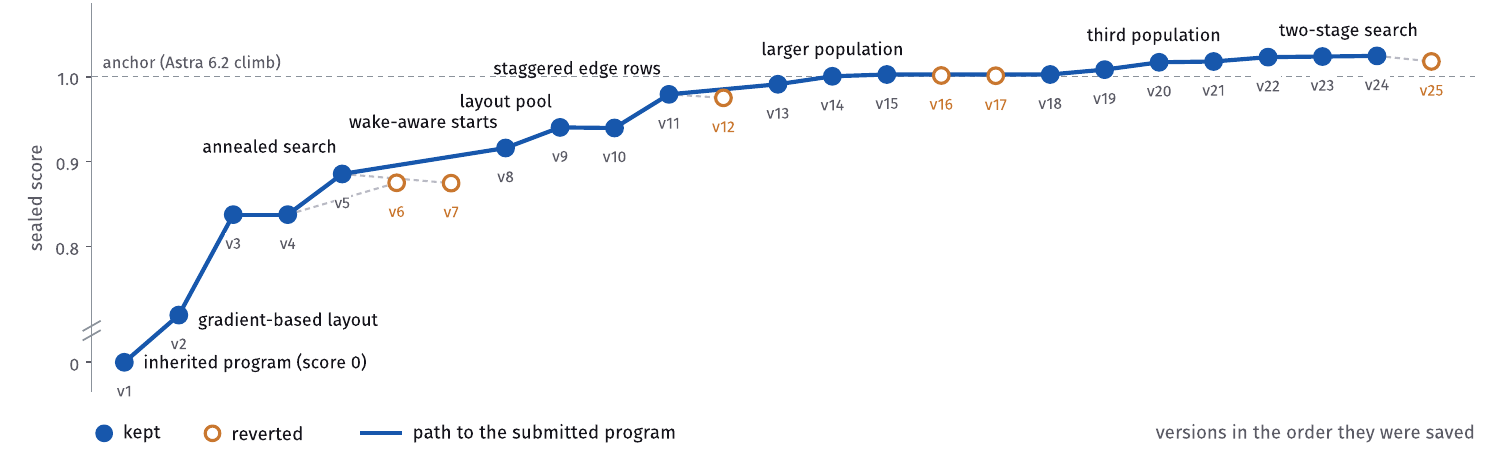}
  \caption{\textbf{One run as a sequence of decisions.} The versions of the
  wind-farm run in Appendix Figure~\ref{fig:example}, joined to the version each was built from. Higher is better.
  The agent kept the filled versions and reverted the open ones. Dashed: the anchor.}
  \label{fig:lineage}
\end{figure*}

\paragraph{One task, one run.}
In the wind-farm task (Appendix Figure~\ref{fig:example}) the program receives 30 sites and has 90 seconds to place the turbines on
all of them. The inherited grid ignores the wind; on the site shown it keeps 91.1\% of the energy the turbines would produce
without wakes. The program GPT~6.3 Astra submitted moves most turbines to the boundary and keeps 94.8\%. Grading uses 36 batches
of sites the agent never saw. The run (Appendix Figure~\ref{fig:lineage}) replaced the grid with a gradient-based optimizer, added a
search that escapes local optima and then started the search from staggered rows of turbines at the edge of the site. From v14
on, the changes enlarged and reorganized the search, and each added little. It reverted six of its 24 changes.

\begin{figure*}[t]
  \centering
  \includegraphics[width=\textwidth]{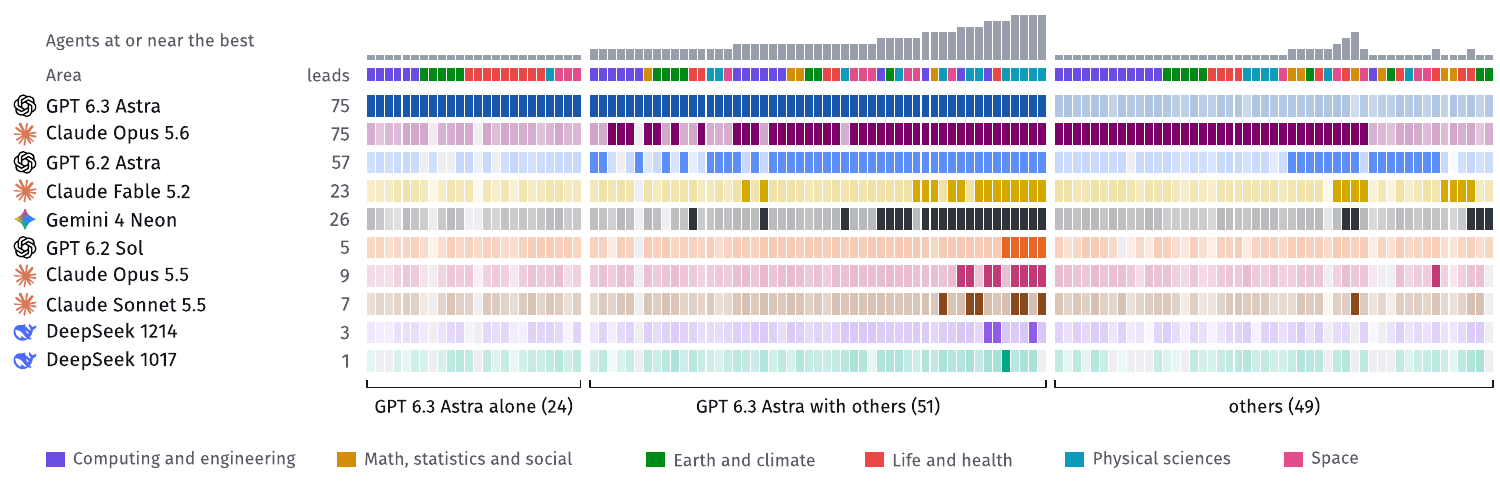}
  \caption{\textbf{Who leads on which task.} Each column is a task. Full colour
  marks every agent within 0.017 reference gains of the task's best score, and paler cells are
  further below it. Grey bars count the agents at or near the best. Numbers on the left count the
  tasks an agent leads or ties.}
  \label{fig:matrix}
\end{figure*}

\paragraph{Order of the agents.}
Astra~6.3 leads Opus~5.6 by \N{ci.astra.opus56} and Astra~6.2 by \N{ci.astra.a62}; Opus~5.6 leads Astra~6.2 by \N{ci.opus56.a62} and its predecessor
Opus~5.5 by \N{ci.opus56.opus}. Sonnet leads DeepSeek~1214 by \N{ci.sonnet.ds14}. Between them, Astra~6.2,
Fable, Neon, Sol, Opus~5.5 and Sonnet form a sequence in which no agent is separated from the next (Appendix Table~\ref{tab:ci}). Fable,
at \N{fable.mean}, beats Neon on \N{p.fable.neon.w} tasks and loses on \N{p.fable.neon.l}. Neon beats Sol on \N{p.neon.sol.w} tasks and loses on
\N{p.neon.sol.l}, yet their means differ by only \N{ci.neon.sol} because a few of Neon's losses are large. Astra~6.3 leads or ties on
\N{lead.astra} tasks, alone on \N{lead.alone}, and Opus~5.6 on \N{opus56.best}, alone on \N{lead.alone56} (Appendix Figure~\ref{fig:matrix}).

\paragraph{First saved versions.}
Neon's first saved version scores \N{neon.first} on average against \N{astra.first} for Astra~6.3, and Astra~6.3 gains \N{astra.gain}
afterwards against \N{neon.gain} for Neon. The comparison is confounded by when each agent first saves: the GPT agents save within
minutes, Neon and the DeepSeek agents after tens of minutes of work, so a first saved version holds different amounts of work.

\paragraph{Trying and rejecting.}
The GPT agents save many versions and discard many. Astra~6.2 marks \N{dec.a62}\% of its versions as reverted and Astra~6.3
\N{dec.astra}\%, against \N{dec.neon}\% for Neon and \N{dec.ds14}\% for DeepSeek~1214. Astra~6.2 saves \N{a62.versions} versions per run to
Astra~6.3's \N{astra.versions} and scores lower.

\begin{figure*}[t]
  \centering
  \includegraphics[width=\textwidth]{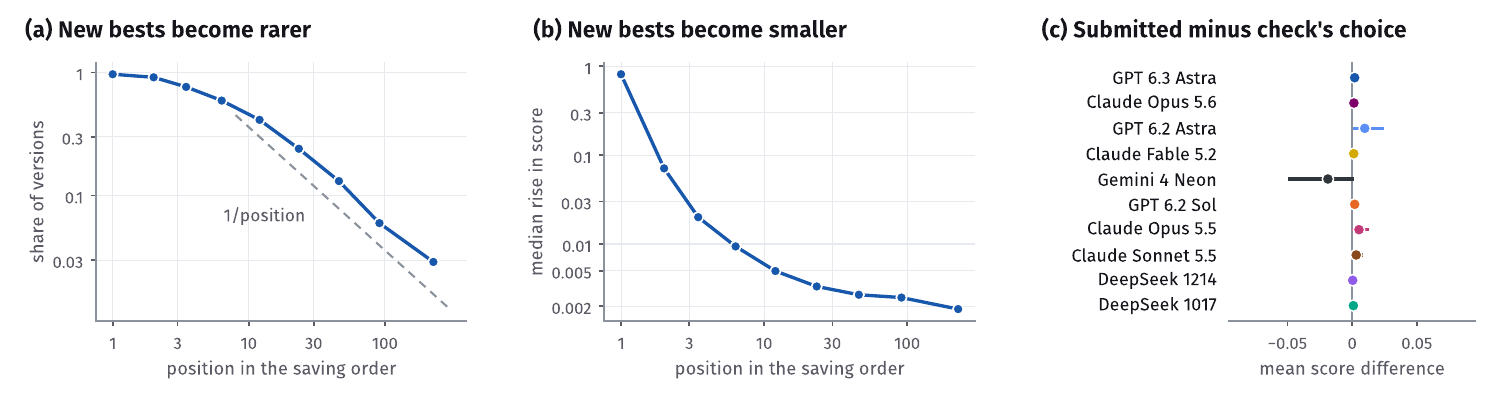}
  \caption{\textbf{Returns diminish, and agents choose well.} (a) Share of versions that raise the run's best sealed score by
  more than 0.0017 reference gains, by place in the saving order, in \N{rep.runs} runs. (b) Median size of those rises. (c) Mean score of the submitted program minus that of the version with the
  best check value, with 95\% bootstrap intervals over tasks. Right of 0 the agent's choice is better.}
  \label{fig:returns}
\end{figure*}

\paragraph{Rarer and smaller.}
Of the first versions, \N{rep.p1}\% set a new best sealed score by more than 0.0017 reference gains; at positions 9 to 16 the share
is \N{rep.p9}\%, at 33 to 64 \N{rep.p33}\% and beyond 128 \N{rep.p129}\% (Appendix Figure~\ref{fig:returns}a). In the \N{rep.long} runs with at least
64 graded versions the share falls from \N{rep.l9}\% to \N{rep.l33}\% between the same positions, so the fall is not an effect of which
runs are long. The median new best shrinks from \N{rep.s2} at the second version to \N{rep.s33} at 33 to 64. \citet{chi2026frontiereng}
report the same decline for one model on the score it was optimizing; here it holds on data the agents never saw, and
Figure~\ref{fig:blind}b compares it with chance.

\paragraph{Who chooses better.}
We replay the final choice on the saved versions. A rule that submits the version with the best check value picks another program
than the agent in \N{rep.differ} of \N{rep.nruns} runs. The agent's choice scores higher in \N{rep.agent} of them and the rule's in
\N{rep.check}. The agent's advantage is largest for Astra~6.2, \N{rep.d.a62}; for Neon the difference is \N{rep.d.neon} (Appendix
Figure~\ref{fig:returns}c). Even a perfect choice among the saved versions added at most 0.0243 to any agent's mean.

\begin{figure}[t]
  \centering
  \includegraphics[width=\columnwidth]{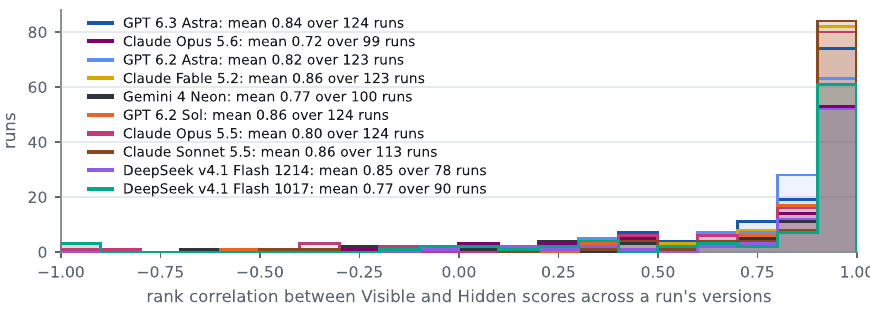}
  \caption{\textbf{Over a whole run the check ranks versions well.} Spearman
  correlation between the Visible check and the sealed score across the
  versions of each run with at least four points. Values near 1 are better.}
  \label{fig:fidelity}
\end{figure}

\paragraph{The check over a whole run.}
Across all versions of a run the check and the sealed score agree: the mean rank correlation is \N{rho.min} to \N{rho.max}, and most
runs sit near 1 (Appendix Figure~\ref{fig:fidelity}). That average is dominated by the early rise, when versions differ widely. When
the check says that a version is better than its parent, the sealed score agrees in \N{up.astra}\% of Astra~6.3's changes; when it says
worse, the sealed score also falls in only \N{down.astra}\% and rises in \N{downup.astra}\%.
\clearpage
\section{Tracing and labelling changes}
\label{app:labels}

\paragraph{Versions and parents.}
The session instructions ask the agent to log each version with its parent, what
changed, the measured score and whether it was kept or reverted. We read these
entries for every saved version. A version whose files are identical to a graded one takes
that version's score. The submitted version is the last saved version whose files match the
submitted program exactly. Runs whose final program matches no saved version, or whose parents
cannot be followed to the inherited program, are left out of Figure~\ref{fig:gains}. They are
\N{trace.missing}. Opus~5.6 ran after the labelling. Its versions are traced in the same way, but its changes have no type labels, so Figure~\ref{fig:gains}
and Figure~\ref{fig:blind}c cover the \N{lab.agents} other agents.

\paragraph{Gains along the path.}
The gain of a version is its sealed score minus that of its nearest graded ancestor on the path, so the gains of a path
sum to the final score. When a version stops working and a later one repairs it, we merge
the two and assign the net gain to the change that caused the failure. Without this step
each repair would count as a large improvement. It applies to \N{trace.broken} versions.

\paragraph{New bests and replayed choices.}
Figure~\ref{fig:returns}a and b use runs in which at least 95\% of the saved versions have a score, because the 30-version limit leaves gaps in the
others. A version sets a new best if it exceeds every earlier sealed score of its run by more than 0.0017 reference gains, starting from 0 for the inherited program. The positions
are grouped in doubling bins. For Figure~\ref{fig:returns}c the rule submits the graded version with the best Visible value, the latest one if several tie. The submitted
program keeps the sealed score of its own run. Runs with fewer than two graded programs are left out. The replay changes only the
final choice. It cannot show how a run would have continued under another rule for keeping changes.

\paragraph{Labels.}
The labeller is GPT~6.2 Sol at low reasoning effort. It receives the task name and the agent's note, cut to 700
characters, in shuffled batches of 40. It sees no separate score field and no agent name, though notes often quote practice scores. Each note gets one label
for its main change (Table~\ref{tab:labels}). We labelled the notes of 20 tasks, drawn from all six areas, twice and
independently. The two passes agree on \N{lab.agree}\% of \N{lab.double} notes ($\kappa=\N{lab.kappa}$). Most
disagreements lie between a new method and an extended model. Sol is also one of the agents studied,
so its labels of its own notes are not independent of the agent. The labels were not validated against human annotation.

\begin{table}[ht]
\caption{\textbf{Change types.} The definitions given to the labeller.}
\label{tab:labels}
\centering\small
\begin{tabular}{@{}ll@{}}
\toprule
Type & Definition \\
\midrule
New method & Replaces the core approach: a new algorithm, model family, solver or formulation \\
Extended model & Adds features, physics, terms, constraints, moves or data within the same core method \\
Combination & Ensembling, blending, averaging, restarts or a portfolio of existing solutions \\
Speed & Makes the same computation faster or uses the time limit better \\
Tuning & Changes numbers only: hyperparameters, weights, thresholds, search budget \\
Robustness & Bug fix, validity guard, fallback, overfitting control, clean-up or packaging \\
\bottomrule
\end{tabular}
\end{table}

\subsection{Following ideas through the trajectories}
\label{app:micro}

\paragraph{Digests.}
The \N{n.runs} logs come in three formats. We convert them to one list of steps (time, visible text, commands, outputs) and compress each run to a digest of about 50,000 characters:
long scripts are reduced to their comments, function names and printed labels, outputs to their first and last lines, with more space for steps before the first saved
version and before large changes in sealed score. Saved versions are marked with their check value and sealed score. Agent and model names are removed.

\paragraph{Judgements.}
GPT~6.2 Sol (medium effort) did all steps below; it is also one of the agents. (1)~It read each digest and listed what the run found out, how, and its mistakes, each with a step number and a verbatim quote; \N{mi.q.map}\% of quotes were found in the digest by string search. (2)~For each task it compared the ten
runs, named in random order, with access to the full logs, and named up to three key ideas, with their kind, whether the statement gives them, how the best run found them, and their status in every run. It
had to search a run's full log before answering that an idea never came up. (3)~Control: a new pass labelled the status of every idea again from
commands, outputs and the final program only. Scores, visible reasoning and messages were removed and the runs reordered. Figure~\ref{fig:micro}a uses these labels. (4)~For
every case in which a run did less with an idea than the best run (\N{mi.cases}), it named one reason from a fixed list with a quote (\N{mi.q.why}\% found). \N{mi.real} cases remain after removing
ideas that never came up and cases where the run turned out to use the idea equally well. (5)~GPT~6.2 Sol and GPT~6.3 Astra each labelled every idea as one that would or would not help on newly collected data; we say that the idea belongs to the data set when both say it would not.

\paragraph{Why the control matters.}
In step~2 the DeepSeek builds appeared to notice and ignore over 20\% of the ideas, several times the share of other agents. Their logs contain their full reasoning, while
other agents' logs contain little of it. Without the reasoning the share falls to 10 to 13\%, against 1 to 6\% for the other agents, so we do not report the first figure as a finding.
The order of agents by ideas used stays nearly the same in both passes.

\paragraph{Dropped measures.}
The judge also rated the shape of each task and whether partial solutions gain; it gave the same answer for 99\% or more of the tasks, so we do not use these ratings.

\paragraph{Matching attempts across agents.}
We defined the groups by the overall rating. The top three were Astra~6.3, Opus~5.6 and Astra~6.2. The bottom three were Sonnet~5.5 and the two DeepSeek builds. A blind label of full use, partial use or a discarded trial qualified as an attempt. We retained ideas for which all six agents met this condition. Each side then had $3\times193=579$ observations. We estimated the interval for the difference in full-use proportions by resampling 124 tasks with replacement 10,000 times, keeping the paired outcomes together. The analysis was exploratory. Selection of the ideas and definition of the two groups both used information about final performance.
\section{Data and reproducibility}
\label{app:data}

{\raggedright We compute numerical results from the run records, curves and log labels using the
scripts in \texttt{analysis/} and \texttt{scripts/}. The index uses \texttt{paper\_curves.csv} and \texttt{build\_sii.py}. The trajectory analyses use \texttt{versions.csv.gz}, \texttt{lineage.csv.gz}, \texttt{micro.json} and \texttt{replay.json}. The script \texttt{check\_text\_metrics.py} reproduces the paired rating intervals, sensitivity checks and counts of attempted ideas. The figures use those aggregates and \texttt{case\_slices.npz}.\par}

\paragraph{Practice replay.}
We ran the archived final programs for the Gulf Stream task without network access, one window at a time, with four CPU cores and a separate output directory. Only the input tracks for each window were mounted. We compared the output with the practice reference afterwards. The reported diagnostic is $\sqrt{\mathrm{mean}[(\widehat{h}-h)^2]}$ over all cells and days, in centimetres. The original task uses its own scoring rule. Each program has internal time limits, so exact replays can depend on hardware. The maps show the middle day of the first practice window. Colours saturate at the displayed limits.

\paragraph{Release.}\label{app:release}
The release includes \N{rel.n} full task packages{} at \releaseurl. Of these, \N{rel.inindex} count towards the index. Nickel-strain illustrates a metric mismatch and is excluded (Section~\ref{sec:qualify}). The release covers wind-farm-layout, json-transcoding and inventory-routing
(computing and engineering), gulf-stream-altimetry and coastal-sea-level (earth and climate), penguin-nest-forecasts and
quartet-phylogeny (life and health), nickel-strain (physical sciences), reionization-maps (space) and pinned-pentagon-packing
(mathematics). Each comes as the task package that was run: inherited program, practice data, Visible check, sealed Hidden set,
grader and the author's reference. With them come all \N{rel.runs} runs of \N{rel.agents} agents on these tasks (trajectories,
saved versions, curve files and verifier output) and, for every task, the per-run results and version tables of \texttt{data/}.\N{rel.note}
In the trajectories, local machine paths and the API provider label are replaced by placeholders, and files that hold only the
harnesses' local state (account caches, hooks, launcher logs) are left out; nothing an agent wrote or read is changed. Code is
under the MIT licence and the tasks and runs under CC~BY~4.0. For the other \N{held.n} tasks we publish a
description on the project page and the scores of the saved versions; their packages and trajectories stay unpublished to limit contamination of
future models. On the \N{held.n} tasks the \N{n.agentsw} agents keep the order they have on all tasks, and every mean moves by less than
\N{held.maxdiff}. The released tasks are no longer sealed, so later comparisons on them should be reported apart from the others.
\section{Further related work}
\label{app:related}

\paragraph{Benchmarks for scientific and research agents.}
Closest in setting, AGENT4SCI lets frontier agents hill-climb machine-learning baselines on real scientific
problems~\citep{zhong2026automating}. \bench differs in spanning 39 fields beyond machine learning and in grading intermediate versions on
sealed data. Other benchmarks place agents in scientific challenges across scales~\citep{liu2026benchmarking}, in open research
problems without known solutions~\citep{kim2026unknown}, in a virtual environment for end-to-end discovery~\citep{jansen2024discoveryworld}
or in research coding problems written by scientists~\citep{tian2024scicode}. Optimization and design benchmarks cover scientific inverse
design~\citep{dijk2026scidesignbench}, heuristics for combinatorial optimization~\citep{chen2025heurigym}, black-box
optimization~\citep{chen2026closer}, experimental optimization in chemistry and materials~\citep{xie2026recob}, algorithm design for large
operations-research problems~\citep{kong2026frontieror}, faster numerical programs~\citep{press2025algotune} and GPU
kernels~\citep{ouyang2025kernelbench}. Most of these score a final answer or a final program; \bench also scores the path to it.

\paragraph{Machine-learning research, replication and software engineering.}
Agents improve baselines in machine-learning experiments~\citep{huang2023mlagentbench,nathani2025mlgym}, run experiments extracted from
papers~\citep{kon2025exp}, replicate published papers~\citep{starace2025paperbench}, reproduce computational results from their
code~\citep{siegel2024core} and work on research tasks from recent papers~\citep{garikaparthi2026researchgym}. Software benchmarks check
fixes to real repositories~\citep{jimenez2024swe}, hard command-line tasks~\citep{merrill2026terminal} and very long
projects~\citep{desai2026swe}, and the length of task an agent can complete has grown steadily~\citep{kwa2025measuring}. These tasks
mostly have a pass or fail check; ours have a number with no known best value.

\paragraph{Language models as optimizers and program evolvers.}
Language models can serve as mutation operators in evolutionary search~\citep{lehman2022evolution} and as optimizers that read past
solutions with their scores~\citep{yang2024optimizers}. This idea drives heuristic evolution~\citep{liu2024evolution,ye2024reevo},
equation discovery~\citep{shojaee2025sr}, sample-efficient program evolution~\citep{lange2025shinkaevolve} and tree search over code
scored by a validation metric~\citep{jiang2025aide}. Earlier, learned search found faster matrix multiplication and sorting
routines~\citep{fawzi2022discovering,mankowitz2023faster} and competition-level programs~\citep{li2022competition}. Work on
open-endedness argues that progress needs novelty as well as an objective~\citep{lehman2011abandoning,hughes2024open}. In \bench the
agent chooses its own search strategy, so these methods are things an agent may rediscover, not fixed components.

\paragraph{Automated science.}
End-to-end systems generate ideas, run experiments and write papers~\citep{lu2024ai,yamada2025ai,schmidgall2025agent}, generate and rank
hypotheses~\citep{gottweis2025accelerating}, run long cycles of analysis and literature search~\citep{mitchener2025kosmos} or plan and
run chemistry experiments~\citep{boiko2023autonomous}. Meta agents design new agents~\citep{hu2025automated} and prompts evolve the
prompts that improve them~\citep{fernando2023promptbreeder}. \bench isolates one step these systems share: improving a working program
against a measurement the agent controls.

\paragraph{Proxies, Goodhart's law and reward hacking.}
Optimizing a proxy can drive the true objective down~\citep{manheim2018categorizing}; with learned reward models the true reward peaks
and then falls~\citep{gao2023scaling}, and more capable agents exploit misspecified rewards more~\citep{pan2022effects}. Reward hacking
has a formal definition~\citep{skalse2022defining} and is a long-standing safety problem~\citep{amodei2016concrete}. Coding agents have
been seen editing or special-casing tests~\citep{baker2025monitoring,zhong2025impossiblebench}. The late weakening of the Visible check
is a mild, benign form of the same gap: the agent never sees the sealed score and tampers with nothing, yet its own measurement
stops pointing the right way.

\paragraph{Adaptive reuse of a holdout set.}
Choosing among models on the data used to evaluate them biases the result upward~\citep{cawley2010over}. Adaptive queries to a holdout
set erode its validity unless access is controlled~\citep{dwork2015preserving,dwork2015reusable}, and fresh test sets reveal the
resulting drops~\citep{recht2018cifar}. The Visible check is such a holdout, queried again and again within a run.

\paragraph{Self-evaluation by language models.}
Without external feedback, models often fail to correct themselves and can get worse~\citep{huang2024cannot,stechly2024self}; a
survey finds that self-correction works mainly when feedback is reliable~\citep{kamoi2024actually}. Language-model judges show
biases, including a preference for their own outputs~\citep{zheng2023judging,panickssery2024evaluators}. Our labeller is one of the
agents studied, so we label notes without scores or agent names and report agreement between two passes.

\paragraph{Scaling the attempt.}
Coverage grows with the number of samples when a verifier picks the best~\citep{brown2024monkeys}, and the value of extra test-time
compute depends on problem difficulty~\citep{snell2025scaling}. Our runs spend compute on sequential revision rather than parallel
samples, and the rarer, smaller new bests of Figure~\ref{fig:blind}b are the sequential counterpart.

\paragraph{Ratings on one scale.}
Chatbot Arena rates models on the Elo scale from pairwise human votes, with a Bradley--Terry fit and bootstrap
intervals~\citep{chiang2024chatbot}. CodeElo and LiveCodeBench Pro place models on the Codeforces scale, so that a rating can be
read against human contestants~\citep{quan2025codeelo,zheng2025livecodebenchpro}; ALE-Bench converts each result into contest
performance against the human entrants~\citep{imajuku2025alebench}. Epoch's capabilities index fits models and benchmarks on one
scale with item response theory, so that comparisons outlive any one saturated benchmark~\citep{epoch2025rosetta}. SII has no
human pool to rank against; it fixes its scale with a model's earlier climb and rates agents against each other on tasks without
a known optimum, which keeps the scale from saturating.

\paragraph{Evaluation methodology.}
We follow recommendations to report intervals and paired differences rather than bare means~\citep{agarwal2021deep,miller2024adding},
with bootstrap intervals~\citep{efron1979bootstrap}; run-to-run variance~\citep{madaan2024quantifying} is the part one run per task
cannot measure. Agent evaluations should report cost~\citep{kapoor2024ai}. Rankings depend on the choice of
tasks~\citep{dehghani2021benchmark}, and good benchmarks need validity and headroom~\citep{bowman2021will}; the open scale keeps
headroom. Contamination is surveyed by~\citet{xu2024benchmark}. Language models are increasingly used as
annotators~\citep{gilardi2023chatgpt,ziems2024transform}, and we report Cohen's $\kappa$~\citep{cohen1960coefficient}. The release
follows the documentation practice of datasheets~\citep{gebru2021datasheets} and can be described in the Croissant
format~\citep{akhtar2024croissant}.

\paragraph{Systems that improve themselves.}
The idea of a machine that designs a better one is old~\citep{good1966ultraintelligent,schmidhuber2003godel}. Recent systems
rewrite the scaffolding around a fixed language model~\citep{zelikman2023stop} or the code of the agent
itself~\citep{zhang2025dgm}, or refine one output with their own feedback~\citep{madaan2023selfrefine,reflexion}, which helps
little without an external check~\citep{huang2024cannot}. RSI4S-Bench is closest in aim: in its 48 scientific projects a second
agent revises the program of the agent that does the research, and self-modification brings no net gain~\citep{ning2026rsi4s}.
It scores each project once, after the research ends; we hold the agent fixed, let only the solution program change and grade the
versions in between.

\paragraph{Open-ended optimization benchmarks.}
RSI-Exam is closest in design: on 80 research tasks an agent has up to 12 hours to improve a working method against a visible self-check, and
the submitted method is run once on hidden inputs~\citep{ye2026rsiexam}. It ranks agents by their mean score between a starter and a ceiling and shows
the hidden scores of intermediate versions for example runs. We rate agents by pairwise comparison on a scale without a ceiling and grade intermediate versions where available.
ALE-Bench uses algorithm contests whose optima are out of
reach and rates agents against human entrants~\citep{imajuku2025alebench}; our anchor is a multi-round search. Frontier-Eng covers 47 engineering tasks, where the
agent searches on the same verifier that scores it~\citep{chi2026frontiereng}. AutoLab gives agents a suboptimal baseline
on 36 tasks and finds that persistence predicts success better than the first
attempt~\citep{xu2026autolab}. AGENT4SCI tests scientific machine learning~\citep{zhong2026automating}.
MLE-bench, RE-Bench, MLS-Bench and AIRS-Bench measure machine-learning
research~\citep{mle-bench,re-bench,lyu2026mlsbench,lupidi2026airsbench}, and
ScienceAgentBench tests programs for scientific
analysis~\citep{chen2024scienceagentbench}. Table~\ref{tab:related} compares the designs.

\paragraph{Program search for discovery.}
FunSearch and AlphaEvolve evolve programs against an
evaluator~\citep{funsearch,alphaevolve}. Larger systems organize several agents
around such a loop~\citep{sun2026nova,gao2026autoscientists}. We give one agent
the problem and the evaluator and leave the search strategy to it.

\paragraph{Reusing a practice set.}
Repeated evaluation on one set can overfit to it~\citep{dwork2015reusable,blum2015ladder}, and optimizing a proxy too hard lowers
the true objective~\citep{manheim2018categorizing,gao2023scaling}, though a study of more than one hundred Kaggle competitions
found little such overfitting~\citep{roelofs2019meta}. \citet{ji2026rehearse} examine how reliably an agent judges a change
before running it; we examine the measurement made afterwards.


\begin{thebibliography}{106}
\providecommand{\natexlab}[1]{#1}
\providecommand{\url}[1]{\texttt{#1}}
\expandafter\ifx\csname urlstyle\endcsname\relax
  \providecommand{\doi}[1]{doi: #1}\else
  \providecommand{\doi}{doi: \begingroup \urlstyle{rm}\Url}\fi

\bibitem[Agarwal et~al.(2021)Agarwal, Schwarzer, Castro, Courville, and
  Bellemare]{agarwal2021deep}
Agarwal, R., Schwarzer, M., Castro, P.~S., Courville, A., and Bellemare, M.~G.
\newblock {Deep Reinforcement Learning at the Edge of the Statistical
  Precipice}.
\newblock In \emph{Advances in Neural Information Processing Systems}, 2021.

\bibitem[Akhtar et~al.(2024)Akhtar, Benjelloun, Conforti, Foschini,
  Giner-Miguelez, Gijsbers, Goswami, Jain, Karamousadakis, Kuchnik, Krishna,
  Lesage, Lhoest, Marcenac, Maskey, Mattson, Oala, Oderinwale, Ruyssen, Santos,
  Shinde, Simperl, Suresh, Thomas, Tykhonov, Vanschoren, Varma, van~der Velde,
  Vogler, Wu, and Zhang]{akhtar2024croissant}
Akhtar, M., Benjelloun, O., Conforti, C., Foschini, L., Giner-Miguelez, J.,
  Gijsbers, P., Goswami, S., Jain, N., Karamousadakis, M., Kuchnik, M.,
  Krishna, S., Lesage, S., Lhoest, Q., Marcenac, P., Maskey, M., Mattson, P.,
  Oala, L., Oderinwale, H., Ruyssen, P., Santos, T., Shinde, R., Simperl, E.,
  Suresh, A., Thomas, G., Tykhonov, S., Vanschoren, J., Varma, S., van~der
  Velde, J., Vogler, S., Wu, C.-J., and Zhang, L.
\newblock {Croissant: A Metadata Format for ML-Ready Datasets}.
\newblock \emph{arXiv preprint arXiv:2403.19546}, 2024.

\bibitem[Amodei et~al.(2016)Amodei, Olah, Steinhardt, Christiano, Schulman, and
  Mané]{amodei2016concrete}
Amodei, D., Olah, C., Steinhardt, J., Christiano, P., Schulman, J., and Mané,
  D.
\newblock {Concrete Problems in AI Safety}.
\newblock \emph{arXiv preprint arXiv:1606.06565}, 2016.

\bibitem[Baker et~al.(2025)Baker, Huizinga, Gao, Dou, Guan, Madry, Zaremba,
  Pachocki, and Farhi]{baker2025monitoring}
Baker, B., Huizinga, J., Gao, L., Dou, Z., Guan, M.~Y., Madry, A., Zaremba, W.,
  Pachocki, J., and Farhi, D.
\newblock {Monitoring Reasoning Models for Misbehavior and the Risks of
  Promoting Obfuscation}.
\newblock \emph{arXiv preprint arXiv:2503.11926}, 2025.

\bibitem[Blum \& Hardt(2015)Blum and Hardt]{blum2015ladder}
Blum, A. and Hardt, M.
\newblock {The Ladder: A Reliable Leaderboard for Machine Learning
  Competitions}, 2015.

\bibitem[Boiko et~al.(2023)Boiko, MacKnight, Kline, and
  Gomes]{boiko2023autonomous}
Boiko, D.~A., MacKnight, R., Kline, B., and Gomes, G.
\newblock {Autonomous chemical research with large language models}.
\newblock \emph{Nature}, 2023.
\newblock \doi{10.1038/s41586-023-06792-0}.

\bibitem[Bowman \& Dahl(2021)Bowman and Dahl]{bowman2021will}
Bowman, S.~R. and Dahl, G.~E.
\newblock {What Will it Take to Fix Benchmarking in Natural Language
  Understanding?}
\newblock In \emph{Conference of the North American Chapter of the Association
  for Computational Linguistics}, 2021.

\bibitem[Bradley \& Terry(1952)Bradley and Terry]{bradley1952rank}
Bradley, R.~A. and Terry, M.~E.
\newblock Rank analysis of incomplete block designs: {I}. the method of paired
  comparisons.
\newblock \emph{Biometrika}, 39\penalty0 (3/4):\penalty0 324--345, 1952.

\bibitem[Brown et~al.(2024)Brown, Juravsky, Ehrlich, Clark, Le, Ré, and
  Mirhoseini]{brown2024monkeys}
Brown, B., Juravsky, J., Ehrlich, R., Clark, R., Le, Q.~V., Ré, C., and
  Mirhoseini, A.
\newblock {Large Language Monkeys: Scaling Inference Compute with Repeated
  Sampling}.
\newblock \emph{arXiv preprint arXiv:2407.21787}, 2024.

\bibitem[Cawley \& Talbot(2010)Cawley and Talbot]{cawley2010over}
Cawley, G.~C. and Talbot, N. L.~C.
\newblock {On Over-fitting in Model Selection and Subsequent Selection Bias in
  Performance Evaluation}.
\newblock \emph{Journal of Machine Learning Research}, 11:\penalty0 2079--2107,
  2010.

\bibitem[Chan et~al.(2025)Chan, Chowdhury, Jaffe, Aung, Sherburn, Mays,
  et~al.]{mle-bench}
Chan, J.~S., Chowdhury, N., Jaffe, O., Aung, J., Sherburn, D., Mays, E., et~al.
\newblock {MLE-bench: Evaluating Machine Learning Agents on Machine Learning
  Engineering}.
\newblock In \emph{International Conference on Learning Representations}, pp.\
  11771--11799, 2025.
\newblock
  {\href{https://proceedings.iclr.cc/paper_files/paper/2025/hash/7e3767db483c942b883eb4f8cfb74e31-Abstract-Conference.html}{Online
  proceedings}}.

\bibitem[Chen et~al.(2025{\natexlab{a}})Chen, Wang, Cai, Hu, Li, Huang, Deng,
  Liang, Kong, Ren, Samaranayake, Gomes, and Zhang]{chen2025heurigym}
Chen, H., Wang, Y., Cai, Y., Hu, H., Li, J., Huang, S., Deng, C., Liang, R.,
  Kong, S., Ren, H., Samaranayake, S., Gomes, C.~P., and Zhang, Z.
\newblock {HeuriGym: An Agentic Benchmark for LLM-Crafted Heuristics in
  Combinatorial Optimization}.
\newblock \emph{arXiv preprint arXiv:2506.07972}, 2025{\natexlab{a}}.

\bibitem[Chen et~al.(2026)Chen, Tan, Xue, Zhou, Lu, Gao, Xie, Shen, Lu, Shang,
  and Qian]{chen2026closer}
Chen, M., Tan, R.-X., Xue, K., Zhou, Y.-J., Lu, T., Gao, Z.-X., Xie, P., Shen,
  Z., Lu, C., Shang, H., and Qian, C.
\newblock {A Closer Look at Agentic BBO: Benchmarking LLM Agents for Black-Box
  Optimization}.
\newblock \emph{arXiv preprint arXiv:2610.12183}, 2026.

\bibitem[Chen et~al.(2025{\natexlab{b}})Chen, Chen, Ning, Zhang, Wang, Yu,
  et~al.]{chen2024scienceagentbench}
Chen, Z., Chen, S., Ning, Y., Zhang, Q., Wang, B., Yu, B., et~al.
\newblock {ScienceAgentBench: Toward Rigorous Assessment of Language Agents for
  Data-Driven Scientific Discovery}.
\newblock In \emph{International Conference on Learning Representations}, pp.\
  12138--12194, 2025{\natexlab{b}}.
\newblock
  {\href{https://proceedings.iclr.cc/paper_files/paper/2025/hash/f12b4df26344f3be803c06b555252efe-Abstract-Conference.html}{Online
  proceedings}}.

\bibitem[Chi et~al.(2026)Chi, Hong, Jiang, Luo, Yang, Zhang, Cao, Fan, He, Hao,
  et~al.]{chi2026frontiereng}
Chi, Y., Hong, D., Jiang, D., Luo, T., Yang, K., Zhang, B., Cao, Z., Fan, X.,
  He, B., Hao, H., et~al.
\newblock {Frontier-Eng: Benchmarking Self-Evolving Agents on Real-World
  Engineering Tasks with Generative Optimization}, 2026.

\bibitem[Chiang et~al.(2024)Chiang, Zheng, Sheng, Angelopoulos, Li, Li, Zhang,
  Zhu, Jordan, Gonzalez, and Stoica]{chiang2024chatbot}
Chiang, W.-L., Zheng, L., Sheng, Y., Angelopoulos, A.~N., Li, T., Li, D.,
  Zhang, H., Zhu, B., Jordan, M., Gonzalez, J.~E., and Stoica, I.
\newblock {Chatbot Arena: An Open Platform for Evaluating LLMs by Human
  Preference}.
\newblock In \emph{International Conference on Machine Learning}, 2024.

\bibitem[Cohen(1960)]{cohen1960coefficient}
Cohen, J.
\newblock {A Coefficient of Agreement for Nominal Scales}.
\newblock \emph{Educational and Psychological Measurement}, 1960.
\newblock \doi{10.1177/001316446002000104}.

\bibitem[Dehghani et~al.(2021)Dehghani, Tay, Gritsenko, Zhao, Houlsby, Diaz,
  Metzler, and Vinyals]{dehghani2021benchmark}
Dehghani, M., Tay, Y., Gritsenko, A.~A., Zhao, Z., Houlsby, N., Diaz, F.,
  Metzler, D., and Vinyals, O.
\newblock {The Benchmark Lottery}.
\newblock \emph{arXiv preprint arXiv:2107.07002}, 2021.

\bibitem[Desai et~al.(2026)Desai, Hu, Cabezas, Harsola, Shukla, Chaim, Assadi,
  Kamath, Faldu, Hebbar, Sun, Li, Srinivasan, Gupta, Settles, Wang, Chen, Raja,
  Liu, Šuppa, Sasikumar, Kong, Quintanilla, Li, Bercovich, and
  Dillmann]{desai2026swe}
Desai, R., Hu, J., Cabezas, J., Harsola, N., Shukla, P., Chaim, R.~B., Assadi,
  A.~E., Kamath, O.~M., Faldu, F., Hebbar, P., Sun, J., Li, Y., Srinivasan, P.,
  Gupta, I., Settles, C., Wang, D., Chen, D., Raja, P., Liu, A., Šuppa, M.,
  Sasikumar, N., Kong, L., Quintanilla, E., Li, X., Bercovich, I., and
  Dillmann, S.
\newblock {SWE-Marathon: Can Agents Autonomously Complete Ultra-Long-Horizon
  Software Work?}
\newblock \emph{arXiv preprint arXiv:2606.07682}, 2026.

\bibitem[Dwork et~al.(2015{\natexlab{a}})Dwork, Feldman, Hardt, Pitassi,
  Reingold, and Roth]{dwork2015preserving}
Dwork, C., Feldman, V., Hardt, M., Pitassi, T., Reingold, O., and Roth, A.
\newblock {Preserving Statistical Validity in Adaptive Data Analysis}.
\newblock In \emph{Symposium on Theory of Computing}, 2015{\natexlab{a}}.

\bibitem[Dwork et~al.(2015{\natexlab{b}})Dwork, Feldman, Hardt, Pitassi,
  Reingold, and Roth]{dwork2015reusable}
Dwork, C., Feldman, V., Hardt, M., Pitassi, T., Reingold, O., and Roth, A.
\newblock {The reusable holdout: Preserving validity in adaptive data
  analysis}.
\newblock \emph{Science}, 2015{\natexlab{b}}.
\newblock \doi{10.1126/science.aaa9375}.

\bibitem[Efron(1979)]{efron1979bootstrap}
Efron, B.
\newblock {Bootstrap Methods: Another Look at the Jackknife}.
\newblock \emph{The Annals of Statistics}, 1979.
\newblock \doi{10.1214/aos/1176344552}.

\bibitem[Elo(1978)]{elo1978rating}
Elo, A.~E.
\newblock \emph{The Rating of Chessplayers, Past and Present}.
\newblock Arco, 1978.

\bibitem[{Epoch AI}(2025)]{epoch2025rosetta}
{Epoch AI}.
\newblock A {Rosetta Stone} for {AI} benchmarks, 2025.

\bibitem[Fawzi et~al.(2022)Fawzi, Balog, Huang, Hubert, Romera-Paredes,
  Barekatain, Novikov, Ruiz, Schrittwieser, Swirszcz, Silver, Hassabis, and
  Kohli]{fawzi2022discovering}
Fawzi, A., Balog, M., Huang, A., Hubert, T., Romera-Paredes, B., Barekatain,
  M., Novikov, A., Ruiz, F. J.~R., Schrittwieser, J., Swirszcz, G., Silver, D.,
  Hassabis, D., and Kohli, P.
\newblock {Discovering faster matrix multiplication algorithms with
  reinforcement learning}.
\newblock \emph{Nature}, 2022.
\newblock \doi{10.1038/s41586-022-05172-4}.

\bibitem[Fernando et~al.(2023)Fernando, Banarse, Michalewski, Osindero, and
  Rocktäschel]{fernando2023promptbreeder}
Fernando, C., Banarse, D., Michalewski, H., Osindero, S., and Rocktäschel, T.
\newblock {Promptbreeder: Self-Referential Self-Improvement Via Prompt
  Evolution}.
\newblock \emph{arXiv preprint arXiv:2309.16797}, 2023.

\bibitem[Gao et~al.(2023)Gao, Schulman, and Hilton]{gao2023scaling}
Gao, L., Schulman, J., and Hilton, J.
\newblock {Scaling Laws for Reward Model Overoptimization}.
\newblock In \emph{International Conference on Machine Learning}, 2023.

\bibitem[Gao et~al.(2026)Gao, Fang, and Zitnik]{gao2026autoscientists}
Gao, S., Fang, A., and Zitnik, M.
\newblock {AutoScientists: Self-Organizing Agent Teams for Long-Running
  Scientific Experimentation}, 2026.

\bibitem[Garikaparthi et~al.(2026)Garikaparthi, Patwardhan, and
  Cohan]{garikaparthi2026researchgym}
Garikaparthi, A., Patwardhan, M., and Cohan, A.
\newblock {ResearchGym: Evaluating Language Model Agents on Real-World AI
  Research}.
\newblock \emph{arXiv preprint arXiv:2602.15112}, 2026.

\bibitem[Gebru et~al.(2021)Gebru, Morgenstern, Vecchione, Vaughan, Wallach,
  III, and Crawford]{gebru2021datasheets}
Gebru, T., Morgenstern, J., Vecchione, B., Vaughan, J.~W., Wallach, H., III,
  H.~D., and Crawford, K.
\newblock {Datasheets for Datasets}.
\newblock \emph{Communications of the ACM}, 2021.
\newblock \doi{10.1145/3458723}.

\bibitem[Gilardi et~al.(2023)Gilardi, Alizadeh, and Kubli]{gilardi2023chatgpt}
Gilardi, F., Alizadeh, M., and Kubli, M.
\newblock {ChatGPT Outperforms Crowd-Workers for Text-Annotation Tasks}.
\newblock \emph{Proceedings of the National Academy of Sciences}, 2023.
\newblock \doi{10.1073/pnas.2305016120}.

\bibitem[Good(1966)]{good1966ultraintelligent}
Good, I.~J.
\newblock {Speculations Concerning the First Ultraintelligent Machine}.
\newblock In \emph{Advances in Computers}, volume~6, pp.\  31--88. 1966.
\newblock \doi{10.1016/S0065-2458(08)60418-0}.

\bibitem[Gottweis et~al.(2025)Gottweis, Weng, Daryin, Tu, Sirkovic, Myaskovsky,
  Glowaty, Weissenberger, Orlandi, Popovici, Palepu, Rong, Tanno, Saab, Zhang,
  Blum, Carroll, Kulkarni, Tomasev, Zverinski, Rendulic, Vedadi, Hasler,
  Rimanic, Boia, Budiselic, Feinstein, Bellaiche, Sheffer, Freyberg, Ratcliff,
  Bertolli, Chou, Hassidim, Gokturk, Vahdat, Guan, Dhillon, Vaishnav, Lee,
  Costa, Penadés, Peltz, Matias, Manyika, Hassabis, Xu, Kohli, Pawlosky,
  Karthikesalingam, and Natarajan]{gottweis2025accelerating}
Gottweis, J., Weng, W.-H., Daryin, A., Tu, T., Sirkovic, P., Myaskovsky, A.,
  Glowaty, G., Weissenberger, F., Orlandi, A., Popovici, D., Palepu, A., Rong,
  K., Tanno, R., Saab, K., Zhang, F., Blum, J., Carroll, A., Kulkarni, K.,
  Tomasev, N., Zverinski, D., Rendulic, I., Vedadi, E., Hasler, F., Rimanic,
  L., Boia, M., Budiselic, I., Feinstein, B., Bellaiche, M., Sheffer, T.,
  Freyberg, J., Ratcliff, J., Bertolli, O., Chou, K., Hassidim, A., Gokturk,
  B., Vahdat, A., Guan, Y., Dhillon, V., Vaishnav, E.~D., Lee, B., Costa, T.
  R.~D., Penadés, J.~R., Peltz, G., Matias, Y., Manyika, J., Hassabis, D., Xu,
  Y., Kohli, P., Pawlosky, A., Karthikesalingam, A., and Natarajan, V.
\newblock {Accelerating scientific discovery with Co-Scientist}.
\newblock \emph{arXiv preprint arXiv:2502.18864}, 2025.

\bibitem[Hu et~al.(2025)Hu, Lu, and Clune]{hu2025automated}
Hu, S., Lu, C., and Clune, J.
\newblock {Automated Design of Agentic Systems}.
\newblock In \emph{International Conference on Learning Representations}, 2025.

\bibitem[Huang et~al.(2024)Huang, Chen, Mishra, Zheng, Yu, Song, and
  Zhou]{huang2024cannot}
Huang, J., Chen, X., Mishra, S., Zheng, H.~S., Yu, A.~W., Song, X., and Zhou,
  D.
\newblock {Large Language Models Cannot Self-Correct Reasoning Yet}.
\newblock In \emph{International Conference on Learning Representations}, 2024.

\bibitem[Huang et~al.(2023)Huang, Vora, Liang, and
  Leskovec]{huang2023mlagentbench}
Huang, Q., Vora, J., Liang, P., and Leskovec, J.
\newblock {MLAgentBench: Evaluating Language Agents on Machine Learning
  Experimentation}.
\newblock \emph{arXiv preprint arXiv:2310.03302}, 2023.

\bibitem[Hughes et~al.(2024)Hughes, Dennis, Parker-Holder, Behbahani,
  Mavalankar, Shi, Schaul, and Rocktaschel]{hughes2024open}
Hughes, E., Dennis, M., Parker-Holder, J., Behbahani, F., Mavalankar, A., Shi,
  Y., Schaul, T., and Rocktaschel, T.
\newblock {Open-Endedness is Essential for Artificial Superhuman Intelligence}.
\newblock In \emph{International Conference on Machine Learning}, 2024.

\bibitem[Hunter(2004)]{hunter2004mm}
Hunter, D.~R.
\newblock {MM} algorithms for generalized {Bradley-Terry} models.
\newblock \emph{The Annals of Statistics}, 32\penalty0 (1):\penalty0 384--406,
  2004.

\bibitem[Imajuku et~al.(2025)Imajuku, Horie, Iwata, Aoki, Takahashi, and
  Akiba]{imajuku2025alebench}
Imajuku, Y., Horie, K., Iwata, Y., Aoki, K., Takahashi, N., and Akiba, T.
\newblock {ALE-Bench: A Benchmark for Long-Horizon Objective-Driven Algorithm
  Engineering}, 2025.

\bibitem[Jansen et~al.(2024)Jansen, Côté, Khot, Bransom, Mishra, Majumder,
  Tafjord, and Clark]{jansen2024discoveryworld}
Jansen, P., Côté, M.-A., Khot, T., Bransom, E., Mishra, B.~D., Majumder,
  B.~P., Tafjord, O., and Clark, P.
\newblock {DISCOVERYWORLD: A Virtual Environment for Developing and Evaluating
  Automated Scientific Discovery Agents}.
\newblock In \emph{Advances in Neural Information Processing Systems}, 2024.

\bibitem[Ji \& Ding(2026)Ji and Ding]{ji2026rehearse}
Ji, J. and Ding, S.
\newblock {Rehearse: Stepping Back from the Confidence Cliff in Self-Improving
  Autoresearch}, 2026.

\bibitem[Jiang et~al.(2025)Jiang, Schmidt, Srikanth, Xu, Kaplan, Jacenko, and
  Wu]{jiang2025aide}
Jiang, Z., Schmidt, D., Srikanth, D., Xu, D., Kaplan, I., Jacenko, D., and Wu,
  Y.
\newblock {AIDE: AI-Driven Exploration in the Space of Code}.
\newblock \emph{arXiv preprint arXiv:2502.13138}, 2025.

\bibitem[Jimenez et~al.(2024)Jimenez, Yang, Wettig, Yao, Pei, Press, and
  Narasimhan]{jimenez2024swe}
Jimenez, C.~E., Yang, J., Wettig, A., Yao, S., Pei, K., Press, O., and
  Narasimhan, K.
\newblock {SWE-bench: Can Language Models Resolve Real-World GitHub Issues?}
\newblock In \emph{International Conference on Learning Representations}, 2024.

\bibitem[Kamoi et~al.(2024)Kamoi, Zhang, Zhang, Han, and
  Zhang]{kamoi2024actually}
Kamoi, R., Zhang, Y., Zhang, N., Han, J., and Zhang, R.
\newblock {When Can LLMs Actually Correct Their Own Mistakes? A Critical Survey
  of Self-Correction of LLMs}.
\newblock \emph{Transactions of the Association for Computational Linguistics},
  2024.

\bibitem[Kapoor et~al.(2024)Kapoor, Stroebl, Siegel, Nadgir, and
  Narayanan]{kapoor2024ai}
Kapoor, S., Stroebl, B., Siegel, Z.~S., Nadgir, N., and Narayanan, A.
\newblock {AI Agents That Matter}.
\newblock \emph{arXiv preprint arXiv:2407.01502}, 2024.

\bibitem[Kapoor et~al.(2025)Kapoor, Stroebl, Kirgis, Nadgir, Siegel, Wei,
  et~al.]{kapoor2025hal}
Kapoor, S., Stroebl, B., Kirgis, P., Nadgir, N., Siegel, Z.~S., Wei, B., et~al.
\newblock {Holistic Agent Leaderboard: The Missing Infrastructure for AI Agent
  Evaluation}.
\newblock \emph{arXiv preprint arXiv:2510.11977}, 2025.

\bibitem[Kim et~al.(2026)Kim, Geng, Lee, Liu, Suk, Lubbers, Wood, Noack, Yao,
  Shi, Bujack, Cardona, Rodriguez, Joseph, Cho, Wang, Jin, Wu, Gandhi, Li, Sun,
  Lawrence, Gashteovski, Kang, Shin, Asai, Neubig, and Welleck]{kim2026unknown}
Kim, S., Geng, J., Lee, Y.-J., Liu, B., Suk, J., Lubbers, N., Wood, M., Noack,
  M., Yao, Y.-X., Shi, Y., Bujack, R., Cardona, C.~G., Rodriguez, A., Joseph,
  I., Cho, W., Wang, Z.~Z., Jin, C., Wu, I., Gandhi, A., Li, T., Sun, W.,
  Lawrence, C., Gashteovski, K., Kang, D., Shin, J., Asai, A., Neubig, G., and
  Welleck, S.
\newblock {Into the Unknown: Benchmarking AI agents on open scientific research
  problems}.
\newblock \emph{arXiv preprint arXiv:2610.19159}, 2026.

\bibitem[Kon et~al.(2025)Kon, Liu, Zhu, Ding, Peng, Xing, Huang, Qiu,
  Srinivasa, Lee, Chowdhury, Zaharia, and Chen]{kon2025exp}
Kon, P. T.~J., Liu, J., Zhu, X., Ding, Q., Peng, J., Xing, J., Huang, Y., Qiu,
  Y., Srinivasa, J., Lee, M., Chowdhury, M., Zaharia, M., and Chen, A.
\newblock {EXP-Bench: Can AI Conduct AI Research Experiments?}
\newblock \emph{arXiv preprint arXiv:2505.24785}, 2025.

\bibitem[Kong et~al.(2026)Kong, Jiang, Qu, Ouyang, Zeng, Guo, Li, Li, Fan,
  Zheng, Jing, Zhang, Liang, Kim, Yang, Zhou, Li, Zheng, Ying, Zheng, Wang,
  Zhao, Qin, Wu, Liang, Zhao, and Wang]{kong2026frontieror}
Kong, M., Jiang, C., Qu, A., Ouyang, W., Zeng, Z., Guo, X., Li, Z., Li, J.,
  Fan, Y., Zheng, X., Jing, X., Zhang, Y., Liang, Z., Kim, S., Yang, R., Zhou,
  Z., Li, S., Zheng, H., Ying, W., Zheng, O., Wang, C., Zhao, J., Qin, H., Wu,
  C., Liang, P.~P., Zhao, J., and Wang, H.
\newblock {FrontierOR: Benchmarking LLMs' Capacity for Efficient Algorithm
  Design in Large-Scale Optimization}.
\newblock \emph{arXiv preprint arXiv:2605.25246}, 2026.

\bibitem[Kwa et~al.(2025)Kwa, West, Becker, Deng, Garcia, Hasin, Jawhar,
  Kinniment, Rush, Arx, Bloom, Broadley, Du, Goodrich, Jurkovic, Miles, Nix,
  Lin, Painter, Parikh, Rein, Sato, Wijk, Ziegler, Barnes, and
  Chan]{kwa2025measuring}
Kwa, T., West, B., Becker, J., Deng, A., Garcia, K., Hasin, M., Jawhar, S.,
  Kinniment, M., Rush, N., Arx, S.~V., Bloom, R., Broadley, T., Du, H.,
  Goodrich, B., Jurkovic, N., Miles, L.~H., Nix, S., Lin, T., Painter, C.,
  Parikh, N., Rein, D., Sato, L. J.~K., Wijk, H., Ziegler, D.~M., Barnes, E.,
  and Chan, L.
\newblock {Measuring AI Ability to Complete Long Software Tasks}.
\newblock \emph{arXiv preprint arXiv:2503.14499}, 2025.

\bibitem[Lange et~al.(2025)Lange, Imajuku, and Cetin]{lange2025shinkaevolve}
Lange, R.~T., Imajuku, Y., and Cetin, E.
\newblock {ShinkaEvolve: Towards Open-Ended And Sample-Efficient Program
  Evolution}.
\newblock \emph{arXiv preprint arXiv:2509.19349}, 2025.

\bibitem[Lehman \& Stanley(2011)Lehman and Stanley]{lehman2011abandoning}
Lehman, J. and Stanley, K.~O.
\newblock {Abandoning Objectives: Evolution Through the Search for Novelty
  Alone}.
\newblock \emph{Evolutionary Computation}, 2011.

\bibitem[Lehman et~al.(2022)Lehman, Gordon, Jain, Ndousse, Yeh, and
  Stanley]{lehman2022evolution}
Lehman, J., Gordon, J., Jain, S., Ndousse, K., Yeh, C., and Stanley, K.~O.
\newblock {Evolution through Large Models}.
\newblock \emph{arXiv preprint arXiv:2206.08896}, 2022.

\bibitem[Li et~al.(2022)Li, Choi, Chung, Kushman, Schrittwieser, Leblond,
  Eccles, Keeling, Gimeno, Lago, Hubert, Choy, de~Masson~d'Autume, Babuschkin,
  Chen, Huang, Welbl, Gowal, Cherepanov, Molloy, Mankowitz, Robson, Kohli,
  de~Freitas, Kavukcuoglu, and Vinyals]{li2022competition}
Li, Y., Choi, D., Chung, J., Kushman, N., Schrittwieser, J., Leblond, R.,
  Eccles, T., Keeling, J., Gimeno, F., Lago, A.~D., Hubert, T., Choy, P.,
  de~Masson~d'Autume, C., Babuschkin, I., Chen, X., Huang, P.-S., Welbl, J.,
  Gowal, S., Cherepanov, A., Molloy, J., Mankowitz, D.~J., Robson, E.~S.,
  Kohli, P., de~Freitas, N., Kavukcuoglu, K., and Vinyals, O.
\newblock {Competition-Level Code Generation with AlphaCode}.
\newblock \emph{Science}, 2022.
\newblock \doi{10.1126/science.abq1158}.

\bibitem[Liu et~al.(2024)Liu, Tong, Yuan, Lin, Luo, Wang, Lu, and
  Zhang]{liu2024evolution}
Liu, F., Tong, X., Yuan, M., Lin, X., Luo, F., Wang, Z., Lu, Z., and Zhang, Q.
\newblock {Evolution of Heuristics: Towards Efficient Automatic Algorithm
  Design Using Large Language Model}.
\newblock In \emph{International Conference on Machine Learning}, 2024.

\bibitem[Liu et~al.(2026)Liu, Wang, Panescu, Chen, Long, Wei, Jing, Zeng, Chen,
  Jiang, Wang, Gu, Chen, Hu, Shao, Xu, Zheng, Cao, Fang, Yu, Sun, Ying, Cohan,
  Chen, Xue, Ding, Du, Jin, Yang, Zitnik, Zou, Xu, and
  Zhao]{liu2026benchmarking}
Liu, T., Wang, A.~X., Panescu, A., Chen, L.~X., Long, W., Wei, X., Jing, Y.,
  Zeng, Z., Chen, J., Jiang, S., Wang, Z., Gu, S., Chen, S., Hu, X., Shao, H.,
  Xu, L., Zheng, W., Cao, Z., Fang, A., Yu, B., Sun, K., Ying, R., Cohan, A.,
  Chen, Q., Xue, L., Ding, K., Du, Y., Jin, W., Yang, Z., Zitnik, M., Zou, J.,
  Xu, H., and Zhao, H.
\newblock {Benchmarking AI Agents for Addressing Scientific Challenges Across
  Scales}.
\newblock \emph{arXiv preprint arXiv:2606.12736}, 2026.

\bibitem[Lu et~al.(2024)Lu, Lu, Lange, Foerster, Clune, and Ha]{lu2024ai}
Lu, C., Lu, C., Lange, R.~T., Foerster, J., Clune, J., and Ha, D.
\newblock {The AI Scientist: Towards Fully Automated Open-Ended Scientific
  Discovery}.
\newblock \emph{arXiv preprint arXiv:2408.06292}, 2024.

\bibitem[Lupidi et~al.(2026)Lupidi, Gauri, Foster, Omari, Magka, Pepe,
  Audran-Reiss, Aghamelu, Baldwin, Cipolina-Kun, et~al.]{lupidi2026airsbench}
Lupidi, A., Gauri, B., Foster, T.~S., Omari, B.~A., Magka, D., Pepe, A.,
  Audran-Reiss, A., Aghamelu, M., Baldwin, N., Cipolina-Kun, L., et~al.
\newblock {AIRS-Bench: a Suite of Tasks for Frontier AI Research Science
  Agents}, 2026.

\bibitem[Lyu et~al.(2026)Lyu, Yang, Huang, Zhang, Xu, Li, Han, Zhang, Zhang,
  Huang, et~al.]{lyu2026mlsbench}
Lyu, B., Yang, Y., Huang, S., Zhang, J., Xu, Q., Li, X., Han, X., Zhang, Y.,
  Zhang, H., Huang, R., et~al.
\newblock {MLS-Bench: A Holistic and Rigorous Assessment of AI Systems on
  Building Better AI}, 2026.

\bibitem[Madaan et~al.(2023)Madaan, Tandon, Gupta, Hallinan, Gao, Wiegreffe,
  Alon, Dziri, Prabhumoye, Yang, et~al.]{madaan2023selfrefine}
Madaan, A., Tandon, N., Gupta, P., Hallinan, S., Gao, L., Wiegreffe, S., Alon,
  U., Dziri, N., Prabhumoye, S., Yang, Y., et~al.
\newblock {Self-Refine: Iterative Refinement with Self-Feedback}, 2023.

\bibitem[Madaan et~al.(2024)Madaan, Singh, Schaeffer, Poulton, Koyejo,
  Stenetorp, Narang, and Hupkes]{madaan2024quantifying}
Madaan, L., Singh, A.~K., Schaeffer, R., Poulton, A., Koyejo, S., Stenetorp,
  P., Narang, S., and Hupkes, D.
\newblock {Quantifying Variance in Evaluation Benchmarks}.
\newblock \emph{arXiv preprint arXiv:2406.10229}, 2024.

\bibitem[Manheim \& Garrabrant(2018)Manheim and
  Garrabrant]{manheim2018categorizing}
Manheim, D. and Garrabrant, S.
\newblock {Categorizing Variants of Goodhart's Law}.
\newblock \emph{arXiv preprint arXiv:1803.04585}, 2018.

\bibitem[Mankowitz et~al.(2023)Mankowitz, Michi, Zhernov, Gelmi, Selvi,
  Paduraru, Leurent, Iqbal, Lespiau, Ahern, Köppe, Millikin, Gaffney, Elster,
  Broshear, Gamble, Milan, Tung, Hwang, Cemgil, Barekatain, Li, Mandhane,
  Hubert, Schrittwieser, Hassabis, Kohli, Riedmiller, Vinyals, and
  Silver]{mankowitz2023faster}
Mankowitz, D.~J., Michi, A., Zhernov, A., Gelmi, M., Selvi, M., Paduraru, C.,
  Leurent, E., Iqbal, S., Lespiau, J.-B., Ahern, A., Köppe, T., Millikin, K.,
  Gaffney, S., Elster, S., Broshear, J., Gamble, C., Milan, K., Tung, R.,
  Hwang, M., Cemgil, T., Barekatain, M., Li, Y., Mandhane, A., Hubert, T.,
  Schrittwieser, J., Hassabis, D., Kohli, P., Riedmiller, M., Vinyals, O., and
  Silver, D.
\newblock {Faster sorting algorithms discovered using deep reinforcement
  learning}.
\newblock \emph{Nature}, 2023.
\newblock \doi{10.1038/s41586-023-06004-9}.

\bibitem[Merrill et~al.(2026)Merrill, Shaw, Carlini, Li, Raj, Bercovich, Shi,
  Shin, Walshe, Buchanan, Shen, Ye, Lin, Poulos, Wang, Nezhurina, Jitsev, Lu,
  Mastromichalakis, Xu, Chen, Liu, Zhang, Chen, Kashyap, Uslu, Li, Wu, Yan,
  Bian, Sharma, Sun, Dillmann, Anand, Lanpouthakoun, Koopah, Hu, Guha, Dreiman,
  Zhu, Krauth, Zhong, Muennighoff, Amanfu, Tan, Pimpalgaonkar, Aggarwal, Lin,
  Lan, Zhao, Liang, Wang, Wang, Zhou, Heineman, Liu, Trivedi, Yang, Lin,
  Shetty, Yang, Omi, Raoof, Li, Zhuo, Lin, Dai, Wang, Chai, Zhou, Wahdany, She,
  Hu, Dong, Zhu, Cui, Saiyed, Kolbeinsson, Hu, Rytting, Marten, Wang, Dimakis,
  Konwinski, and Schmidt]{merrill2026terminal}
Merrill, M.~A., Shaw, A.~G., Carlini, N., Li, B., Raj, H., Bercovich, I., Shi,
  L., Shin, J.~Y., Walshe, T., Buchanan, E.~K., Shen, J., Ye, G., Lin, H.,
  Poulos, J., Wang, M., Nezhurina, M., Jitsev, J., Lu, D., Mastromichalakis,
  O.~M., Xu, Z., Chen, Z., Liu, Y., Zhang, R., Chen, L.~L., Kashyap, A., Uslu,
  J.-L., Li, J., Wu, J., Yan, M., Bian, S., Sharma, V., Sun, K., Dillmann, S.,
  Anand, A., Lanpouthakoun, A., Koopah, B., Hu, C., Guha, E., Dreiman, G.
  H.~S., Zhu, J., Krauth, K., Zhong, L., Muennighoff, N., Amanfu, R., Tan, S.,
  Pimpalgaonkar, S., Aggarwal, T., Lin, X., Lan, X., Zhao, X., Liang, Y., Wang,
  Y., Wang, Z., Zhou, C., Heineman, D., Liu, H., Trivedi, H., Yang, J., Lin,
  J., Shetty, M., Yang, M., Omi, N., Raoof, N., Li, S., Zhuo, T.~Y., Lin, W.,
  Dai, Y., Wang, Y., Chai, W., Zhou, S., Wahdany, D., She, Z., Hu, J., Dong,
  Z., Zhu, Y., Cui, S., Saiyed, A., Kolbeinsson, A., Hu, J., Rytting, C.~M.,
  Marten, R., Wang, Y., Dimakis, A., Konwinski, A., and Schmidt, L.
\newblock {Terminal-Bench: Benchmarking Agents on Hard, Realistic Tasks in
  Command Line Interfaces}.
\newblock \emph{arXiv preprint arXiv:2601.11868}, 2026.

\bibitem[Miller(2024)]{miller2024adding}
Miller, E.
\newblock {Adding Error Bars to Evals: A Statistical Approach to Language Model
  Evaluations}.
\newblock \emph{arXiv preprint arXiv:2411.00640}, 2024.

\bibitem[Mitchener et~al.(2025)Mitchener, Yiu, Chang, Bourdenx, Nadolski,
  Sulovari, Landsness, Barabasi, Narayanan, Evans, Reddy, Foiani, Kamal,
  Shriver, Cao, Wassie, Laurent, Melville-Green, Caldas, Bou, Roberts, Zagorac,
  Orr, Orr, Zwezdaryk, Ghareeb, McCoy, Gomes, Ashley, Duff, Buonassisi,
  Rainforth, Bateman, Skarlinski, Rodriques, Hinks, and
  White]{mitchener2025kosmos}
Mitchener, L., Yiu, A., Chang, B., Bourdenx, M., Nadolski, T., Sulovari, A.,
  Landsness, E.~C., Barabasi, D.~L., Narayanan, S., Evans, N., Reddy, S.,
  Foiani, M., Kamal, A., Shriver, L.~P., Cao, F., Wassie, A.~T., Laurent,
  J.~M., Melville-Green, E., Caldas, M., Bou, A., Roberts, K.~F., Zagorac, S.,
  Orr, T.~C., Orr, M.~E., Zwezdaryk, K.~J., Ghareeb, A.~E., McCoy, L., Gomes,
  B., Ashley, E.~A., Duff, K.~E., Buonassisi, T., Rainforth, T., Bateman,
  R.~J., Skarlinski, M., Rodriques, S.~G., Hinks, M.~M., and White, A.~D.
\newblock {Kosmos: An AI Scientist for Autonomous Discovery}.
\newblock \emph{arXiv preprint arXiv:2511.02824}, 2025.

\bibitem[Nathani et~al.(2025)Nathani, Madaan, Roberts, Bashlykov, Menon, Moens,
  Budhiraja, Magka, Vorotilov, Chaurasia, Hupkes, Cabral, Shavrina, Foerster,
  Bachrach, Wang, and Raileanu]{nathani2025mlgym}
Nathani, D., Madaan, L., Roberts, N., Bashlykov, N., Menon, A., Moens, V.,
  Budhiraja, A., Magka, D., Vorotilov, V., Chaurasia, G., Hupkes, D., Cabral,
  R.~S., Shavrina, T., Foerster, J., Bachrach, Y., Wang, W.~Y., and Raileanu,
  R.
\newblock {MLGym: A New Framework and Benchmark for Advancing AI Research
  Agents}.
\newblock \emph{arXiv preprint arXiv:2502.14499}, 2025.

\bibitem[Ning et~al.(2026)Ning, Niu, Li, Yao, Ning, Cao, Liu, Zhou, Tian, and
  Yuan]{ning2026rsi4s}
Ning, M., Niu, Y., Li, H., Yao, J., Ning, K., Cao, M., Liu, Y., Zhou, P., Tian,
  Y., and Yuan, L.
\newblock {RSI4S-Bench: Benchmarking Recursive Self-Improvement for Science},
  2026.

\bibitem[Novikov et~al.(2025)Novikov, Vũ, Eisenberger, Dupont, Huang, Wagner,
  et~al.]{alphaevolve}
Novikov, A., Vũ, N., Eisenberger, M., Dupont, E., Huang, P.-S., Wagner, A.~Z.,
  et~al.
\newblock {AlphaEvolve}: A coding agent for scientific and algorithmic
  discovery.
\newblock \emph{arXiv preprint arXiv:2506.13131}, 2025.

\bibitem[{OECD}(2015)]{oecd2015frascati}
{OECD}.
\newblock \emph{Frascati Manual 2015: Guidelines for Collecting and Reporting
  Data on Research and Experimental Development}.
\newblock OECD Publishing, 2015.
\newblock \doi{10.1787/9789264239012-en}.

\bibitem[Ouyang et~al.(2025)Ouyang, Guo, Arora, Zhang, Hu, Ré, and
  Mirhoseini]{ouyang2025kernelbench}
Ouyang, A., Guo, S., Arora, S., Zhang, A.~L., Hu, W., Ré, C., and Mirhoseini,
  A.
\newblock {KernelBench: Can LLMs Write Efficient GPU Kernels?}
\newblock \emph{arXiv preprint arXiv:2502.10517}, 2025.

\bibitem[Pan et~al.(2022)Pan, Bhatia, and Steinhardt]{pan2022effects}
Pan, A., Bhatia, K., and Steinhardt, J.
\newblock {The Effects of Reward Misspecification: Mapping and Mitigating
  Misaligned Models}.
\newblock In \emph{International Conference on Learning Representations}, 2022.

\bibitem[Panickssery et~al.(2024)Panickssery, Bowman, and
  Feng]{panickssery2024evaluators}
Panickssery, A., Bowman, S.~R., and Feng, S.
\newblock {LLM Evaluators Recognize and Favor Their Own Generations}.
\newblock In \emph{Advances in Neural Information Processing Systems}, 2024.

\bibitem[Press et~al.(2025)Press, Amos, Zhao, Wu, Ainsworth, Krupke, Kidger,
  Sajed, Stellato, Park, Bosch, Meril, Steppi, Zharmagambetov, Zhang,
  Perez-Pineiro, Mercurio, Zhan, Abramovich, Lieret, Zhang, Huang, Bethge, and
  Press]{press2025algotune}
Press, O., Amos, B., Zhao, H., Wu, Y., Ainsworth, S.~K., Krupke, D., Kidger,
  P., Sajed, T., Stellato, B., Park, J., Bosch, N., Meril, E., Steppi, A.,
  Zharmagambetov, A., Zhang, F., Perez-Pineiro, D., Mercurio, A., Zhan, N.,
  Abramovich, T., Lieret, K., Zhang, H., Huang, S., Bethge, M., and Press, O.
\newblock {AlgoTune: Can Language Models Speed Up General-Purpose Numerical
  Programs?}
\newblock \emph{arXiv preprint arXiv:2507.15887}, 2025.

\bibitem[Quan et~al.(2025)Quan, Yang, Yu, Zheng, Liu, Yang,
  et~al.]{quan2025codeelo}
Quan, S., Yang, J., Yu, B., Zheng, B., Liu, D., Yang, A., et~al.
\newblock {CodeElo: Benchmarking Competition-level Code Generation of LLMs with
  Human-comparable Elo Ratings}, 2025.

\bibitem[Recht et~al.(2018)Recht, Roelofs, Schmidt, and
  Shankar]{recht2018cifar}
Recht, B., Roelofs, R., Schmidt, L., and Shankar, V.
\newblock {Do CIFAR-10 Classifiers Generalize to CIFAR-10?}
\newblock \emph{arXiv preprint arXiv:1806.00451}, 2018.

\bibitem[Roelofs et~al.(2019)Roelofs, Shankar, Recht, Fridovich-Keil, Hardt,
  Miller, and Schmidt]{roelofs2019meta}
Roelofs, R., Shankar, V., Recht, B., Fridovich-Keil, S., Hardt, M., Miller, J.,
  and Schmidt, L.
\newblock {A Meta-Analysis of Overfitting in Machine Learning}.
\newblock In \emph{Advances in Neural Information Processing Systems},
  volume~32, 2019.

\bibitem[Romera-Paredes et~al.(2024)Romera-Paredes, Barekatain, Novikov, Balog,
  Kumar, Dupont, et~al.]{funsearch}
Romera-Paredes, B., Barekatain, M., Novikov, A., Balog, M., Kumar, M.~P.,
  Dupont, E., et~al.
\newblock Mathematical discoveries from program search with large language
  models.
\newblock \emph{Nature}, 625:\penalty0 468--475, 2024.

\bibitem[Schmidgall et~al.(2025)Schmidgall, Su, Wang, Sun, Wu, Yu, Liu, Moor,
  Liu, and Barsoum]{schmidgall2025agent}
Schmidgall, S., Su, Y., Wang, Z., Sun, X., Wu, J., Yu, X., Liu, J., Moor, M.,
  Liu, Z., and Barsoum, E.
\newblock {Agent Laboratory: Using LLM Agents as Research Assistants}.
\newblock \emph{arXiv preprint arXiv:2501.04227}, 2025.

\bibitem[Schmidhuber(2003)]{schmidhuber2003godel}
Schmidhuber, J.
\newblock {{G\"odel} Machines: Self-Referential Universal Problem Solvers
  Making Provably Optimal Self-Improvements}, 2003.

\bibitem[Shinn et~al.(2023)Shinn, Cassano, Berman, Gopinath, Narasimhan, and
  Yao]{reflexion}
Shinn, N., Cassano, F., Berman, E., Gopinath, A., Narasimhan, K., and Yao, S.
\newblock Reflexion: Language agents with verbal reinforcement learning.
\newblock \emph{arXiv preprint arXiv:2303.11366}, 2023.

\bibitem[Shojaee et~al.(2025)Shojaee, Meidani, Gupta, Farimani, and
  Reddy]{shojaee2025sr}
Shojaee, P., Meidani, K., Gupta, S., Farimani, A.~B., and Reddy, C.~K.
\newblock {LLM-SR: Scientific Equation Discovery via Programming with Large
  Language Models}.
\newblock In \emph{International Conference on Learning Representations}, 2025.

\bibitem[Siegel et~al.(2024)Siegel, Kapoor, Nadgir, Stroebl, and
  Narayanan]{siegel2024core}
Siegel, Z.~S., Kapoor, S., Nadgir, N., Stroebl, B., and Narayanan, A.
\newblock {CORE-Bench: Fostering the Credibility of Published Research Through
  a Computational Reproducibility Agent Benchmark}.
\newblock \emph{arXiv preprint arXiv:2409.11363}, 2024.

\bibitem[Skalse et~al.(2022)Skalse, Howe, Krasheninnikov, and
  Krueger]{skalse2022defining}
Skalse, J., Howe, N. H.~R., Krasheninnikov, D., and Krueger, D.
\newblock {Defining and Characterizing Reward Hacking}.
\newblock In \emph{Advances in Neural Information Processing Systems}, 2022.

\bibitem[Snell et~al.(2024)Snell, Lee, Xu, and Kumar]{snell2025scaling}
Snell, C., Lee, J., Xu, K., and Kumar, A.
\newblock {Scaling LLM Test-Time Compute Optimally can be More Effective than
  Scaling Model Parameters}.
\newblock \emph{arXiv preprint arXiv:2408.03314}, 2024.

\bibitem[Starace et~al.(2025)Starace, Jaffe, Sherburn, Aung, Chan, Maksin,
  Dias, Mays, Kinsella, Thompson, Heidecke, Glaese, and
  Patwardhan]{starace2025paperbench}
Starace, G., Jaffe, O., Sherburn, D., Aung, J., Chan, J.~S., Maksin, L., Dias,
  R., Mays, E., Kinsella, B., Thompson, W., Heidecke, J., Glaese, A., and
  Patwardhan, T.
\newblock {PaperBench: Evaluating AI's Ability to Replicate AI Research}.
\newblock \emph{arXiv preprint arXiv:2504.01848}, 2025.

\bibitem[Stechly et~al.(2024)Stechly, Valmeekam, and
  Kambhampati]{stechly2024self}
Stechly, K., Valmeekam, K., and Kambhampati, S.
\newblock {On the Self-Verification Limitations of Large Language Models on
  Reasoning and Planning Tasks}.
\newblock \emph{arXiv preprint arXiv:2402.08115}, 2024.

\bibitem[Sun et~al.(2026)Sun, Ye, Pang, Song, Chen, Ouyang, Chen, Huang, Wang,
  Xiong, et~al.]{sun2026nova}
Sun, J., Ye, R., Pang, Z., Song, Y., Chen, Z., Ouyang, C., Chen, S., Huang, X.,
  Wang, X., Xiong, Y., et~al.
\newblock {A Self-Evolving Swarm of AI Researchers for Open-Ended
  Optimization}, 2026.

\bibitem[Tian et~al.(2024)Tian, Gao, Zhang, Chen, Fan, Guo, Haas, Ji,
  Krongchon, Li, Liu, Luo, Ma, Tong, Trinh, Tian, Wang, Wu, Xiong, Yin, Zhu,
  Lieret, Lu, Liu, Du, Tao, Press, Callan, Huerta, and Peng]{tian2024scicode}
Tian, M., Gao, L., Zhang, S.~D., Chen, X., Fan, C., Guo, X., Haas, R., Ji, P.,
  Krongchon, K., Li, Y., Liu, S., Luo, D., Ma, Y., Tong, H., Trinh, K., Tian,
  C., Wang, Z., Wu, B., Xiong, Y., Yin, S., Zhu, M., Lieret, K., Lu, Y., Liu,
  G., Du, Y., Tao, T., Press, O., Callan, J., Huerta, E., and Peng, H.
\newblock {SciCode: A Research Coding Benchmark Curated by Scientists}.
\newblock \emph{arXiv preprint arXiv:2407.13168}, 2024.

\bibitem[van Dijk \& Vrkic(2026)van Dijk and Vrkic]{dijk2026scidesignbench}
van Dijk, D. and Vrkic, I.
\newblock {SciDesignBench: Benchmarking and Improving Language Models for
  Scientific Inverse Design}.
\newblock \emph{arXiv preprint arXiv:2603.12724}, 2026.

\bibitem[Wijk et~al.(2025)Wijk, Lin, Becker, Jawhar, Parikh, Broadley,
  et~al.]{re-bench}
Wijk, H., Lin, T.~R., Becker, J., Jawhar, S., Parikh, N., Broadley, T., et~al.
\newblock {RE-Bench: Evaluating Frontier AI R\&D Capabilities of Language Model
  Agents against Human Experts}.
\newblock In \emph{Proceedings of the 42nd International Conference on Machine
  Learning}, volume 267 of \emph{Proceedings of Machine Learning Research},
  pp.\  66772--66832, 2025.
\newblock URL \url{https://proceedings.mlr.press/v267/wijk25a.html}.

\bibitem[Xie et~al.(2026)Xie, Wan, and Chen]{xie2026recob}
Xie, Z., Wan, J., and Chen, L.
\newblock {RECOB: Reliable Benchmarking of Experimental Optimization in
  Chemistry and Materials Science}.
\newblock \emph{arXiv preprint arXiv:2609.20891}, 2026.

\bibitem[Xu et~al.(2024)Xu, Guan, Greene, and Kechadi]{xu2024benchmark}
Xu, C., Guan, S., Greene, D., and Kechadi, M.-T.
\newblock {Benchmark Data Contamination of Large Language Models: A Survey}.
\newblock \emph{arXiv preprint arXiv:2406.04244}, 2024.

\bibitem[Xu et~al.(2026)Xu, Chen, Huang, Jiang, Chen, Hua, Wu, Liu, He, Li,
  et~al.]{xu2026autolab}
Xu, Z., Chen, J., Huang, Y., Jiang, D., Chen, J., Hua, H., Wu, Z., Liu, Z., He,
  Z., Li, L., et~al.
\newblock {AutoLab: Can Frontier Models Solve Long-Horizon Auto Research and
  Engineering Tasks?}, 2026.

\bibitem[Yamada et~al.(2025)Yamada, Lange, Lu, Hu, Lu, Foerster, Clune, and
  Ha]{yamada2025ai}
Yamada, Y., Lange, R.~T., Lu, C., Hu, S., Lu, C., Foerster, J., Clune, J., and
  Ha, D.
\newblock {The AI Scientist-v2: Workshop-Level Automated Scientific Discovery
  via Agentic Tree Search}.
\newblock \emph{arXiv preprint arXiv:2504.08066}, 2025.

\bibitem[Yang et~al.(2024{\natexlab{a}})Yang, Wang, Lu, Liu, Le, Zhou, and
  Chen]{yang2024optimizers}
Yang, C., Wang, X., Lu, Y., Liu, H., Le, Q.~V., Zhou, D., and Chen, X.
\newblock {Large Language Models as Optimizers}.
\newblock In \emph{International Conference on Learning Representations},
  2024{\natexlab{a}}.

\bibitem[Yang et~al.(2024{\natexlab{b}})Yang, Jimenez, Wettig, Lieret, Yao,
  Narasimhan, and Press]{swe-agent}
Yang, J., Jimenez, C.~E., Wettig, A., Lieret, K., Yao, S., Narasimhan, K., and
  Press, O.
\newblock {SWE-agent: Agent-Computer Interfaces Enable Automated Software
  Engineering}.
\newblock In \emph{Advances in Neural Information Processing Systems},
  volume~37, pp.\  50528--50652, 2024{\natexlab{b}}.
\newblock \doi{10.52202/079017-1601}.

\bibitem[Ye et~al.(2024)Ye, Wang, Cao, Berto, Hua, Kim, Park, and
  Song]{ye2024reevo}
Ye, H., Wang, J., Cao, Z., Berto, F., Hua, C., Kim, H., Park, J., and Song, G.
\newblock {ReEvo: Large Language Models as Hyper-Heuristics with Reflective
  Evolution}.
\newblock In \emph{Advances in Neural Information Processing Systems}, 2024.

\bibitem[Ye et~al.(2026)Ye, Xiong, Tu, Han, Ji, Chen, Chen, Chen, Qiu, Zheng,
  et~al.]{ye2026rsiexam}
Ye, X., Xiong, K., Tu, H., Han, S., Ji, H., Chen, J., Chen, M., Chen, J., Qiu,
  S., Zheng, W., et~al.
\newblock {RSI-Exam 1.0: Benchmarking Recursive Self-Improvement through
  Executable Research}, 2026.

\bibitem[Zelikman et~al.(2023)Zelikman, Lorch, Mackey, and
  Kalai]{zelikman2023stop}
Zelikman, E., Lorch, E., Mackey, L., and Kalai, A.~T.
\newblock {Self-Taught Optimizer (STOP): Recursively Self-Improving Code
  Generation}, 2023.

\bibitem[Zhang et~al.(2025)Zhang, Hu, Lu, Lange, and Clune]{zhang2025dgm}
Zhang, J., Hu, S., Lu, C., Lange, R., and Clune, J.
\newblock {Darwin {G\"odel} Machine: Open-Ended Evolution of Self-Improving
  Agents}, 2025.

\bibitem[Zheng et~al.(2023)Zheng, Chiang, Sheng, Zhuang, Wu, Zhuang, Lin, Li,
  Li, Xing, Zhang, Gonzalez, and Stoica]{zheng2023judging}
Zheng, L., Chiang, W.-L., Sheng, Y., Zhuang, S., Wu, Z., Zhuang, Y., Lin, Z.,
  Li, Z., Li, D., Xing, E.~P., Zhang, H., Gonzalez, J.~E., and Stoica, I.
\newblock {Judging LLM-as-a-Judge with MT-Bench and Chatbot Arena}.
\newblock In \emph{Advances in Neural Information Processing Systems}, 2023.

\bibitem[Zheng et~al.(2025)Zheng, Cheng, Shen,
  et~al.]{zheng2025livecodebenchpro}
Zheng, Z., Cheng, Z., Shen, Z., et~al.
\newblock {LiveCodeBench Pro: How Do Olympiad Medalists Judge LLMs in
  Competitive Programming?}, 2025.

\bibitem[Zhong et~al.(2026)Zhong, Li, Carlini, and
  Jagielski]{zhong2026automating}
Zhong, M., Li, S., Carlini, N., and Jagielski, M.
\newblock {Automating ML for Science: Can Frontier Agents Climb Scientific
  Hills in the Wild?}
\newblock \emph{arXiv preprint arXiv:2610.28763}, 2026.

\bibitem[Zhong et~al.(2025)Zhong, Raghunathan, and
  Carlini]{zhong2025impossiblebench}
Zhong, Z., Raghunathan, A., and Carlini, N.
\newblock {ImpossibleBench: Measuring LLMs' Propensity of Exploiting Test
  Cases}.
\newblock \emph{arXiv preprint arXiv:2510.20270}, 2025.

\bibitem[Ziems et~al.(2024)Ziems, Held, Shaikh, Chen, Zhang, and
  Yang]{ziems2024transform}
Ziems, C., Held, W., Shaikh, O., Chen, J., Zhang, Z., and Yang, D.
\newblock {Can Large Language Models Transform Computational Social Science?}
\newblock \emph{Computational Linguistics}, 2024.

\end{thebibliography}
\end{document}